\documentclass[nonblindrev]{informs3_modified} 

\OneAndAHalfSpacedXI

\usepackage{enumitem}
\usepackage{bm}
\usepackage{graphicx}
\usepackage{placeins}

\usepackage{hyperref}
\hypersetup{
    colorlinks,
    citecolor=black,
    filecolor=black,
    linkcolor=black,
    urlcolor=black
}

\usepackage{graphicx}
\usepackage{subfig}
\usepackage[margin=1in, showframe=false]{geometry} 
\usepackage{float}
\usepackage{bbm}

\newtheorem{thm}{Theorem}[section]
\newtheorem{lema}[thm]{Lemma}
\newtheorem{prop}[thm]{Proposition}

\newtheorem{coro}[thm]{Corollary}

\DeclareBoldMathCommand\balpha{\alpha}
\DeclareBoldMathCommand\bdelta{\delta}
\DeclareBoldMathCommand\bsigma{\sigma}
\DeclareBoldMathCommand\btheta{\theta}

\newcommand{\cN}{{\mathcal{N}}}

\newcommand{\EE}{\mathbb{E}}

\newcommand{\PP}{\mathbb{P}}
\newcommand{\ZZ}{\mathbb{Z}}

\newcommand\abs[1]{\left|#1\right|}

\usepackage{changepage}
\usepackage{hyperref}
\usepackage{soul}

\usepackage{natbib}
\bibpunct[, ]{(}{)}{,}{a}{}{,}%
\def\bibfont{\small}%
\usepackage[ruled,vlined]{algorithm2e}

\usepackage{booktabs} 
\usepackage{multirow} 
\usepackage{adjustbox} 
\usepackage{pdflscape} 
\usepackage{float} 

\TheoremsNumberedThrough     
\ECRepeatTheorems

\EquationsNumberedThrough    

\begin{document}



\RUNTITLE{Poisson Limits of Bernoulli Bandits}

\TITLE{Poisson Limits of Bernoulli Bandits}

\ARTICLEAUTHORS{%
 \AUTHOR{Wenjia Ba}
 \AFF{Sauder School of Business, University of British Columbia, Vancouver, British Columbia V6T 1Z2, \EMAIL{wenjia.ba@sauder.ubc.ca}} 
 \AUTHOR{Lin Fan}
 \AFF{Kellogg School of Management, Northwestern University, Evanston, Illinois 60208, \EMAIL{lin.fan@kellogg.northwestern.edu}} 
 \AUTHOR{Peter W. Glynn}
 \AFF{Management Science and Engineering, Stanford University, Stanford, California 94305, \EMAIL{glynn@stanford.edu}} 
  \AUTHOR{J. Michael Harrison}
 \AFF{Graduate School of Business, Stanford University, Stanford, California 94305, \EMAIL{mike.harrison@stanford.edu}} 
} 

\ABSTRACT{%

We study Bernoulli bandits in the ``hard luck'' parameter regime, where the success probabilities are small across actions and contexts, and the time horizon scales inversely with the success probability level. 
In this regime, we show that the process-level dynamics of a broad class of randomized policies in a discrete-time Bernoulli bandit can be approximated by those of corresponding policies in a continuous-time Poisson bandit. In the limiting model, cumulative reward is driven by Poisson processes associated with possible action and context pairs, each with an unknown success rate per unit of sampling effort. The approximation captures the essential dynamics---in the limit of small success probabilities, randomness from action selection and exogenous contexts averages out, leaving only randomness from success arrivals. Between success arrivals, the dynamics evolve predictably according to an ordinary differential equation, conditional on the sampling allocations and observed successes so far. The Poisson bandit thus provides a simpler description of the dynamics in the hard luck regime. This simpler description also supports efficient simulation-based offline tuning of parameterized policies via policy gradient optimization. Continuous-time policy gradient estimators for the Poisson bandit approximation can have two to three orders of magnitude lower variance and also require less computation time compared to their discrete-time counterparts for the Bernoulli bandit. Consequently, performing policy gradient-based parameter tuning using the corresponding Poisson bandit can be computationally much cheaper and yield improved policies with lower regret when applied to the original Bernoulli bandit.

}%

 \HISTORY{manuscript version -- December 28, 2026}

\maketitle

%



\section{Introduction} \label{sec:introduction}

This paper studies multi-armed bandit models with Bernoulli rewards, where the result of each trial is a binary outcome, ``success'' or ``failure'', and the success probabilities for the different actions must be learned while aiming to maximize the cumulative number of successful trials.
Our focus is on settings where the actions have \textit{small} success probabilities and algorithms operate over time horizons scaling inversely with success probability level.
As success probabilities approach zero, we refer to this setting as the ``\textit{hard luck}'' \textit{parameter regime}.
This setting arises frequently in applications---for example, click-through rates (CTR) for online advertisements typically range from 0.05\% to 10\% \citep{he2014practical,wordstream2025}, the conversion rates in e-commerce often fall within the range of 1\% to 4\% \citep{adobe2023}, and the response rates to mobile notifications are often around 10\% or less \citep{bell2023notifications}.

In this paper, we develop limit theory (Theorem \ref{theorem1}, Proposition \ref{prop:conditional_intensity} and Proposition \ref{prop:stochastic_ode}) establishing that in the hard luck parameter regime, the process-level dynamics of discrete-time Bernoulli bandit models can be approximated (formally, in terms of weak convergence/convergence in distribution) by those of continuous-time Poisson bandit models, referred to as their ``Poisson analogs''. 
In these continuous-time models, the rewards are the success events (arrivals) of independent Poisson processes with unknown rates that need to be learned through experimentation and may be related across processes by structural assumptions.
The actions become instantaneous allocations of sampling effort for each of the processes that can be dynamically adjusted in response to cumulative allocations of sampling effort and success feedback.
Our limit theory applies to general discrete-time, randomized bandit algorithms with instantaneous sampling probabilities that are suitably continuous as a function of cumulative allocations.
Examples of such algorithms include several widely used Thompson sampling \citep{thompson1933likelihood} variants that accommodate diverse information structures including independent arms, logistic regression models with fixed correlated arms, and logistic regression models incorporating stochastic contexts, with the option also to update a bandit algorithm with recently acquired data in batches.
Our Poisson limit theory complements recent work by \cite{wager_etal2021} and \cite{fan_etal2021a}, who established diffusion approximations for randomized bandit algorithms in a different asymptotic regime.






Our Poisson limit theory provides a simplifying structural view of how bandit algorithms operate in major e-commerce activities like online advertising.
In the discrete-time Bernoulli bandit, a significant amount of randomness is injected into the system by an algorithm's randomized action selection mechanism in each period, and in contextual settings, also by the exogenous stochastic context. 
Yet, in the hard luck parameter regime, both the algorithmic and contextual sources of randomness are ``averaged out''---as the success probabilities become small, the stochastic dynamics of the (suitably rescaled) bandit system become driven purely by the successes.
Indeed, our Theorem \ref{theorem1} characterizes the dynamics of the Poisson analog, consisting of cumulative allocation processes and success processes, as the solution to a certain \textit{stochastic ordinary differential equation} (ODE) driven by independent Poisson processes.
In particular, until the next Poisson success is encountered, the cumulative allocation processes evolve deterministically according to an ODE modulated by cumulative allocations and successes so far.
Although our theory is asymptotic in the limit of success probabilities approaching zero, in numerical experiments, the approximation by Poisson analog is remarkably accurate even when success probabilities are only moderately small (around 10\%, according to Figure \ref{fig:regret_distribution}).

In addition to qualitative insights, our Poisson limit theory can also be used to reduce the computation involved in optimizing bandit policies. 
Suppose one wishes to perform offline optimization (for a general performance objective, with respect to a distribution over bandit instances) of a class of parameterized policies using policy gradient optimization techniques.  
Working within the original discrete-time Bernoulli setting, the variance of gradient estimators can be particularly high, growing with the time horizon due to the overabundance of randomness injected into the system from both algorithmic and contextual sources, as discussed previously. 
Our Poisson limit theory provides a natural way of averaging out that excess randomness, so that gradient estimators for the continuous-time Poisson analog have significantly lower variance, growing instead with the number of successes.
To do so, we leverage the \textit{conditional intensity point process} (CIPP) representation (Propositions \ref{prop:conditional_intensity} and \ref{prop:stochastic_ode}) of the Poisson analog, which is equivalent to the stochastic ODE representation and naturally comes with a likelihood theory from which we can construct likelihood ratio-based gradient estimators with the desired lower variance.

We extend the general Poisson limit theory (and the notion of Poisson analog) to offline policy optimization settings (Proposition \ref{prop:transfer}). 
We then illustrate the computational advantage of the Poisson analog by applying it to offline optimization of a class of policies called \textit{adjustable Thompson sampling} (ATS). 
ATS enhances standard versions of Thompson sampling with tunable modifications, such as posterior variance adjustment, providing greater control over exploration and exploitation, and allowing prior knowledge to be incorporated into the policy more flexibly. 
In numerical experiments, we observe a 40-times reduction in standard deviation and computation time for the continuous-time Poisson analog gradient estimators relative to their discrete-time Bernoulli counterparts.
We also observe a significant reduction in regret when transferring the parameters optimized in the continuous-time Poisson analog, after running just 10 or fewer policy gradient optimization steps, to the discrete-time Bernoulli bandit.

The rest of the paper is structured as follows. 
Section \ref{sec:model} introduces a general discrete-time Bernoulli bandit model and the corresponding continuous-time Poisson bandit model and its two equivalent representations (Proposition \ref{prop:conditional_intensity} and Proposition \ref{prop:stochastic_ode}). 
In Section \ref{sec:poissonlimittheory}, we develop our general Poisson limit theory in the hard luck parameter regime (Theorem \ref{theorem1}) and provide verifiable conditions applicable to the illustrative examples (Proposition \ref{prop:generalSampling}). 
In Section \ref{sec:bandit_examples}, we present the discrete-time and continuous-time examples and their sampling function convergence analysis.
We also introduce the notion of Poisson analog and illustrate the accuracy of the Poisson approximation.
We then develop policy gradient tools for offline optimization of parameterized policies in Section \ref{policy_gradient_optimization}.
There, we establish a corresponding general Poisson limit theory (Proposition \ref{prop:transfer}) and notion of Poisson analog, and we demonstrate, using ATS as an example, the benefits of the continuous-time Poisson analog approach to gradient-based policy optimization.
All proofs and additional methodological/technical details can be found in the appendices.
\subsection{Related Work} \label{sec:related_work}

Bernoulli bandits constitute a fundamental class of bandit problems that is highly useful across various application domains, including online advertising and e-commerce. These models involve sequential learning and decision-making with binary outcomes (success or failure) and have been extensively studied \citep{lai_etal1985, auer2002finite, li2010contextual, chapelle2011empirical, agrawal_etal2012, kaufmann_etal2012, cappe_etal2013, agrawal_etal2017, russo2017tutorial, lattimore_etal2020}, focusing primarily on developing optimal or near-optimal policies to maximize expected cumulative rewards/minimize expected regret.
Despite extensive research on Bernoulli bandits, the ``hard luck'' parameter regime studied in the current paper has received comparatively limited attention. Existing analyses of algorithms for Bernoulli bandits typically focus on scenarios with ``large'' success probabilities (bounded away from zero), and their theoretical guarantees can be uninformative when success probabilities are small.

One closely related exception is \cite{bhattacharjee_etal2023}, who study fixed-confidence best-arm identification in a rare event regime, where each arm yields nonzero rewards with small probabilities, and reward magnitudes are inversely proportional to their probabilities so that the overall reward means remain order one. 
They use a compound Poisson approximation to simplify the KL-divergence terms and max-min allocation problem underlying the Track-and-Stop algorithm \citep{garivier_etal2016}, computing sampling proportions approximately while retaining an exact likelihood-ratio stopping rule.
The resulting algorithm of \cite{bhattacharjee_etal2023} is $\delta$-correct and trades a small increase in sample complexity for lower computational cost. 
Their contributions are distinct and complementary to ours: they focus on the best-arm identification objective and leverage the Poisson approximation primarily to simplify the max-min allocation problem.

Poisson bandits have also been studied directly in continuous time, rather than as approximations to discrete-time Bernoulli bandits. \cite{presman1991poisson} analyzes a discounted two-armed Poisson bandit with a binary prior over the vector of arm intensities, characterizes the posterior belief’s deterministic evolution between arrivals and jumps at arrival times, and derives an optimal threshold allocation rule for the arms. 
\cite{keller_etal2005} and \cite{keller2010strategic} study related two-armed bandit models in games of strategic experimentation with public learning. 
In the ``exponential bandit'' of \cite{keller_etal2005}, a bad risky arm never produces a payoff, so the first breakthrough fully reveals the state.
\cite{keller2010strategic} instead allow a positive bad state arrival rate, so each success is only partially informative. 
Their main concern is how information spillovers shape free-riding and Markov perfect equilibrium. 

Closely related to our process-level Poisson limit theory is recent work \citep{wager_etal2021, fan_etal2021a, kalvit_etal2021} that develops diffusion limits to characterize the process-level dynamics of bandit experiments.
These works consider ``small gap'' regimes, where essentially the arm mean sub-optimality gaps are of order $\sqrt{\gamma}$ and the time horizon is of order $1/\gamma$, for small $\gamma > 0$.
This is distinct from our hard luck regime for Bernoulli bandits, where success probabilities, and thus the Bernoulli arm mean sub-optimality gaps, are of order $\gamma$ and the horizon is of order $1/\gamma$.
For our Bernoulli rewards with success probabilities and sub-optimality gaps of order $\gamma$, diffusion limits can arise over much longer horizons of order $1/\gamma^2$ after suitable centering and re-scaling.

In more detail, \cite{wager_etal2021} introduced the sequentially randomized Markov experiments framework, which our discrete-time bandit formulation closely follows (see Sections \ref{sec:discrete_time_Bernoulli_bandit}, \ref{sec:scaled_model} and \ref{sec:weak}).
\cite{wager_etal2021} characterize the process-level dynamics of a broad class of randomized policies under iid rewards by establishing weak convergence to stochastic differential equations (SDEs) using a generator-based approach, along with deriving a stochastic ODE (or random time change) representation.
In small gap regimes, they use their diffusion limits to study regret performance, the effect of adjustments to the priors used in Thompson sampling, and the instability of sensitive sampling-based policies at the outset of experiments.

\cite{fan_etal2021a} independently developed closely related SDE and stochastic ODE approximations for Thompson sampling in small gap regimes.
They take a direct Continuous Mapping Theorem-based analysis approach, which is flexible enough to accommodate stationary, weakly dependent rewards, as well as more complex sampling-based policies such as non-parametric bootstrap-based sampling. 
They further establish the full equivalence between the SDE and stochastic ODE representations, an invariance principle under which exponential-family Thompson samplers and non-parametric bootstrap-based samplers share the same process-level weak limit as that of the Gaussian Thompson sampler, and the continuity of regret performance with respect to reward model mis-specification in small gap regimes.


Related process-level diffusion limits have also been obtained for other bandit algorithms. 
\cite{kalvit_etal2021} study a canonical version of the upper confidence bound (UCB) algorithm for two-armed bandit settings under various scalings of the arm mean sub-optimality gap, deriving sharp minimax regret asymptotics when the gap is of order $\sqrt{\log(n)/n}$ and a process-level diffusion limit when the gap is of order $1/\sqrt{n}$, for a horizon of $n$.
Their work illustrates a limitation of the analysis approaches in \cite{wager_etal2021} and \cite{fan_etal2021a} for ``smooth'' randomized policies: UCB uses a deterministic, discontinuous allocation rule and hence requires a different analysis approach.

Additionally, recently \cite{araman_etal2022}, \cite{che2023adaptive}, \cite{zhu_etal2023}, \cite{adusumilli_2025} and \cite{adusumilli_2026} have used continuous-time or diffusion-scale limits as tractable surrogates for policy design in bandit-related problems and, in some cases, for characterizing near-optimal sampling and stopping rules. 
Such uses of limit models to guide policy design for pre-limit systems of interest are aligned in spirit with our use of Poisson analogs for offline optimization of policies for discrete-time Bernoulli bandits, although the design/optimization approach, limit models and scaling regimes differ.


Our paper also relates to offline policy gradient optimization in sequential learning and decision-making problems. 
Building on the policy gradient framework of \cite{williams1992simple} (see also \cite{sutton_etal2018}), this line of research specifies a parameterized policy class and tunes the parameters offline to improve performance before deployment.
In the bandit setting, \cite{min_etal2020}, \cite{boutilier2020differentiable} and \cite{kveton_etal2020} use policy gradient methods to optimize generalized Thompson sampling policies over a distribution of bandit instances.
Such approaches enable the efficient use of historical data; for example, \cite{kallus_uehara2020} develop off-policy policy gradient methods for logged trajectories, and \cite{chen_etal2019} have developed and successfully implemented an off-policy policy gradient-based recommendation system for YouTube. 
These studies belong to a broader literature on offline policy learning from bandit feedback in recommendation, search, and advertising \citep{dudik_etal2014,swaminathan_etal2015,vandenakker_etal2024}. 
However, in general, applying these methods when rewards are sparse and the time horizon is long, as in our work, is often challenging due to the high variance of policy gradient estimators. 
Indeed, standard likelihood ratio-based gradient estimators \citep{glynn1990likelihood, lecuyer1990unified} on which these methods rely accumulate noise from randomized action selection and oftentimes also from stochastic contexts in every time period.


\section{Bernoulli and Poisson Bandit Models} \label{sec:model}

In this section, we introduce a general discrete-time model for bandits with Bernoulli/binary rewards and its continuous-time Poisson counterpart. In Section \ref{sec:poissonlimittheory}, we will establish the connection between these models under hard luck scaling and sampling function regularity conditions. Section \ref{sec:bandit_examples} develops important examples within this general framework, including Beta-Bernoulli bandits with independent arms, logistic bandits, and logistic contextual bandits.

\subsection{Bernoulli Bandit Models in Discrete Time} \label{sec:discrete_time_Bernoulli_bandit}

We first describe the general framework for Bernoulli multi-armed bandit (MAB) models in discrete time, closely following the model of \emph{sequentially randomized Markov experiments} introduced by \cite{wager_etal2021}. 

Consider an experimenter who conducts a sequence of trials indexed by $r = 1, 2, \dots$. 
Each trial $r$ is associated with a \emph{type} $k \in \{1, \dots, K\}$. 
As will be discussed later (see Section \ref{subsec:LogisticContextualBandit}), the notion of trial type can encompass both the \emph{action} chosen by the experimenter and any exogenously determined \emph{context} relevant to the trial. 
(By contrast, the model of \cite{wager_etal2021} does not incorporate exogenously determined contexts; they only refer to the ``action'' chosen by the decision maker for a trial.)
The sequence of trial types is determined by a random mechanism, and we use $\chi(r)$ to denote the type of the $r$-th trial.
For bookkeeping, define the random variable $N_k(r)$ as the number of the first $r$ trials that are of type $k$:
\begin{align}
N_k(r) = \sum_{i=1}^r \mathbb{I}\left( \chi(i)=k \right) , \quad \text{for } k = 1, \dots, K, \text{ and } r = 1, 2, \dots \label{ndef}
\end{align} 

In our model here, each trial $r$ results in one of two possible outcomes: \emph{success} or \emph{failure}. Let $Y_k(r)$ be a binary random variable indicating the outcome of the $r$-th trial of type $k$, with $Y_k(r) = 1$ for success and $Y_k(r) = 0$ for failure. We may also refer to $Y_k(r)$ as the \emph{reward} for the $r$-th trial of type $k$. For convenience, define $Y(r)$ as the outcome of trial $r$, regardless of type:
\begin{align}
Y(r) = Y_1(N_1(r)) \mathbb{I}\left( \chi(r)=1 \right) + \cdots + Y_K(N_K(r)) \mathbb{I}\left( \chi(r)=K \right) , \quad \text{for } r = 1, 2, \dots \label{ydef}
\end{align}
The sequence $\chi(1), Y(1), \dots, \chi(r), Y(r)$ is called the \emph{history} of the first $r$ trials, or the \emph{complete history}, as opposed to the \emph{compressed history} defined below.

For record-keeping, we separate trials by type and summarize the results of the first $r$ trials by the statistics $(N(r), S(r)) = \bigl(N_k(r), S_k(r), \, k=1,\dots,K\bigr)$, where
\begin{align}
S_k(r) = \sum_{i=1}^{N_k(r)} Y_k(i), \quad \text{for } k = 1, \dots, K, \text{ and } r = 1, 2, \dots \label{sdef}
\end{align}
Here, $S_k(r)$ counts the number of successes among the $N_k(r)$ trials of type $k$ up to time $r$. For each $r$, let $H_r$ denote the set of all possible values of $(N(r), S(r))$, called the \emph{compressed $r$-histories}. That is, $H_r$ consists of all pairs of $K$-vectors $(n, s)$ such that $n$ and $s$ have non-negative integer components, the components of $n$ sum to $r$, and $s \leq n$ (componentwise). For completeness, let $H_0$ be the singleton set $\{(0,0)\}$, and define $H = H_0 \cup H_1 \cup \cdots$.

\noindent\textbf{Sampling functions.} \hspace{1mm} Let $\Delta$ denote the $K$-dimensional unit simplex, i.e., the set of all non-negative $K$-vectors summing to 1. A \emph{sampling function} $\Psi$ maps each $(n, s) \in H$ to a vector $\delta \in \Delta$, where $\delta_k$ is the conditional probability that the next trial will be of type $k$, given the compressed history $(n, s)$. This restricts attention to settings where the conditional distribution of the next trial type depends on the complete history only through $(N(r), S(r))$ — a restriction often justified by the sufficiency of these statistics for decision making, given the decision maker's model and objective.
In most applications, the sampling function is determined (at least in part) by the \emph{control policy} of a decision maker; see Section \ref{sec:bandit_examples} for examples. 

\noindent\textbf{Probabilistic assumptions.} Consider a sequence of trials generated according to a given sampling function $\Psi$. The probability law for the resulting history is specified as follows: for each $k = 1, \dots, K$ and $r = 0, 1, \dots$,
\begin{align}
\PP\{\chi(r+1) = k \mid \chi(1), Y(1), \dots, \chi(r), Y(r)\} & = \Psi_k(N(r), S(r)) \label{psidef} \\
\PP\{\chi(r+1) = k, Y(r+1) = 1 \mid \chi(1), Y(1), \dots, \chi(r), Y(r)\} & = \Psi_k(N(r), S(r)) \cdot p_k, \nonumber
\end{align}
where $\Psi(\cdot, \cdot) = (\Psi_1(\cdot, \cdot), \dots, \Psi_K(\cdot, \cdot))$ is the specified sampling function, and $p_1, \dots, p_K \in [0,1]$ are given constants. That is, 1) the types of successive trials are chosen randomly according to the sampling function and the compressed history, and 2) the outcome indicators $\{Y_1(\cdot)\}, \dots, \{Y_K(\cdot)\}$ are mutually independent i.i.d. sequences of Bernoulli random variables with success probabilities $p_1, \dots, p_K$, respectively.

\subsection{Poisson Bandit Models in Continuous Time} \label{sec:model_continuous}

The following continuous-time model is precisely analogous to the discrete-time model described in Section \ref{sec:discrete_time_Bernoulli_bandit}. In particular, it involves a similar notion of trial type, which may correspond to an action (arm) or a context-action pair, depending on the application. This generality allows us to model a wide range of real-time allocation and experimentation problems, extending beyond classical Poisson bandits \citep{presman1991poisson, keller2010strategic}.

\label{sec:poisson_model}

Consider an experimenter who continuously allocates sampling effort among $K$ trial types over time. At each instant, the experimenter divides their available sampling effort (or capacity) across the $K$ types, so that the sum of allocation fractions at any moment is $1$. Let $\widehat{U}_k(t)$ denote the cumulative allocation to type $k$ up to time $t \geq 0$, and let $\widehat{S}_k(t)$ be the number of observed successes of type $k$ up to time $t$. The total cumulative allocation across all types grows linearly with time $t$, so that $\mathbf{1}^\top \widehat{U}(t) = t$, where $\mathbf{1}$ is the $K$-dimensional vector of ones. 

Each type $k$ is associated with an unknown arrival rate $\lambda_k > 0$ for successes. Successes for type $k$ are generated by an independent Poisson process $Z_k$ with rate $\lambda_k$, so that
\begin{align}
    \widehat{S}_k(t) = Z_k(\widehat{U}_k(t)), \quad k = 1,\dots,K. \nonumber
\end{align}
So, the $\widehat{U}_k$ and $\widehat{S}_k$ are the continuous-time analogs of the Bernoulli model's $N_k(r)$ (number of trials) and $S_k(r)$ (number of successes).

\noindent\textbf{Sampling functions.} \hspace{1mm} We denote by $(u,s)$ a generic value for a pair $(\widehat{U}(t),\widehat{S}(t))$; as in the discrete-time setting, $(u,s)$ is called a \emph{compressed history} because it records only cumulative totals, without detailed ordering.

The final, crucial element of our Poisson bandit model is a \emph{sampling function} $\widehat{\Psi}$ that maps each compressed history $(u,s)$ to a vector $\delta \in \Delta$, the $K$-dimensional unit simplex defined in Section~\ref{sec:discrete_time_Bernoulli_bandit}. The structural distinction from the discrete-time model is that $\widehat{\Psi}(u,s)$ specifies a \emph{deterministic} allocation of the experimenter's sampling effort at the instant when the running totals equal $(u,s)$, rather than a probability distribution from which the next trial's type is randomly drawn. 
(Note that the discrete-time model carries an additional source of randomness from sampling itself, whereas in the continuous-time model the only stochasticity enters through the Poisson success processes.)

Taken together, the bandit processes $\widehat{U}$ and $\widehat{S}$ corresponding to a sampling function $\widehat{\Psi}$ are then governed by the stochastic integral equations:
\begin{align}
\widehat{U}(t) & = \int_0^t \widehat{\Psi}(\widehat{U}(v),\widehat{S}(v-)) dv, \quad t \ge 0, \label{sode1} \\
    \widehat{S}(t) & = Z(\widehat{U}(t)), \quad t \ge 0, \label{sode2}
\end{align}
where $Z_1, \dots,Z_K$ are the independent Poisson processes introduced above. The examples presented in Section \ref{sec:bandit_examples} will show that the sampling function $\widehat{\Psi}$ may incorporate more model elements than just the experimenter’s sampling effort allocation policy. 

Here, $\widehat{S}(v-)$ records the successes observed immediately before time $v$. Between successive successes, this count is fixed and the cumulative allocation process follows a deterministic ODE. Each new success changes the compressed history and may change the subsequent instantaneous allocation.

Throughout this paper, $D_m[a,\infty)$ denotes the space of functions with domain $[a,\infty)$ and range $\mathbb{R}^m$ (writing $D[a,\infty)$ when $m=1$), that are right-continuous and have limits from the left.
In particular, the $\widehat{U}$, $\widehat{S}$ and $Z$ here are all elements of $D_K[0,\infty)$.

From (\ref{sode1})-(\ref{sode2}), we see that $\widehat{U}$ is a solution to a stochastic ODE, expressed in integral form.
We use the following definition of what it means for a stochastic ODE of the form in (\ref{sode1})-(\ref{sode2}) to have a unique solution.
\begin{definition} \label{def:unique_solution}
    Let $(\Omega, \mathbb{F}, \mathbb{P})$ be a probability space with independent Poisson processes $Z_1,\dots,Z_K$ with corresponding rates $\lambda_1,\dots,\lambda_K$, and consider the stochastic ODE as expressed in (\ref{sode1})-(\ref{sode2}).
    We say that $\widehat{U}$ is a solution to (\ref{sode1})-(\ref{sode2}) if the equations are satisfied almost surely (a.s.) (for almost all sample paths of $Z$).
    We say that the solution is unique if the following holds:
    If $\widehat{U}^{\,1}$ and $\widehat{U}^{\,2}$ are any two solutions defined on the same probability space with the same $Z$, then $\widehat{U}^{\,1}(t) = \widehat{U}^{\,2}(t)$ for all $t \ge 0$ a.s.
\end{definition}

\begin{remark} \label{definition1_assumptionA}
    For the Poisson limit theory developed in this paper, we will work under Assumption \hyperref[A]{A}, which is introduced in Section \ref{sec:weak}.
    Under this assumption, the limit stochastic ODEs studied in this paper have unique solutions in the sense of Definition \ref{def:unique_solution}. 
    See Proposition \ref{prop:pathwise_uniqueness} in Appendix \ref{proof:uniqueness_SODE} for the formal uniqueness result.
\end{remark}

\subsection{An Equivalent Characterization of Continuous-Time Poisson Bandits} \label{sec:equivalent}

There is an equivalent characterization of the $\widehat{S}$ process from (\ref{sode1})-(\ref{sode2}), specifically that of a \textit{(multivariate) conditional intensity point process}, hereafter abbreviated as CIPP; see Chapter 7 of \cite{daley_etal2003} and Chapter 14 of \cite{daley_etal2008} for a detailed mathematical account.
This representation provides a likelihood function for the point process data (the times and types of the successes), which we will use extensively in Section \ref{sec:policy_gradient_continuous} to construct policy gradient estimates.


Specifically, consider a probability space $(\Omega, \mathbb{F}, \mathbb{P})$ with point process $\widehat{S} = (\widehat{S}_k, \, k = 1,\dots K)$, and consider the natural filtration (augmented by null sets) $\mathcal{F}^S = (\mathcal{F}^S_t, \, t \ge 0)$ defined by
\begin{align}
    \mathcal{F}^S_t = \sigma(\widehat{S}(v) : v \le t) \vee \sigma(\mathcal{N}), \label{augmented_filtration}
\end{align}
where $\mathcal{N} \subset \mathbb{F}$ is the collection of all $\mathbb{P}$-probability zero sets.
The point process $\widehat{S}$ is characterized uniquely by the \textit{compensator process} $\widehat{A}$ defined by $\widehat{A}_k(t) = \lambda_k \widehat{U}_k(t)$, where $\widehat{U}$ satisfies (\ref{sode1}) and evolves predictably in a deterministic (and unique) way in between event times. 
Moreover, from (\ref{sode1}), we see that the compensator process $\widehat{A}$ is a.s. absolutely continuous, and so the \textit{conditional intensity process} at time $t$ for trial type $k$ is given by:
\begin{align}
    \lim_{h \downarrow 0} \frac{1}{h} \EE[\widehat{S}_k(t+h) - \widehat{S}_k(t) \mid \mathcal{F}^S_{t-}] = \lambda_k \widehat{\Psi}_k(\widehat{U}(t),\widehat{S}(t-)), \label{conditional_intensity_process}
\end{align} 
where $\mathcal{F}^S_{t-} = \vee_{v < t} \mathcal{F}^S_{v}$.

\begin{remark} \label{marked_point_process}
    The multivariate CIPP is a special case of a marked point process with the following causal structure.
    The event times arrive according to the total conditional intensity process $\lambda^\top \widehat{\Psi}(\widehat{U}(t),\widehat{S}(t-)) = \sum_{k=1}^K \lambda_k \widehat{\Psi}_k(\widehat{U}(t),\widehat{S}(t-))$.
    Given the history just before an event at time $\tau$, the event is of type $k$ with probability $\lambda_k \widehat{\Psi}_k(\widehat{U}(\tau),\widehat{S}(\tau-))/\lambda^\top \widehat{\Psi}(\widehat{U}(\tau),\widehat{S}(\tau-))$.
\end{remark}

As mentioned previously, the CIPP characterization of $\widehat{S}$ will be crucial for our policy optimization application in Section \ref{policy_gradient_optimization} because given a sample path of $\widehat{S}$, we can directly write down its likelihood, which depends on the $\lambda_k$ and $\widehat{\Psi}_k$.
The following propositions establish the equivalence between the stochastic ODE and CIPP characterizations, and provide the likelihood expression based on the CIPP characterization.
In Proposition \ref{prop:conditional_intensity}, we first show that the unique solution to the stochastic ODE is a CIPP, and then provide the likelihood based on the CIPP characterization.
Then, in Proposition \ref{prop:stochastic_ode}, we establish the converse result that the CIPP is the unique solution to the stochastic ODE.
The proofs for both results are given in Appendix \ref{proof:conditional_intensity}.

\begin{prop} \label{prop:conditional_intensity}
    Let $(\widehat{U},\widehat{S})$ be the unique solution to the stochastic ODE in (\ref{sode1})-(\ref{sode2}).
    Then, $\widehat{S}$ is the CIPP characterized uniquely by the compensator process $\widehat{A}$ defined by $\widehat{A}_k(t) = \lambda_k \widehat{U}_k(t)$ for $k=1,\dots,K$, where $\widehat{U}$ evolves uniquely in between event times according to (\ref{sode1}) with the filtration $\mathcal{F}^S$ in (\ref{augmented_filtration}).
    Moreover, the likelihood for $\widehat{S}$ up to time $T$ is
    \begin{align}
        \mathcal{L}_T = \left( \prod_{i=1}^{\mathbf{1}^\top \widehat{S}(T)} \lambda_{\chi_i} \widehat{\Psi}_{\chi_i}(\widehat{U}(\tau_i),\widehat{S}(\tau_i-)) \right) \exp\left( - \sum_{k=1}^K \lambda_k \widehat{U}_k(T) \right), \label{CIPP_marked_likelihood}
    \end{align}
    where $\tau_i$ is the $i$-th success time for the $\mathbf{1}^\top \widehat{S}$ process (recall: $\mathbf{1}$ is the column vector of all ones), with $\tau_0 = 0$, and $\chi_i$ is the corresponding trial type for the $i$-th success.
\end{prop}

\begin{prop} \label{prop:stochastic_ode}
    Let $\widehat{S}$ be the CIPP determined by the compensator process $\widehat{A}$ defined by $\widehat{A}_k(t) = \lambda_k \widehat{U}_k(t)$, where $\widehat{U}$ evolves uniquely in between event times according to (\ref{sode1}), with the filtration $\mathcal{F}^S$ in (\ref{augmented_filtration}).
    Then, there exist independent Poisson processes $Z_k$ with corresponding rates $\lambda_k$ for $k = 1,\dots,K$, such that $(\widehat{U},\widehat{S})$ is the unique solution to the stochastic ODE in (\ref{sode1})-(\ref{sode2}).
\end{prop}

\section{Poisson Limit Theory} \label{sec:poissonlimittheory}

\subsection{A Sequence of Bernoulli Bandit Models}
\label{sec:scaled_model}

In this section, we describe the key features of the hard luck parameter regime that lead to the emergence of the Poisson limits that are central to this paper.
Consider a sequence of Bernoulli experiments indexed by a parameter $\gamma > 0$.
Here, all objects introduced in Section \ref{sec:discrete_time_Bernoulli_bandit} become indexed by a $\gamma$ superscript, and all future limits will be taken with respect to $\gamma \downarrow 0$.


The success probabilities for trial type $k$ satisfy:
\begin{align}
    \lim_{\gamma \downarrow 0} \frac{p_k^\gamma}{\gamma} = \lambda_k, \label{p_gamma}
\end{align}
with $\lambda_k > 0$ being a fixed constant and serving as the Poisson process arrival rate for trial type $k$.
The Bernoulli rewards for trials $r = 1,2,\dots$ are thus:
\begin{align*}
    Y_k^\gamma(r) \overset{\text{iid}}{\sim} \text{Ber}(p_k^\gamma).
\end{align*}

The compressed $r$-histories become $(N^\gamma(r),S^\gamma(r))=\bigl(N_k^\gamma(r),S_k^\gamma(r), \, k=1,\dots,K\bigr)$ with
\begin{align}
    N_k^\gamma(r) & = \sum_{i=1}^r \mathbb{I}\left( \chi^\gamma(i)=k \right)  \label{n_gamma} \\
    S_k^\gamma(r) & = \sum_{i=1}^{N_k^\gamma(r)} Y_k^\gamma(i), \label{s_gamma}
\end{align}
where $\chi^\gamma(r) \in \{1,\dots,K\}$ is the type of trial $r$.
Analogous to the setup in Section \ref{sec:discrete_time_Bernoulli_bandit}, the sampling function is given by
\begin{align}	
\PP\{\chi^\gamma(r+1)=k \mid \chi^\gamma(1),Y^\gamma(1),\dots ,\chi^\gamma(r),Y^\gamma(r)\} & = \Psi^\gamma_k(N^\gamma(r),S^\gamma(r)), \label{psidef_gamma}
\end{align}
with $Y^\gamma(i)$ defined in the same way as in (\ref{ydef}), except with all terms indexed by superscript $\gamma$.

\begin{remark} \label{gamma_dependence_of_sampling_function_remark}
The sampling function $\Psi^\gamma$ also has $\gamma$ dependence to allow the algorithms we study to be calibrated to the scale of the success probabilities in the hard luck parameter regime.
Such calibration provides a small amount of stability in the sampling behavior of these algorithms at the outset of bandit experiments, which will be useful for the limit theory in the following Section \ref{sec:weak}.
There are various alternative stabilization adjustments besides the ones we consider in Section~\ref{sec:bandit_examples}.
For example, one alternative is fixed uniform sampling until the first success of any type is encountered.
\end{remark}

\begin{remark} \label{initial_smoothing_sampling_behavior}
    As will be discussed in the following Section \ref{sec:weak} (see Assumption \hyperref[A]{A} and Proposition \ref{prop:generalSampling}), these stabilization adjustments yield a uniform lattice Lipschitz bound for the rescaled pre-limit sampling functions $\widehat{\Psi}^\gamma(u,s)$ (as in (\ref{psi_hat_gamma})), as well as Lipschitz continuity of the limit sampling function $\widehat{\Psi}(u,s)$ (as in Assumption \hyperref[A]{A}), in the cumulative allocation variables $u$.
    This ensures that the continuous-time Poisson limit approximation has mathematically well-defined dynamics, i.e., the stochastic ODE has a unique solution in the sense of Definition \ref{def:unique_solution} (see also Remark \ref{definition1_assumptionA}). 
\end{remark}

\subsection{Weak Convergence to the Poisson Limit}
\label{sec:weak}

In this section, we formalize the relationship between the discrete-time Bernoulli bandit models introduced in Section \ref{sec:discrete_time_Bernoulli_bandit} and the continuous-time Poisson bandit models introduced in Section \ref{sec:model_continuous}. Within the hard luck parameter regime that we described in Section \ref{sec:scaled_model}, we show that as the success probabilities decrease to zero, the suitably rescaled dynamics of a discrete-time Bernoulli bandit converge to those of a corresponding continuous-time Poisson bandit over time horizons scaling as the inverse of the success probabilities.


Here, we rescale the quantities defined in Section \ref{sec:scaled_model} and write them with a ``hat'' $\; \widehat{} \;\;$.
Corresponding to the compressed $r$-histories defined in (\ref{n_gamma})-(\ref{s_gamma}), we have $(\widehat{U}^\gamma(t),\widehat{S}^\gamma(t))=\bigl(\widehat{U}_k^\gamma(t),\widehat{S}_k^\gamma(t), \, k=1,\dots,K\bigr)$, with
\begin{align}
\widehat{U}_k^\gamma(t) & = \gamma N_k^\gamma(\lfloor t/\gamma \rfloor) \label{n_hat_gamma} \\
\widehat{S}_k^\gamma(t) & = S_k^\gamma(\lfloor t/\gamma \rfloor), \label{s_hat_gamma}
\end{align}
where time $t \ge 0$ is continuous.
The processes $\widehat{U}^\gamma$ and $\widehat{S}^\gamma$ both live in the space $D_K[0,\infty)$.
Analogous to the development in Section \ref{sec:poisson_model}, for type $k$, $\widehat{U}^\gamma_k$ is the cumulative allocation process and $\widehat{S}^\gamma_k$ is the success process.

Recall from (\ref{psidef_gamma}) that successive trial types use the sampling function $\Psi^\gamma$, which is allowed to depend on $\gamma$ as discussed in Remark \ref{gamma_dependence_of_sampling_function_remark}.
We define the corresponding rescaled sampling function $\widehat{\Psi}^\gamma$ by
\begin{align}
    \widehat{\Psi}_k^\gamma(u,s) = \Psi_k^\gamma( \lfloor u/\gamma \rfloor, s), \qquad u \in [0,\infty)^K, s \in \ZZ_+^K. \label{psi_hat_gamma}
\end{align}

Below, our main result for the paper, Theorem \ref{theorem1}, is obtained under the following Assumption \hyperref[A]{A}.
We provide sufficient conditions for verifying Assumption \hyperref[A]{A} in Proposition \ref{prop:generalSampling} further below.
In Section \ref{sec:bandit_examples}, we verify these conditions hold for the Beta-Bernoulli, logistic, and logistic contextual examples.
The proof of Theorem \ref{theorem1} can be found in Appendix \ref{pf:weakproofs}.

\vspace{3mm}

\begin{enumerate}
    \item[A.] \label{A} For each $k = 1,\dots,K$, any fixed $s \in \mathbb{Z}_+^K$, and each $T > 0$, $\widehat{\Psi}_k^\gamma(u,s)$ converges to a limit $\widehat{\Psi}_k(u,s)$ uniformly in $u \in [0,T]^K$ as $\gamma \downarrow 0$.
    Additionally, $u \mapsto \widehat{\Psi}_k(u,s)$ is Lipschitz continuous on $[0,T]^K$, and $\widehat{\Psi}_k$ takes values in $(0,1)$ everywhere.
\end{enumerate}

\vspace{3mm}
\begin{remark} \label{remark_strict_positivity}
    In Theorem \ref{theorem1}, Assumption \hyperref[A]{A} requires that the limit sampling function $\widehat{\Psi}_k(u,s)$ be strictly positive for all trial types $k = 1,\dots,K$ and all values $u \ge 0$ and $s \in \mathbb{Z}_+^K$. 
    This assumption is convenient for developing the weak convergence theory in Theorem \ref{theorem1}. 
    It is non-restrictive for all of the examples in Section \ref{sec:bandit_examples}.
    In those examples, for any trial type $k$, either $\widehat{\Psi}_k$ will be strictly positive everywhere or equal to zero everywhere; the trial type can simply be removed from consideration in the latter case.
\end{remark}

\begin{remark} \label{J_1_topology_remark}
Throughout this paper, unless otherwise stated, $D_m[a,\infty)$ is equipped with the multivariate (or strong) Skorohod $J_1$ topology, as defined in Chapter 3, Section 5 of \cite{ethier_etal1986}.
Cartesian products of such spaces are equipped with the product of their respective $J_1$ topologies.
Weak convergence is always denoted using $\Rightarrow$ for stochastic processes, random variables, and probability measures.
Complete mathematical details for $D_m[a,\infty)$ equipped with the $J_1$ topology, as well as the theory of weak convergence for such settings, can be found in Chapter 3 of \cite{ethier_etal1986}. 
\end{remark}

\begin{theorem} \label{theorem1}
Under Assumption \hyperref[A]{A}, one has the following:
\begin{align}
    (\widehat{U}^\gamma,\widehat{S}^\gamma) \Rightarrow (\widehat{U},\widehat{S}) \label{sode0}
\end{align} 
as $\gamma \downarrow 0$ in $D_{2K}[0,\infty)$, where $(\widehat{U},\widehat{S})$ is the unique solution to the stochastic ODE
\begin{align}
\widehat{U}(t) & = \int_0^t \widehat{\Psi}(\widehat{U}(v),\widehat{S}(v-)) dv, \quad t \ge 0, \label{eq:utilization_evolution} \\
\widehat{S}(t) & = Z(\widehat{U}(t)), \quad t \ge 0, \label{eq:success_evolution}
\end{align}
and the components $Z_1,\dots,Z_K$ of $Z$ are independent Poisson processes with parameters $\lambda_1,\dots,\lambda_K$, respectively.
Moreover, the process $\widehat{S}$ can be equivalently represented as a CIPP with compensator process $\lambda_k \widehat{U}_k(t)$ and conditional intensity process $\lambda_k \widehat{\Psi}_k(\widehat{U}(t),\widehat{S}(t-))$ at time $t$ for trial type $k$.
\end{theorem}

Theorem \ref{theorem1} establishes that under Assumption \hyperref[A]{A} and as $\gamma \downarrow 0$, the dynamics of the cumulative allocation processes and success processes $(\widehat{U}^\gamma,\widehat{S}^\gamma)$ of the Bernoulli bandit converge weakly to the corresponding processes $(\widehat{U},\widehat{S})$ of the Poisson bandit, as expressed in (\ref{sode0}).
The dynamics of the limit processes $(\widehat{U},\widehat{S})$ are precisely those of the Poisson bandit model introduced in Section \ref{sec:poisson_model}.
The evolution of the cumulative allocation process $\widehat{U}$ depends on the sampling function $\widehat{\Psi}$ and $(\widehat{U},\widehat{S})$, as expressed in (\ref{eq:utilization_evolution}).
The evolution of the success process $\widehat{S}$ can be viewed either as: 1) a Poisson process $Z$ with time index run according to the cumulative allocation $\widehat{U}$, as in (\ref{eq:success_evolution}), or 2) as a CIPP, as described in Section \ref{sec:equivalent}. 

The validity of Theorem \ref{theorem1} hinges on Assumption \hyperref[A]{A}, which stipulates uniform convergence of the rescaled sampling functions $\widehat{\Psi}^\gamma$ in \eqref{psi_hat_gamma} on compact subsets of their domain, along with strict positivity and Lipschitz continuity of the limiting sampling function $\widehat{\Psi}$.   
In Proposition \ref{prop:generalSampling} below, we provide verifiable sufficient conditions for Assumption~\hyperref[A]{A}. 

\begin{prop} \label{prop:generalSampling}
For each $k = 1,\dots,K$ and any fixed $s \in \mathbb{Z}_+^K$, suppose the following two conditions are satisfied.
\begin{enumerate}
  \item[(i)] \textnormal{(pointwise convergence)} For each $u \in [0,\infty)^K$, $\widehat{\Psi}_k^\gamma(u,s) \to \widehat{\Psi}_k(u,s)$ as $\gamma \downarrow 0$, with $\widehat{\Psi}_k(u,s) \in (0,1)$.
  \item[(ii)] \textnormal{(equi-Lipschitz continuity)} For each $T > 0$, there exist $L < \infty$ and $\gamma_0 > 0$ such that
  \[
  |\Psi_k^\gamma(n,s) - \Psi_k^\gamma(n',s)| \le L \gamma \| n - n' \|_2
  \]
  for all $n,n' \in \mathbb{Z}_+^K \cap [0,T/\gamma]^K$ and $\gamma \le \gamma_0$.
\end{enumerate}
Then, Assumption~\hyperref[A]{A} is satisfied.
\end{prop} 

Condition \emph{(i)} identifies the limiting sampling function. Condition \emph{(ii)} controls how quickly the sampling function can change as cumulative allocation increases: with successes $s$ fixed, one additional failed trial changes the sampling probability by at most $L \gamma$ on the specified compact set. A new success may still change the instantaneous allocation abruptly; no continuity in the integer-valued $s$ is required. The lattice Lipschitz bound in \emph{(ii)}, together with the vanishing rounding error, turns pointwise convergence into uniform convergence and ensures well-defined allocation dynamics between successes in the limit system.
The proof of Proposition~\ref{prop:generalSampling} is given in Appendix~\ref{app:sampling_func_conv}.

\begin{remark} \label{batched_updating_remark_1}
    In Appendix~\ref{sec:batched_updates}, we show how Theorem \ref{theorem1} extends to policies with batched updating, i.e., the algorithm is updated with the most recently acquired data in batches.
    We consider a particularly simple and natural batched updating strategy, which is to update after every $b$ successes.
    This updating strategy automatically adapts to the natural time scale over which the dynamics evolve in the hard luck parameter regime, without needing to know anything about the success probabilities $p_1,\dots,p_K$.
    Using this updating strategy, in the limit of small success probabilities (as $\gamma \downarrow 0$), we obtain an Euler discretization of the stochastic ODE in (\ref{eq:utilization_evolution})-(\ref{eq:success_evolution}), where the sampling function $\widehat{\Psi}$ (the allocation of experimentation capacity) is held fixed in between updates.
    
    It is also natural to consider updating, for example, after every $c/(\min_k p_k)$ trials, for some fixed $c > 0$, though one would need an estimate of $\min_k p_k$.
    Updating more frequently after every $o(1/(\min_k p_k))$ trials yields the same limit Poisson bandit as in Theorem \ref{theorem1} for fully sequential policies (without batched updating).
\end{remark}

\section{Examples and Approximating a Given Bernoulli Bandit} \label{sec:bandit_examples}


Here, we apply the framework of Section \ref{sec:model} and the limit theory of Section \ref{sec:poissonlimittheory} to three representative examples based on variations of Thompson sampling, each increasing in generality and practical relevance.
For each example, we first introduce the discrete-time Bernoulli model and its sampling function, and then construct a sequence of such models in the hard luck parameter regime of Section \ref{sec:scaled_model}. 
We establish the convergence and regularity of sampling functions specified by Assumption \hyperref[A]{A} using the sufficient conditions of Proposition \ref{prop:generalSampling}, and then invoke Theorem \ref{theorem1} to identify the limit continuous-time Poisson bandit.
This connects Beta-Bernoulli bandits to Gamma-Poisson bandits (Section \ref{example:beta-bernoulli}), logistic bandits to Poisson regression bandits (Section \ref{example:logistic-bandit}), and logistic contextual bandits to Poisson contextual bandits (Section \ref{example:logistic-contextual-bandit}).
Finally, in Section \ref{sec:poisson_analog}, we discuss how to approximate a single given discrete-time Bernoulli bandit (covering the examples in Sections \ref{example:beta-bernoulli}-\ref{example:logistic-contextual-bandit} as special cases) by a continuous-time Poisson bandit.
We also assess the approximation quality numerically.


\subsection{Example 1: From Beta-Bernoulli to Gamma-Poisson Bandits} \label{example:beta-bernoulli}
\label{sec:gamma_poisson_example}
\label{sec:sampling_independent}
\label{eg:bbb_scaled}

\noindent\textbf{Discrete-time model.} \quad
Here, each arm $k$ has an unknown success probability $p_k$.
For Thompson sampling \citep{thompson1933likelihood,russo2017tutorial}, prior uncertainty about each $p_k$ is quantified by a $\text{Beta}(\alpha_k, \beta_k)$ prior.
After $n_k$ trials and $s_k$ successes from those trials, each of which is Bernoulli with success probability $p_k$, the posterior distribution is $\text{Beta}(\alpha_{k} + s_k, \beta_{k} + n_k - s_k)$.
(Here, we adopt a frequentist view of regret performance; the Bayesian framework is used only to quantify uncertainty and facilitate the exploration mechanism of Thompson sampling.)

In this setting of a \textit{Beta-Bernoulli bandit}, Thompson sampling selects arms by sampling success probabilities $\tilde{p}_k$ from the current posterior of each arm $k$ and selecting the arm $\argmax_k \tilde{p}_k$.
So, the discrete-time sampling function is
\begin{equation} \label{eq:beta_bernoulli_sampling}
\Psi_k(n,s) = \mathbb{P}\left(\text{Beta}(\alpha_{k} + s_k, \beta_{k} + n_k - s_k) > \max_{k' \neq k} \, \text{Beta}(\alpha_{k'} + s_{k'}, \beta_{k'} + n_{k'} - s_{k'})\right).
\end{equation}

\noindent\textbf{Scaling and convergence.} \quad
To apply the limit theory, we construct a sequence of Beta-Bernoulli bandits indexed by $\gamma \downarrow 0$, with success probabilities $p^\gamma = (p_1^\gamma,\dots,p_K^\gamma)$ satisfying $p_k^\gamma / \gamma \to \lambda_k$ for some fixed $\lambda_k > 0$ for each $k$, as in \eqref{p_gamma}. 
For the prior of each arm $k$, we set $\alpha_k = \alpha_0$ with fixed $\alpha_0 > 0$, and we set $\beta_k = b/\gamma$ with fixed $b > 0$.
Then, the Beta prior mean is of order $\gamma$, which matches that of the success probabilities $p^\gamma_k$.
This match in scaling allows the limit sampling function to be Lipschitz continuous in the cumulative allocations $u$ in a neighborhood of $u = 0$; see Proposition \ref{prop:KarmedDBBM} below.
Recall that such Lipschitz continuity is mathematically convenient and ensures that the stochastic ODE of the limit Poisson bandit has a unique solution in the sense of Definition \ref{def:unique_solution}.

Using the rescaling in \eqref{psi_hat_gamma} and the discrete-time sampling function in \eqref{eq:beta_bernoulli_sampling}, the rescaled pre-limit sampling function for arm $k$ and the system indexed by $\gamma$ is
\begin{align} 
    \widehat{\Psi}^\gamma_k(u,s) = \PP\Big( \textnormal{Beta}(\alpha_0+s_k, b/\gamma + \lfloor u_k/\gamma \rfloor - s_k) > \max_{k' \ne k} \, \textnormal{Beta}(\alpha_0+s_{k'}, b/\gamma + \lfloor u_{k'}/\gamma \rfloor - s_{k'})\Big). \label{betabernoulli-gamma-samplingfunction}
\end{align}
Finally, the desired sampling function convergence is established in the following Proposition \ref{prop:KarmedDBBM}, whose proof is provided in Appendix \ref{pf:KarmedDBBM}.
\begin{prop}\label{prop:KarmedDBBM} For the system indexed by $\gamma$, consider $\widehat{\Psi}_k^\gamma(u,s)$ from \eqref{betabernoulli-gamma-samplingfunction}.
Then, for each $k = 1,\dots,K$ (with $K \ge 2$), $s \in \mathbb{Z}_+^K$ and $T > 0$, $\widehat{\Psi}_k^\gamma(u,s) \to \widehat{\Psi}_k(u,s)$ uniformly in $u$ on $[0,T]^K$ as $\gamma \downarrow 0$, where
\begin{align}
    \widehat{\Psi}_k(u,s) = \PP\Big( \textnormal{Gamma}(\alpha_0+s_k,b + u_k) > \max_{k' \ne k} \, \textnormal{Gamma}(\alpha_0+s_{k'},b + u_{k'})\Big). \label{gammasamplingfunction}
\end{align}
Moreover, $u \mapsto \widehat{\Psi}_k(u,s)$ is Lipschitz continuous and $\widehat{\Psi}_k(u,s) \in (0,1)$ on $[0,T]^K$. 
\end{prop}

\noindent\textbf{Continuous-time model.} \quad
Proposition \ref{prop:KarmedDBBM} ensures that Assumption \hyperref[A]{A} is satisfied.
Then, Theorem \ref{theorem1} applied with the rescaled pre-limit and limit sampling functions in (\ref{betabernoulli-gamma-samplingfunction}) and (\ref{gammasamplingfunction}) implies that the rescaled pre-limit bandit processes converge weakly to that of a limit Gamma-Poisson bandit with unknown arrival rate $\lambda_k$ for each arm $k$.
Analogous to the discrete-time setup, prior uncertainty about $\lambda_k$ is quantified by a $\text{Gamma}(\alpha_k, \beta_k)$ prior. The conjugate prior structure ensures that after a cumulative allocation of $u_k$ units of sampling effort and observation of $s_k$ successes (Poisson distributed), the posterior is $\mathrm{Gamma}(\alpha_k + s_k, \beta_k + u_k)$. (For simplicity, in the limit above, the Gamma prior parameters are $\alpha_k=\alpha_0$ and $\beta_k=b$ for all arms.) 
As reflected in \eqref{gammasamplingfunction}, the limit sampling function allocates instantaneous sampling effort to each arm equal to the posterior probability that the arm has the highest arrival rate.

\subsection{Example 2: From Logistic to Poisson Regression Bandits} \label{example:logistic-bandit}
\label{sec:poisson_regression_example}
\label{sec:sampling_GLMdet}
\label{eg:glm_scaled_1}

\noindent\textbf{Discrete-time model.} \quad
To model settings where arms are characterized by features and may be statistically dependent, we use a logistic bandit formulation \citep{kveton2020randomized}. 
For the logistic bandit, each arm $k$ corresponds to a known feature vector $x^{(k)}$ and has success probability
\begin{align}
p_k(\theta) = (1 + e^{-\theta^\top x^{(k)}})^{-1}, \label{p_k_logistic_success_probability_definition}
\end{align}
where $\theta$ is an unknown parameter vector common to all arms.
This model allows data from all arms to be pooled to learn a common regression parameter, thus allowing information about one arm to inform the success probability estimates of other arms depending on their geometric orientation.

For Thompson sampling in this setting, a Bayesian model is used to quantify uncertainty in $\theta$.
We use a Laplace approximation to approximate general posterior distributions \citep{russo2017tutorial}.
Here, the Laplace approximation consists of a multivariate Gaussian distribution with mean vector $\hat{\theta}(n,s)$ and covariance matrix $\hat{C}^{-1}(n,s)$ given by:
\begin{align}
& \hat{\theta}(n,s) = \arg\min_\theta \left\{ \sum_{k=1}^K \left[ (n_k+\beta_0)\log(1 + e^{\theta^\top x^{(k)}}) - (s_k+\alpha_0)\,\theta^\top x^{(k)} \right] + \frac{c}{2}\|\theta_{1:d}\|_2^2 \right\} \label{eq:logistic_bandit_estimator} \\
& \hat{C}(n,s) = \sum_{k=1}^K (n_k+\beta_0)\,[(1 + e^{-\hat{\theta}^\top x^{(k)}})(1 + e^{\hat{\theta}^\top x^{(k)}})]^{-1} x^{(k)} x^{(k)\top} + c \begin{bmatrix} 0 & 0 \\ 0 & I_d \end{bmatrix}. \label{eq:logistic_bandit_cov}
\end{align}
Here, $\hat{\theta} := [\hat{\theta}_0, \hat{\theta}_1, \ldots, \hat{\theta}_d]^\top$, where $\hat{\theta}_0$ is the estimated intercept and $\hat{\theta}_{1:d} := [\hat{\theta}_1, \ldots, \hat{\theta}_d]^\top$ are the estimated feature coefficients. Similarly, $x^{(k)} := [1, x^{(k)}_1, \ldots, x^{(k)}_d]^\top$, where $x^{(k)}_{1:d} := [x^{(k)}_1, \ldots, x^{(k)}_d]^\top$ are the features.
In (\ref{eq:logistic_bandit_estimator})-(\ref{eq:logistic_bandit_cov}), $\alpha_0$ and $\beta_0$ (satisfying $0 < \alpha_0 < \beta_0$) can be interpreted as (prior) pseudo-success and pseudo-trial counts; they guarantee a unique finite minimizer $\hat\theta$ and a nonsingular $\hat C$ for every possible history, including before any success is observed. 
The constant $c > 0$ is a ridge penalty parameter that regularizes the non-intercept feature coefficients.
(It also prevents the covariance matrix from becoming singular, particularly when the design matrix is ill-conditioned or when some arms have been rarely sampled.)

We implement a version of Thompson sampling that in each time period samples a parameter vector $\tilde{\theta}$ from the current multivariate Gaussian distribution of the Laplace approximation and chooses the arm with the highest success probability $\argmax_k p_k(\tilde{\theta})$ (as defined in (\ref{p_k_logistic_success_probability_definition})) corresponding to the sampled $\tilde{\theta}$.
So, the discrete-time sampling function is
\begin{equation} \label{eq:logistic_bandit_sampling}
\Psi_k(n,s) = \mathbb{P}\left(\tilde{\theta}\,^\top x^{(k)} > \max_{k' \neq k} \, \tilde{\theta}\,^\top x^{(k')} \mid \tilde{\theta} \sim \mathcal{N}(\hat{\theta}(n,s), \hat{C}(n,s)^{-1})\right).
\end{equation}

\noindent\textbf{Scaling and convergence.} \quad
To construct a sequence in the hard luck parameter regime while retaining the logistic model, we hold the feature vectors and unknown parameter vector $\theta$ fixed, and we add $\log\gamma$ to the intercept. 
For each arm $k$, the resulting success probability is
\begin{align}
    p_k^\gamma = \frac{1}{1 + \exp(-\log(\gamma)-\theta^\top x^{(k)})}. \label{logistic_bandit_1}
\end{align}
As before, $p_k^\gamma$ satisfies the limit in (\ref{p_gamma}), now with
\begin{align}
\lim_{\gamma \downarrow 0} \frac{p_k^\gamma}{\gamma} = \exp(\theta^\top x^{(k)}) =: \lambda_k. \label{logistic_bandit_2}
\end{align}

We calibrate the policy along this sequence by scaling the ``prior'' trial count as $\beta_0 = b/\gamma$ for fixed $b > 0$, while holding the ``prior'' success count $\alpha_0 > 0$ and ridge penalty $c > 0$ fixed. 
Thus, the ``prior'' success fraction $\alpha_0/\beta_0$ is of order $\gamma$, which matches that of the success probabilities $p^\gamma_k$.
As in the Beta-Bernoulli and Gamma-Poisson bandit example in Section \ref{example:beta-bernoulli}, this match in scaling allows the limit sampling function to be Lipschitz continuous in the cumulative allocations $u$ in a neighborhood of $u = 0$; see Proposition \ref{prop:detLA_sampling} below.
Again, we recall that such Lipschitz continuity is mathematically convenient and ensures that the stochastic ODE of the limit Poisson bandit has a unique solution in the sense of Definition \ref{def:unique_solution}.

Then, the rescaled pre-limit sampling function for arm $k$ and the system indexed by $\gamma$ is
\begin{align} 
\widehat{\Psi}^\gamma_k(u,s) = \PP\left(\theta^{\top} x^{(k)} > \max_{k'\neq k} \, \theta^{\top} x^{(k')} \mid \theta \sim \cN\bigl(\hat{\theta}^\gamma(u,s), (\hat{C}^\gamma(u,s))^{-1}\bigr)\right), \label{eq:LA_sampling}
\end{align}
where $\hat{\theta}^\gamma(u,s)$ and $\hat{C}^\gamma(u,s)$ are as defined in (\ref{eq:logistic_bandit_estimator}) and (\ref{eq:logistic_bandit_cov}), with $n$ replaced by $\lfloor u/\gamma \rfloor$ according to (\ref{psi_hat_gamma}).
To establish convergence of the rescaled sampling function $\widehat{\Psi}^\gamma_k$ as $\gamma \downarrow 0$, we first analyze the asymptotic behavior of the estimator $\hat{\theta}^\gamma(u,s)$ as $\gamma \downarrow 0$. 
Lemma \ref{lemma:conv_estimator} below, which is based on results in \cite{owen2007infinitely}, shows that $\hat{\theta}^\gamma$ asymptotically decomposes into a constant vector plus $\log \gamma$ in the intercept.
The proof of Lemma \ref{lemma:conv_estimator} is provided in Appendix \ref{app:sampling_convergence_logistic}.
Because the sampling function depends only on relative differences $\theta^\top x^{(k)} - \theta^\top x^{(k')}$ between arms $k$ and $k'$, the intercept term cancels out, leaving the limit sampling function dependent only on $\hat{\theta}_{1:d}$.
\begin{lema} \label{lemma:conv_estimator} 
Let $\hat{\theta}$ solve the Poisson regression problem with ridge penalty $c > 0$, i.e.,
\begin{equation} \label{eq:pois_theta}
\hat{\theta} = \arg\min_\theta \left\{ \sum_{k=1}^K \bigl[(u_k+b) e^{\theta^\top x^{(k)}} - (s_k +\alpha_0) \theta^\top x^{(k)}\bigr] + \frac{c}{2}\|\theta_{1:d}\|_2^2 \right\}.
\end{equation}
Then, $\hat{\theta}^\gamma - \bigl(\hat{\theta} + [\log \gamma, 0, \ldots, 0]^\top\bigr) \to 0$ as $\gamma \downarrow 0$.
\end{lema}

Finally, the desired sampling function convergence is established in the following Proposition \ref{prop:detLA_sampling}, whose proof is provided in Appendix \ref{app:sampling_convergence_prop}.
\begin{prop} \label{prop:detLA_sampling} 
Suppose $K \ge 2$ and that each arm is uniquely optimal for some coefficient vector.
For the system indexed by $\gamma$, consider $\widehat{\Psi}^\gamma_k(u,s)$ from (\ref{eq:LA_sampling}).
Let $\hat{\theta} = [\hat{\theta}_0, \hat{\theta}_{1:d}]^\top$ solve \eqref{eq:pois_theta} and define:
\begin{align}
& \hat{C} = \sum_{k=1}^K (u_k+b) e^{x^{(k)\top} \hat{\theta}} x^{(k)} x^{(k)\top} + c \begin{bmatrix} 0 & 0 \\ 0 & I_d \end{bmatrix} \label{eq:limit_covariance} \\ 
& \widehat{\Psi}_k(u,s) = \PP\left( \theta_{1:d}^{\top} \, x^{(k)}_{1:d} > \max_{k'\neq k} \, \theta_{1:d}^{\top} \, x^{(k')}_{1:d} \mid \theta \sim \cN(\hat{\theta}, \hat{C}^{-1})\right). \label{eq:limit_logistic_sampling}
\end{align}
Then, for each $k = 1,\dots,K$, $s \in \mathbb{Z}_+^K$ and $T > 0$, $\widehat{\Psi}^\gamma_k(u,s) \to \widehat{\Psi}_k(u,s)$ uniformly in $u$ on $[0,T]^K$ as $\gamma \downarrow 0$.
Moreover, $u \mapsto \widehat{\Psi}_k(u,s)$ is Lipschitz continuous and $\widehat{\Psi}_k(u,s) \in (0,1)$ on $[0,T]^K$. 
\end{prop}


\noindent\textbf{Continuous-time model.} \quad
Proposition \ref{prop:detLA_sampling} ensures that Assumption \hyperref[A]{A} is satisfied.
Then, Theorem \ref{theorem1} applied with the rescaled pre-limit and limit sampling functions in (\ref{eq:LA_sampling}) and (\ref{eq:limit_logistic_sampling}) implies that the rescaled pre-limit bandit processes converge weakly to that of a limit Poisson regression bandit with arrival rate $\lambda_k = e^{\theta^\top x^{(k)}}$ for each arm $k$.
Using the Laplace approximation for posterior uncertainty in $\theta$ conditional on data $(u,s)$, we obtain a Gaussian distribution with mean $\hat{\theta}(u,s)$ and covariance $\hat{C}(u,s)^{-1}$ given by \eqref{eq:pois_theta} and \eqref{eq:limit_covariance}, respectively.
Here, as in the discrete-time model, we introduce prior pseudo-allocation $b$ and successes $\alpha_0$ to guarantee existence of the minimizer $\hat{\theta}$ and a nonsingular $\hat{C}$ for every possible history. 
Similar to the Gamma-Poisson bandit from Section \ref{example:beta-bernoulli}, as reflected in (\ref{eq:limit_logistic_sampling}), the limit sampling function here allocates instantaneous sampling effort to each arm equal to the approximate posterior (via Laplace approximation) probability that the arm has the highest arrival rate.

\subsection{Example 3: From Logistic Contextual to Poisson Contextual Bandits} \label{example:logistic-contextual-bandit}
\label{sec:poisson_contextual_example}
\label{subsec:LogisticContextualBandit}
\label{eg:glm_scaled_2}

\noindent\textbf{Discrete-time model.} \quad
In many settings where bandit experiments arise, the experimenter observes a stochastic context $j$ at the start of each trial and then chooses an action $a$ conditional on the context \citep{auer2002finite,langford_etal2007,li2010contextual}. 
Here, trial types are defined as context-action pairs $k = (j,a)$, where $j \in \{1,\dots,J\}$ indexes contexts and $a \in \{1,\dots,A\}$ indexes actions available to the decision-maker, resulting in $K = JA$ total trial types.
Independent of all else, each context $j$ is observed with known probability $q_j > 0$ in each trial.
Then, the corresponding feature vectors are $x^{(k)}$.
Besides these aspects, the setup is the same as that of the logistic bandit in Section \ref{example:logistic-bandit}.


The sampling function uses the same ridge-regularized estimator and covariance matrix as in the logistic bandit:
\begin{equation} \label{eq:logit_context_sampling_func}
\Psi_k(n,s) = q_j \cdot \mathbb{P}\left(\theta^\top x^{(k)} > \max_{a' \neq a} \theta^\top x^{(j,a')} \mid \theta \sim \mathcal{N}(\hat{\theta}(n,s), \hat{C}(n,s)^{-1})\right),
\end{equation}
where $q_j$ is the probability of encountering context $j$, and $\hat{\theta}(n,s)$ and $\hat{C}(n,s)$ are given by \eqref{eq:logistic_bandit_estimator} and \eqref{eq:logistic_bandit_cov}, respectively. 

\noindent\textbf{Scaling and convergence.} \quad
To construct a sequence in the hard luck regime, we hold the context probabilities $q_j$, feature vectors, and unknown parameter vector $\theta$ fixed.
Analogous to the rescaling of the logistic bandit in Section \ref{example:logistic-bandit}, we add $\log\gamma$ to the intercept (for every context-action pair).
Thus, (\ref{logistic_bandit_1}) and (\ref{logistic_bandit_2}) continue to hold.
We also use the same prior scaling $\beta_0 = b/\gamma$ and fixed $\alpha_0 > 0$ and $c > 0$ from Section \ref{example:logistic-bandit}.
So, only the within-context comparisons and the factors $q_j$ distinguish the sampling functions.
Then, the rescaled pre-limit sampling function for trial type $k = (j,a)$ and the system indexed by $\gamma$ is
\begin{align}
\widehat{\Psi}^\gamma_k(u,s) = q_j \cdot \PP\left(\theta^{\top} x^{(k)} > \max_{a'\ne a} \, \theta^{\top} x^{(j,a')} \mid \theta \sim \cN\bigl(\hat{\theta}^\gamma(u,s), (\hat{C}^\gamma(u,s))^{-1}\bigr)\right), \label{rescaled-pre-limit-sampling-function-logistic-contextual}
\end{align}
where $\hat{\theta}^\gamma(u,s)$ and $\hat{C}^\gamma(u,s)$ are as defined in (\ref{eq:logistic_bandit_estimator}) and (\ref{eq:logistic_bandit_cov}), with $n$ replaced by $\lfloor u/\gamma \rfloor$ according to (\ref{psi_hat_gamma}).

So, the setup here is just a slight modification of that of Section \ref{example:logistic-bandit}.
Therefore, the desired sampling function convergence in Corollary \ref{corollary-logistic-contextual-bandit} below follows directly from Proposition \ref{prop:detLA_sampling}.
\begin{coro} \label{corollary-logistic-contextual-bandit}
Suppose $K \ge 2$ and that each action is uniquely optimal within its context for some coefficient vector.
For the system indexed by $\gamma$, consider $\widehat{\Psi}^\gamma_k(u,s)$ from (\ref{rescaled-pre-limit-sampling-function-logistic-contextual}).
Let $\hat{\theta}=[\hat{\theta}_0, \hat{\theta}_{1:d}]^\top$ and $\hat{C}$ be given by \eqref{eq:pois_theta} and \eqref{eq:limit_covariance}, respectively. 
Define the limit sampling function for trial type $k = (j,a)$:
\begin{align}
 \widehat{\Psi}_k(u,s)& = q_j \cdot \PP\bigl( \theta_{1:d}^{\top} \, x^{(k)}_{1:d} > \max_{a'\neq a} \, \theta_{1:d}^{\top} \, x^{(j,a')}_{1:d} \mid~\theta \sim  \cN(\hat{\theta},\hat{C}^{-1} )  \bigr). \label{eq:limit_contextual_sampling}
\end{align}
Then, for each $k = 1,\dots,K$, $s \in \mathbb{Z}_+^K$ and $T > 0$, $\widehat{\Psi}^\gamma_k(u,s) \to \widehat{\Psi}_k(u,s)$ uniformly in $u$ on $[0,T]^K$ as $\gamma \downarrow 0$. 
Moreover, $u \mapsto \widehat{\Psi}_k(u,s)$ is Lipschitz continuous and $\widehat{\Psi}_k(u,s) \in (0,1)$ on $[0,T]^K$.
\end{coro}


\noindent\textbf{Continuous-time model.} \quad
Analogous to the theoretical development in Section \ref{example:logistic-bandit}, Corollary \ref{corollary-logistic-contextual-bandit} ensures that Assumption \hyperref[A]{A} is satisfied.
Then, Theorem \ref{theorem1} applied with the rescaled pre-limit and limit sampling functions in (\ref{rescaled-pre-limit-sampling-function-logistic-contextual}) and (\ref{eq:limit_contextual_sampling}) implies that the rescaled pre-limit bandit processes converge weakly to that of a limit Poisson contextual bandit with arrival rate $\lambda_k = e^{\theta^\top x^{(k)}}$ for each context action pair $k = (j,a)$, where context $j$ is observed at the known rate $q_j > 0$.
The sampling function in \eqref{eq:limit_contextual_sampling} combines this context observation rate with comparisons among actions within the same context, using the limiting estimator and covariance from Section \ref{example:logistic-bandit}.


\subsection{The Poisson Analog of a Bernoulli Bandit} \label{sec:poisson_analog}


In this section, we discuss a useful way to apply the Poisson limit theory developed in the previous sections to approximate the dynamics of a single given discrete-time Bernoulli bandit.
We call such an approximating continuous-time Poisson bandit the \textit{Poisson analog} of the corresponding discrete-time Bernoulli bandit.
Along the way, we also establish a useful invariance result for multiplicative rescaling of the $\gamma$-parameterization used in the previous sections.

Suppose we are given a single discrete-time Bernoulli bandit system characterized by an instance $p = (p_1, \dots, p_K)$, sampling function $\Psi(n,s,\beta)$, and time horizon $R$.
Here, we keep track of the dependence of the sampling function on additional parameter $\beta \ge 0$.
When working with sequences of discrete-time Bernoulli bandit models and sampling functions indexed by $\gamma \downarrow 0$, $\beta$ captures the dependence of the discrete-time (not rescaled) sampling function $\Psi^\gamma$ on $\gamma$.
As we will see, this more explicit parameterization allows us to identify how the limit sampling function changes under different $\gamma$ indexing choices. 

Suppose that the instance $p$ and sampling function $\Psi(n,s,\beta)$ are particular elements in a sequence of instances $p^\gamma = (p_1^\gamma, \dots, p_K^\gamma)$ and sampling functions $\Psi(n,s,b/\gamma)$, with fixed $b \ge 0$, that satisfy the hard luck scaling and Assumption \hyperref[A]{A} as $\gamma \downarrow 0$.
Specifically, suppose that for each $k = 1,\dots,K$, $s \in \mathbb{Z}_+^K$ and $T > 0$, we have $p_k^\gamma/\gamma \to \lambda_k$ and that $\widehat{\Psi}^\gamma_k(u, s, b) := \Psi_k(\lfloor u/\gamma \rfloor, s, b/\gamma)$ converges to a limit sampling function $\widehat{\Psi}_k(u,s,b)$ uniformly in $u \in [0,T]^K$ as $\gamma \downarrow 0$.
These conditions are satisfied by all three examples from Sections \ref{example:beta-bernoulli}, \ref{example:logistic-bandit} and \ref{example:logistic-contextual-bandit}.

\begin{remark}
    As will be useful below, the limit sampling function $\widehat{\Psi}(u,s,b)$ satisfies scale invariance in $u$ and $b$.
    Specifically, for any $u \in [0,\infty)^K$, $s \in \mathbb{Z}_+^K$, $b \ge 0$ and $c > 0$, 
    \begin{align}
        \widehat{\Psi}(u/c,s,b/c) = \widehat{\Psi}(u,s,b). \label{joint-homogeneity}
    \end{align}
\end{remark}

With the above setup, Theorem \ref{theorem1} supports using a continuous-time Poisson bandit to approximate the given discrete-time Bernoulli bandit.
However, if we wish to apply the limit approximation given only a single instance $p$, sampling function $\Psi(n,s,\beta)$, and time horizon $R$, we need to specify the $\gamma$ index.
Given the convergence $p_k^\gamma/\gamma \to \lambda_k$, it is natural to choose some index $\gamma^* > 0$, from which we have $\lambda^*_k = p_k / \gamma^*$ for each $k$, as well as $b = \beta \gamma^*$. 
Then, we say that the $\gamma^*$-\textit{Poisson analog}, corresponding to the given discrete-time Bernoulli bandit, is the continuous-time Poisson bandit with arrival rates $\lambda^*_k$, limit sampling function $\widehat{\Psi}(u,s,\beta \gamma^*)$, and (continuous) time horizon $R \gamma^*$.

\begin{remark}
    Outside of the current section, we will refer to ``the Poisson analog'' throughout the paper without explicit reference to the chosen index, e.g., $\gamma^*$. 
    In the current section, we explicitly reference the chosen index for clarity of exposition.
\end{remark}

\begin{remark}
    The choice of index $\gamma^*$ does not affect the approximation quality of the Poisson analog; a different choice is just a reindexing of the sequence of discrete-time Bernoulli bandit systems.
    Approximation quality is determined by the sizes of the given success probabilities $p$, sampling function $\Psi$ and time horizon $R$.
\end{remark}

Crucially, the choice of index $\gamma^*$ is not unique, and it is natural to wonder if the resulting approximation provided by the Poisson analog changes for different choices.
Fortunately, the quantities describing the regret of the systems remain invariant to indexing choice.
(See Remark \ref{remark:pseudo-regret} below for the definition of regret for a discrete-time Bernoulli bandit and a continuous-time Poisson bandit.)
This \textit{regret invariance} property uses the following Proposition \ref{prop:equivalence_scaling} below, which establishes the distributional equivalence of continuous-time Poisson limit systems under time and arrival rate rescalings.
The proof of Proposition \ref{prop:equivalence_scaling} is provided in Appendix \ref{proof:equivalence_scaling}.

\begin{prop} \label{prop:equivalence_scaling}
Suppose the stochastic ODE in \eqref{sode1}-\eqref{sode2} admits a unique solution in the sense of Definition \ref{def:unique_solution} for the sampling functions considered below (as holds under Assumption \hyperref[A]{A}; see Remark \ref{definition1_assumptionA}). Let $\widehat{U}$ and $\widehat{S}$ be the unique solution generated from a sampling function $\widehat{\Psi}(u,s)$ via \eqref{sode1}-\eqref{sode2} with Poisson processes $Z_1,\dots,Z_K$ having rates $\lambda_1,\dots,\lambda_K$. Given a constant $c > 0$, consider the rescaled sampling function
\begin{align}
    (u,s) \mapsto \widehat{\Psi}(u/c, s), \nonumber
\end{align}
and let $\widetilde{U}$ and $\widetilde{S}$ be the processes generated from this rescaled sampling function via the same equations \eqref{sode1}-\eqref{sode2}, but with Poisson processes $\widetilde{Z}_1, \dots, \widetilde{Z}_K$ having rates $\lambda_1/c, \dots, \lambda_K/c$.
Then, the processes $(\widehat{U}(t), \widehat{S}(t), \, t \ge 0)$ and $(c^{-1}\widetilde{U}(ct), \widetilde{S}(ct), \, t \ge 0)$ have the same distribution in $D_{2K}[0, \infty)$. 
\end{prop}

Below, we explain the regret invariance property discussed above and provide the theoretical justification for it.
Let $(\widehat{U},\widehat{S})$ be the process of the $\gamma^*$-Poisson analog, i.e., $(\widehat{U},\widehat{S})$ satisfies the stochastic ODE of the form in (\ref{sode1})-(\ref{sode2}) with arrival rates $\lambda^*_k$, limit sampling function $\widehat{\Psi}(u,s,\beta \gamma^*)$, and (continuous) time horizon $R \gamma^*$.
Now, choose a different index $\widetilde{\gamma} = c \gamma^*$ for some $c > 0$. 
Then, we have arrival rates $\widetilde{\lambda}_k = \lambda^*_k/c$ for each $k$.
Correspondingly, let $(\widetilde{U},\widetilde{S})$ be the process of the $\widetilde{\gamma}$-Poisson analog, i.e., $(\widetilde{U},\widetilde{S})$ satisfies the stochastic ODE of the form in (\ref{sode1})-(\ref{sode2}) with arrival rates $\widetilde{\lambda}_k$, limit sampling function $\widehat{\Psi}(u,s,\beta \widetilde{\gamma})$, and (continuous) time horizon $R \widetilde{\gamma}$.

Note that the limit sampling function of the $\widetilde{\gamma}$-Poisson analog satisfies:
\begin{align}
    \widehat{\Psi}(u,s,\beta \widetilde{\gamma}) = \widehat{\Psi}(u,s,\beta c \gamma^*) = \widehat{\Psi}(u/c,s,\beta \gamma^*), \nonumber
\end{align}
where the second equality follows from (\ref{joint-homogeneity}).
Then, using the distributional equivalence in Proposition \ref{prop:equivalence_scaling}, we have for the processes in $D_{2K}[0,\infty)$:
\begin{align}
\left(\lambda_k^*\widehat{U}_k(t \gamma^*),\,\widehat{S}_k(t \gamma^*),\, k=1,\dots,K, \, t \ge 0\right) & \overset{d}{=} \left(\lambda^*_k c^{-1} \widetilde{U}_k(c t \gamma^*),\,\widetilde{S}_k(c t \gamma^*),\, k=1,\dots,K, \, t \ge 0\right) \nonumber \\
& = \left(\widetilde{\lambda}_k\widetilde{U}_k(t \widetilde{\gamma}),\,\widetilde{S}_k(t \widetilde{\gamma}),\, k=1,\dots,K, \, t \ge 0\right). \label{regret-invariance-Poisson-bandit}
\end{align}
Taking $t = r = 1,2,\dots$ and assuming the Poisson limit theory is accurate, (\ref{regret-invariance-Poisson-bandit}) provides a distributional approximation of the quantities $(p_k N_k(r), \, S_k(r), \, k = 1,\dots,K, \, r = 1,2,\dots)$ that describe the regret of the original given discrete-time Bernoulli bandit.
So, we have established the regret invariance property, and thus any choice of $\gamma^* > 0$ in the Poisson analog construction can be used to approximate the regret of the given discrete-time Bernoulli bandit.

\begin{remark} \label{remark:pseudo-regret}
For the Bernoulli bandit and Poisson bandit models, respectively, the (pseudo-)regret is defined as:
\begin{align}
    & \sum_{k=1}^K N_k(R) \bigl( (\max_{k'} p_{k'}) - p_k \bigr) = R (\max_{k'} p_{k'}) - \sum_{k=1}^K p_k N_k(R) \nonumber \\
    & \sum_{k=1}^K \widehat{U}_k(T) \bigl( (\max_{k'} \lambda_{k'}) - \lambda_k \bigr) = T (\max_{k'} \lambda_{k'}) - \sum_{k=1}^K \lambda_k \widehat{U}_k(T). \nonumber
\end{align}
For contextual bandits, the trial types are context-action pairs $k = (j,a)$, and the maxima are over the actions $a$.
\end{remark}

\vspace{3mm}

\noindent\textbf{Summary Table for Poisson Analog.} \quad 
As an organizational tool, in Table \ref{tab:poisson_analog_correspondence}, we summarize the construction of the Poisson analog for the three examples in Sections \ref{example:beta-bernoulli}, \ref{example:logistic-bandit} and \ref{example:logistic-contextual-bandit}. 

\begin{table}[h]
\centering
\caption{Correspondence between discrete-time Bernoulli bandits and their Poisson analogs.}
\label{tab:poisson_analog_correspondence}
\normalsize
\setlength{\tabcolsep}{7pt}
\renewcommand{\arraystretch}{1.3}
\raggedright
\begin{tabular}{>{\raggedright\arraybackslash}m{2.2cm}>{\raggedright\arraybackslash}m{6.25cm}>{\raggedright\arraybackslash}m{6.75cm}}
\toprule
\textbf{Model} & \textbf{Bernoulli Bandit (discrete-time)} & \textbf{Poisson Analog (continuous-time)} \\
\midrule
\textbf{Beta-Bernoulli Bandit} & \textbf{Success probability:} $p_k$ \newline \textbf{Sampling function:} prior distribution $\text{Beta}(\alpha_0, \beta_0)$; sampling function given by \eqref{eq:beta_bernoulli_sampling} & \textbf{Arrival rate:} $\lambda^*_k = p_k/\gamma^*$ \newline \textbf{Sampling function:} prior distribution $\text{Gamma}(\alpha_0, b)$ with $b = \beta_0 \gamma^*$; sampling function given by \eqref{gammasamplingfunction} \\
\midrule
\textbf{Logistic Bandit} & \textbf{Success probability:} $p_k$ \newline \textbf{Sampling function:} pseudo-pulls $\beta_0$ and pseudo-successes $\alpha_0$; parameter estimator and precision matrix given by \eqref{eq:logistic_bandit_estimator} and \eqref{eq:logistic_bandit_cov}; sampling function given by \eqref{eq:logistic_bandit_sampling} & \textbf{Arrival rate:} $\lambda^*_k = p_k/\gamma^*$ \newline \textbf{Sampling function:} pseudo-allocation $b=\beta_0\gamma^*$ and pseudo-successes $\alpha_0$; parameter estimator and precision matrix given by \eqref{eq:pois_theta} and \eqref{eq:limit_covariance}; sampling function given by \eqref{eq:limit_logistic_sampling} \\
\midrule
\textbf{Logistic Contextual Bandit} & \textbf{Success probability:} $p_k$ where trial type $k = (j,a)$ and context $j$ appears with probability $q_j$ \newline \textbf{Sampling function:} pseudo-pulls $\beta_0$ and pseudo-successes $\alpha_0$; parameter estimator and precision matrix same as Logistic Bandit; sampling function given by \eqref{eq:logit_context_sampling_func} & \textbf{Arrival rate:} $\lambda^*_k = p_k/\gamma^*$ where trial type $k = (j,a)$ and context $j$ appears with probability $q_j$ \newline \textbf{Sampling function:} pseudo-allocation $b=\beta_0\gamma^*$ and pseudo-successes $\alpha_0$; parameter estimator and precision matrix same as Poisson Regression Bandit; sampling function given by \eqref{eq:limit_contextual_sampling} \\
\bottomrule
\end{tabular}
\end{table}

\noindent\textbf{Numerical Validation of Poisson Analog.} \quad 
Here, we illustrate the approximation accuracy of the Poisson analog, as well as the invariance to the choice of $\gamma^*$ discussed earlier.
We consider a 2-armed Beta-Bernoulli bandit with a Beta$(1,1)$ prior for each arm (Proposition \ref{prop:KarmedDBBM}) and examine four distinct success probability regimes: $p = (p_1,p_2) \in \{(0.004,0.006), (0.04,0.06), (0.08,0.12), (0.2,0.3)\}$. For each regime, we compare the discrete-time Bernoulli bandit with its Poisson analog, constructed using scaling parameters $\gamma^* \in \{0.1, 0.01, 0.001\}$. All experiments are based on $10,000$ independently generated sample paths over a (discrete) time horizon of $R = 10,000$ trials.

\begin{figure}[h]
    \centering
    \includegraphics[width=0.9\textwidth]{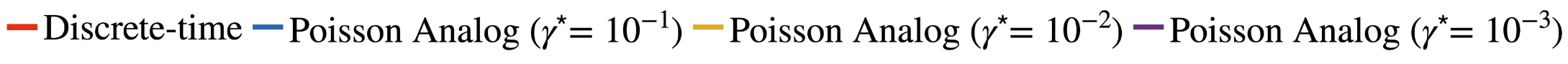}\\
    \subfloat[$ (p_1,p_2) = (0.004, 0.006)$ ]    {\includegraphics[width=0.29\textwidth]{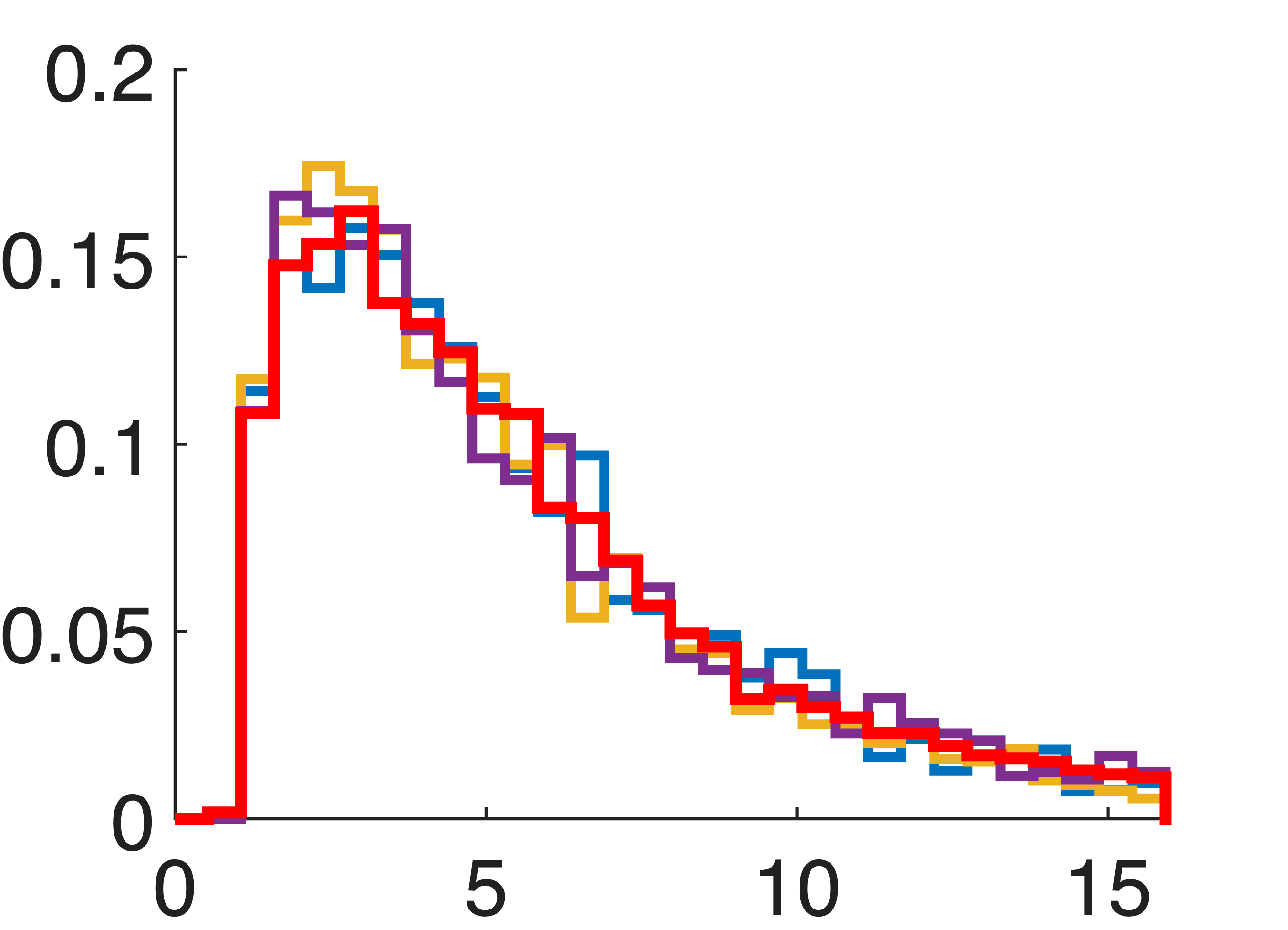}}
    \subfloat[$(p_1,p_2)= (0.04,0.06 ) $ ]{\includegraphics[width=0.29\textwidth]{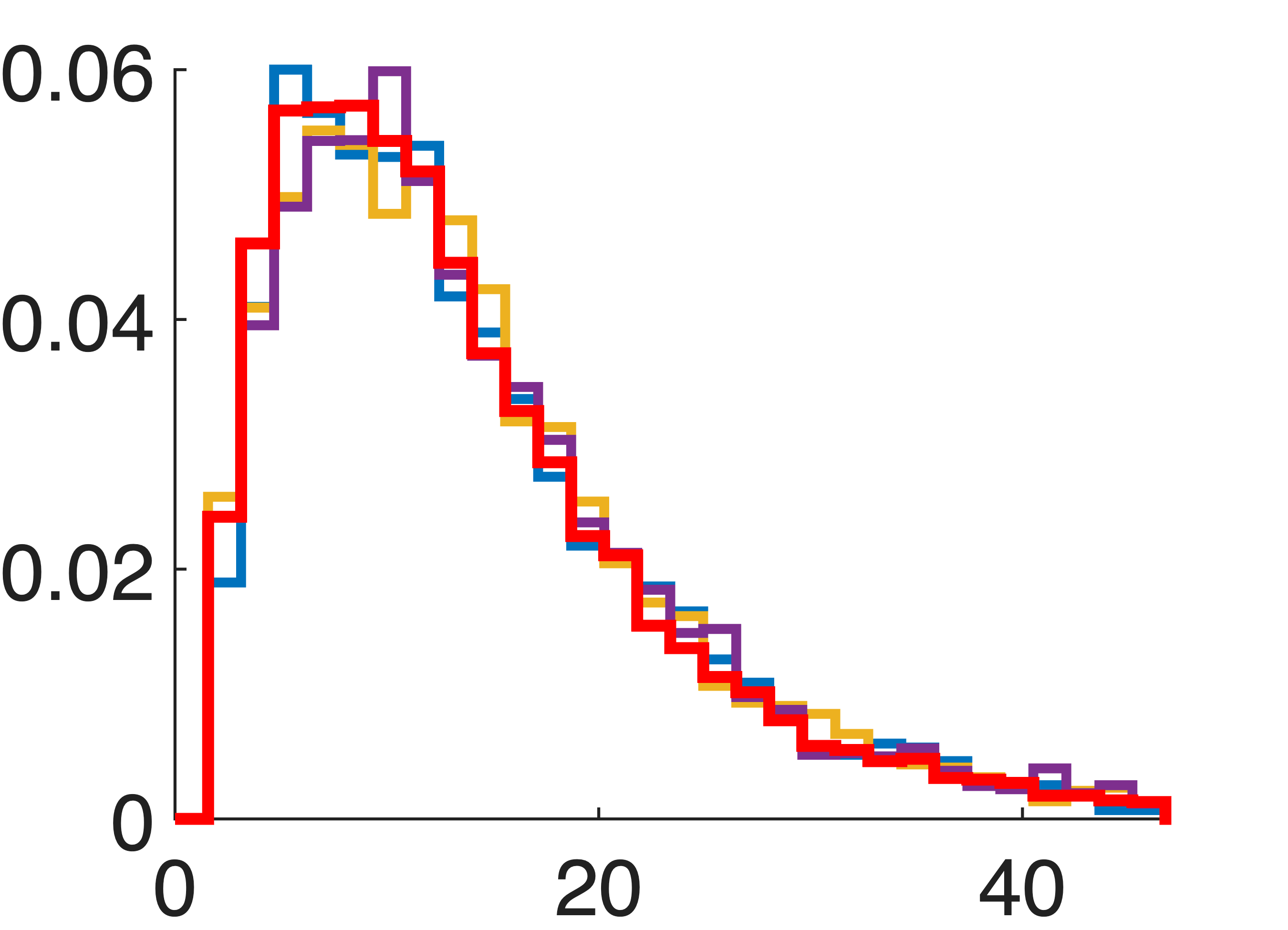}}\\
     \subfloat[$(p_1,p_2)= (0.08,0.12 ) $ ]{\includegraphics[width=0.29\textwidth]{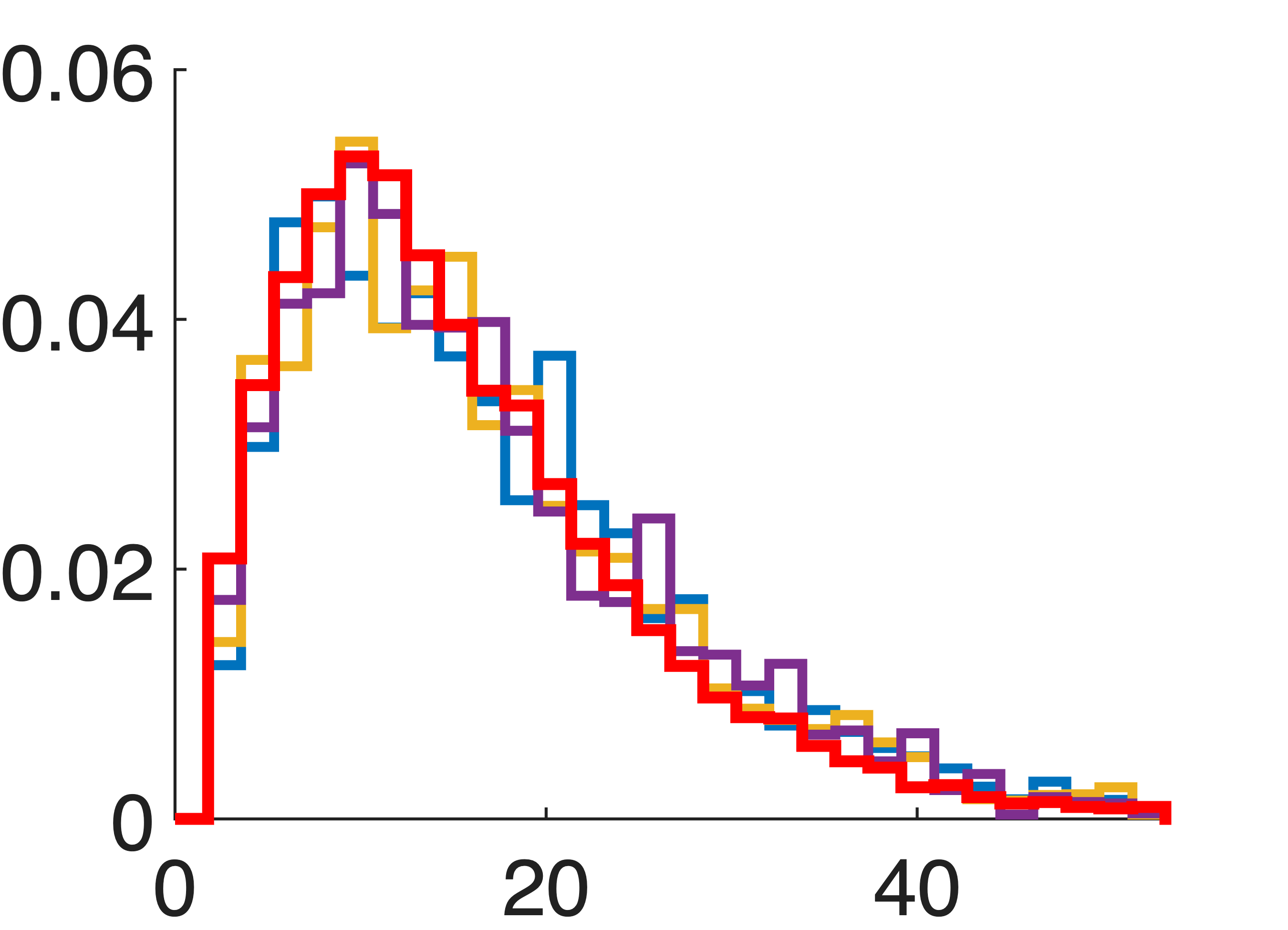}}
     \subfloat[$ (p_1,p_2) = (0.2, 0.3)$ ]    {\includegraphics[width=0.29\textwidth]{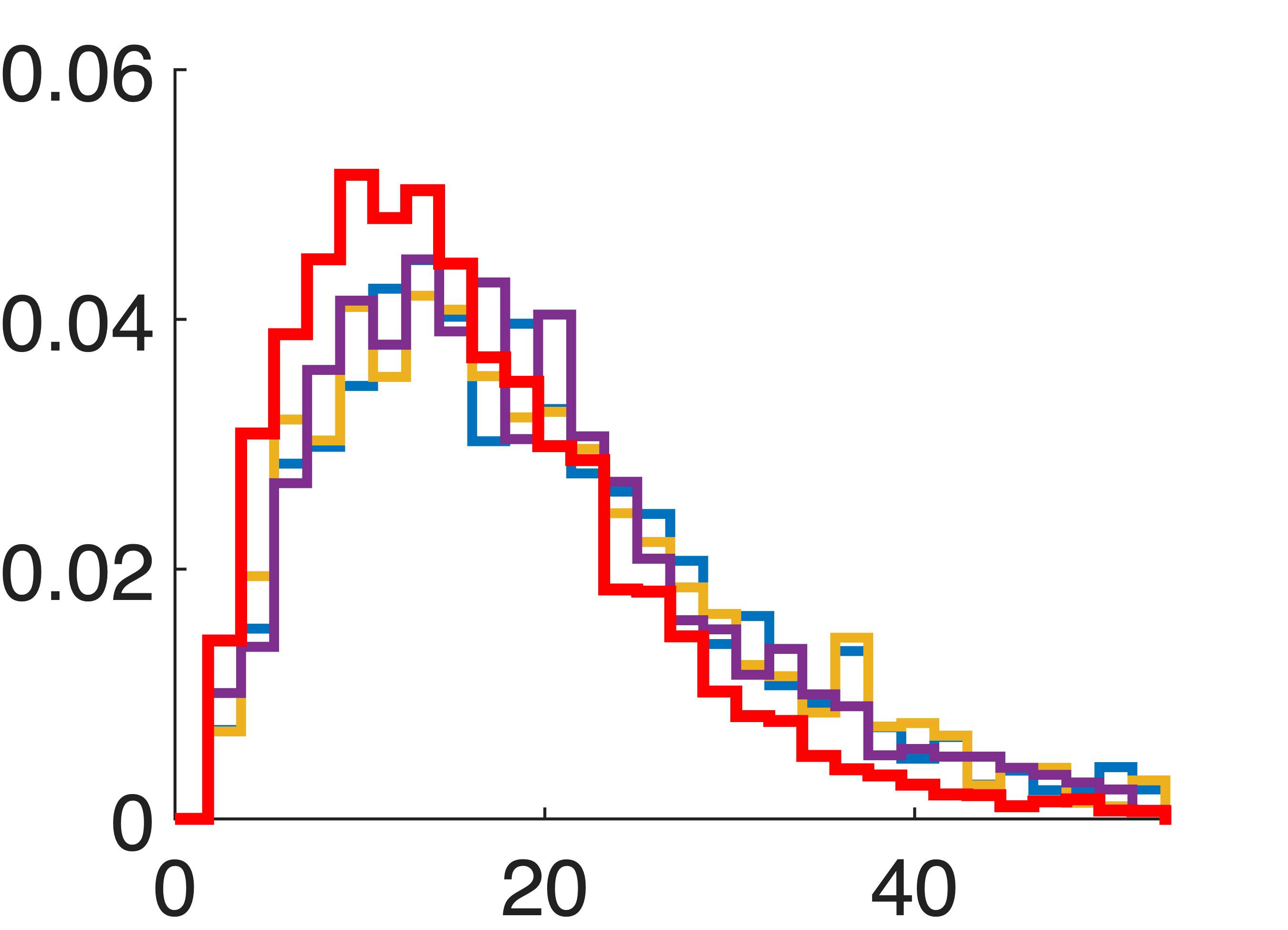}}
\linebreak 
\caption{
 Distribution of cumulative regret at $R = 10{,}000$: (a) $(p_1,p_2)=(0.004,0.006)$, (b) $(0.04,0.06)$, (c) $(0.08,0.12)$, (d) $(0.2,0.3)$. For small success probabilities, the discrete-time and Poisson analog distributions are nearly identical. As expected, the approximation accuracy decreases for larger success probabilities in (d).
}
    \label{fig:regret_distribution}
\end{figure}

Figure \ref{fig:regret_distribution} shows histograms of cumulative regret at time horizon $R = 10,000$. 
For small $p$ values ($p = (0.004,0.006)$ and $(0.04,0.06)$), the discrete-time Bernoulli bandit and its Poisson analog produce nearly identical histograms. 
Moreover, the close alignment of the histograms across different $\gamma^*$ values supports the invariance discussed earlier.
For intermediate $p$ values like $p = (0.08,0.12)$, we still have accurate approximations. 
However, as the success probabilities increase, accuracy degrades gradually, and noticeable differences emerge for larger $p$ values like $p = (0.2,0.3)$.

\section{Application: Policy Gradient Optimization} 
\label{policy_gradient_optimization}

In Section \ref{sec:poisson_analog}, we described a general scheme for replacing or approximating a Bernoulli bandit model by its Poisson approximation, i.e., Poisson analog. 
Here, we apply that scheme to develop improved methodology for offline tuning of sampling-based bandit algorithms.

Offline evaluation and tuning allow practitioners to compare policy configurations before committing limited resources to online experiments. At Spotify, historical interaction logs are used to evaluate recommendation systems with different features and hyperparameters, helping identify promising configurations for online testing \citep{gruson_etal2019}. For news recommendation at Yahoo, \citet{li2010contextual} tune exploration parameters in $\epsilon$-greedy and UCB policies by replaying randomized interaction logs. For playlist recommendation at Deezer, \citet{bendada_etal2020} use a simulator fitted to historical interactions to compare exploration probabilities, exploration durations, and Thompson sampling priors, and subsequently test a subset of Thompson sampling designs online.

For simulation-based offline tuning, we consider bandit policies with parameterized sampling functions whose parameters can be tuned with respect to a given \textit{offline tuning distribution} (OTD), which is a distribution over realistic bandit instances (for example, constructed using historical data).
Offline tuning proceeds by drawing bandit instances from the OTD, simulating and evaluating the performance of the bandit policy on each instance, and adjusting the sampling function parameters to improve the performance averaged over the OTD instances.
Policy gradient methods make these adjustments using estimated performance gradients \citep{kveton_etal2020,min_etal2020}.
The deployed policy then uses the tuned parameters (which are held fixed during the deployment), with the allocation decisions continuing to adapt to observed outcomes during operation along each trajectory.
(We assume that offline tuning and deployment instances follow the same distribution; robustness to distribution shift is outside the scope of this paper.)

In Sections \ref{sec:policy_gradient_discrete} and \ref{sec:policy_gradient_continuous}, we discuss the discrete-time Bernoulli and continuous-time Poisson approaches for policy gradient estimation. 
We provide conditions in Section \ref{sec:transfer} under which we can transfer parameters computed using the Poisson approach to the Bernoulli setting for deployment. 
In Section \ref{sec:PG_numercal}, we illustrate the substantial improvement in offline tuning capability provided by our Poisson approach compared to the Bernoulli approach.
Specifically, we compare the regret reduction and computational cost of the two tuning approaches applied to the adjustable Thompson sampling (ATS) algorithm.
ATS is a version of the Thompson sampling algorithm with tunable parameters that allow the posterior distributions to be reshaped, thus providing improved performance in accordance with a given OTD.


\subsection{Policy Gradients for Bernoulli Bandits} \label{sec:policy_gradient_discrete}

For the discrete-time Bernoulli bandit, we are given an OTD $\nu_{\text{Ber}}$ from which we can draw Bernoulli bandit instances $p = (p_1, \dots, p_K)$ (i.e., Bernoulli success probabilities for the $K$ trial types).
We are also given a discrete-time sampling function $\Psi(n,s \, ; \, \sigma)$ parameterized by a vector $\sigma \in \mathbb{R}^{d_\sigma}$, where $d_\sigma$ is the dimension of the policy parameter vector.
The formulation in this section can accommodate the examples in Section \ref{sec:bandit_examples} through the known structure of how the $p_k$, $\Psi_k$, $k = 1, \dots,K$, are related.

Our goal is to tune $\sigma$ to maximize the expected cumulative successes (which is equivalent to minimizing expected regret; see Remark \ref{remark:pseudo-regret}) over a discrete-time horizon of $R$, for instances $p$ averaged with respect to the OTD $\nu_{\text{Ber}}$.
This can be expressed as $\max_\sigma J_{\text{Ber}}(\sigma)$, with
\begin{align}
J_{\text{Ber}}(\sigma) = \int \sum_{k = 1}^K p_k \mathbb{E}_{p,\sigma}\left[ N_k(R) \right] \nu_{\text{Ber}}(dp), \label{opt_discrete}
\end{align}
where for each instance $p$, $(N,S)$ evolves according to the Bernoulli bandit with discrete-time sampling function $\Psi(n,s \, ; \, \sigma)$ (as described in Section \ref{sec:discrete_time_Bernoulli_bandit}), and $\mathbb{E}_{p,\sigma}$ denotes expectation corresponding to instance $p$ and parameter setting $\sigma$.

To optimize $J_{\text{Ber}}(\sigma)$, we focus on estimating $\nabla_\sigma J_{\text{Ber}}(\sigma)$, where $\nabla_\sigma$ denotes the gradient with respect to $\sigma$.
Interchanging derivative and expectation in $\nabla_\sigma J_{\text{Ber}}(\sigma)$, we have
\begin{align}
\nabla_\sigma \int \sum_{k = 1}^K p_k \mathbb{E}_{p,\sigma}\left[ N_k(R) \right] \nu_{\text{Ber}}(dp) = \int \nabla_\sigma \sum_{k = 1}^K p_k \mathbb{E}_{p,\sigma}\left[ N_k(R) \right] \nu_{\text{Ber}}(dp). \label{opt_discrete_gradient}
\end{align}
The outer integral on the right-hand side of (\ref{opt_discrete_gradient}) can be approximated by sampling instances $p \sim \nu_{\text{Ber}}$ and averaging over them.
So, estimating $\nabla_\sigma J_{\text{Ber}}(\sigma)$ boils down to being able to estimate
\begin{align}
    \nabla_\sigma \sum_{k = 1}^K p_k \mathbb{E}_{p,\sigma}\left[ N_k(R) \right] \label{grad_discrete}
\end{align}
for each sampled instance $p$.

Using the likelihood ratio approach for gradient estimation, an \emph{unbiased} estimator for (\ref{grad_discrete}) constructed from a single trajectory of $(N,S)$ is
\begin{align}
    G_{\text{Ber}}(\sigma) = \sum_{r=0}^{R-1} \left(\sum_{k=1}^K \frac{\nabla_\sigma \Psi_k(N(r),S(r) \, ; \, \sigma)}{\Psi_k(N(r),S(r) \, ; \, \sigma)} \, \mathbb{I}\left( \chi(r+1)=k \right) \right) \cdot \sum_{i = r+1}^R p_{\chi(i)}, \label{unbiased_discrete}
\end{align}
where $\chi(r) \in \{1,\dots,K\}$ is the type of trial $r$.
For trial $r+1$, we use $\sum_{i=r+1}^{R} p_{\chi(i)}$ as the reward-to-go, where we use realized trajectories of trial type selections and the mean reward (success probability) of each selected type.
For each selected type, using the mean reward instead of realized reward provides stability and variance reduction.

The discrete-time Bernoulli optimization procedure is given in Algorithm \ref{alg1} below.
To estimate the gradient at a particular parameter value $\sigma'$, we compute and average $G_{\text{Ber}}(\sigma')$ in (\ref{unbiased_discrete}) over $L$ instances $p \sim \nu_{\text{Ber}}$ and $M$ simulated trajectories $(N,S)$ for each instance.



\subsection{Policy Gradients for Poisson Bandits} \label{sec:policy_gradient_continuous}

For the continuous-time Poisson bandit, we are given an OTD $\nu_{\text{Poi}}$ from which we can draw Poisson bandit instances $\lambda = (\lambda_1, \dots, \lambda_K)$ (i.e., Poisson arrival rates of successes for the $K$ trial types).
We are also given a continuous-time sampling function $\widehat{\Psi}(u,s \, ; \, \sigma)$ parameterized by a vector $\sigma \in \mathbb{R}^{d_\sigma}$.
Our proposed methodology in this section can accommodate the examples in Section \ref{sec:bandit_examples} through the known structure of how the $\lambda_k$, $\widehat{\Psi}_k$, $k = 1, \dots,K$, are related.

As in the discrete-time Bernoulli setting, our goal here is to tune $\sigma$ to maximize the expected cumulative successes over a continuous-time horizon of $T$, for instances $\lambda$ averaged with respect to the OTD $\nu_{\text{Poi}}$.
This can be expressed as $\max_\sigma J_{\text{Poi}}(\sigma)$, with
\begin{align}
    J_{\text{Poi}}(\sigma) = \int \sum_{k=1}^K \lambda_k \EE_{\lambda,\sigma}\left[ \widehat{U}_k(T) \right] \nu_{\text{Poi}}(d\lambda), \label{opt_continuous}
\end{align}
where for each instance $\lambda$, $(\widehat{U},\widehat{S})$ evolves according to the Poisson bandit with continuous-time sampling function $\widehat{\Psi}(u,s \, ; \, \sigma)$ (as described in Sections \ref{sec:poisson_model} and \ref{sec:equivalent}), and $\mathbb{E}_{\lambda,\sigma}$ denotes expectation corresponding to instance $\lambda$ and parameter setting $\sigma$.

To optimize $J_{\text{Poi}}(\sigma)$, we focus on estimating $\nabla_\sigma J_{\text{Poi}}(\sigma)$. 
Analogous to the discrete-time Bernoulli setting, this boils down to being able to estimate
\begin{align}
    \nabla_\sigma \sum_{k=1}^K \lambda_k \EE_{\lambda,\sigma}\left[ \widehat{U}_k(T) \right] \label{grad_continuous}
\end{align}
for each sampled instance $\lambda$.

Here, we use the likelihood ratio approach for gradient estimation, leveraging the CIPP characterization and likelihood in Section \ref{sec:equivalent} and Proposition \ref{prop:conditional_intensity}.
From this, an \emph{unbiased} estimator for (\ref{grad_continuous}) constructed from a single trajectory of $(\widehat{U},\widehat{S})$ is
\begin{align}
    G_{\text{Poi}}(\sigma) & = \sum_{i=1}^{\mathbf{1}^\top \widehat{S}(T)} \Bigg( \frac{\nabla_\sigma \widehat{\Psi}_{\chi_i}(\widehat{U}(\tau_i),\widehat{S}(\tau_i-) \, ; \, \sigma) + \nabla_u \widehat{\Psi}_{\chi_i}(\widehat{U}(\tau_i),\widehat{S}(\tau_i-) \, ; \, \sigma) \cdot \nabla_\sigma \widehat{U}(\tau_i)}{\widehat{\Psi}_{\chi_i}(\widehat{U}(\tau_i),\widehat{S}(\tau_i-) \, ; \, \sigma)} \nonumber \\
    & \qquad \qquad \qquad \qquad \qquad \qquad - \sum_{k=1}^K \lambda_k \left( \nabla_\sigma \widehat{U}_k(\tau_i) - \nabla_\sigma \widehat{U}_k(\tau_{i-1})\right) \Bigg) \left( \mathbf{1}^\top \widehat{S}(T) - i + 1 \right), \label{unbiased_continuous}
\end{align}
where $\tau_i$ is the time of the $i$-th success (with $\tau_0 = 0$), $\chi_i$ is the corresponding trial type for the $i$-th success, and $\mathbf{1}^\top\widehat{S}(T)-i+1$ is the successes-to-go starting from success $i$.

For term $ \nabla_\sigma \widehat{U}_k(t)$ in \eqref{unbiased_continuous}, note that the cumulative allocation process $\widehat{U}_k(t)$ satisfies
\begin{align}
    \widehat{U}_k(t) & = \int_0^t \widehat{\Psi}_k(\widehat{U}(v),\widehat{S}(v) \, ; \, \sigma) dv, \quad t \ge 0. \label{sode2Nsigma0}
\end{align}
Taking the gradient of both sides of (\ref{sode2Nsigma0}) with respect to $\sigma$ (holding the realized success trajectory $\widehat{S}$ fixed) yields, for each trial type $k$,
\begin{align}
    \nabla_\sigma \widehat{U}_k(t) = \int_0^t \left( \nabla_\sigma \widehat{\Psi}_k(\widehat{U}(v),\widehat{S}(v) \, ; \, \sigma) + \nabla_u \widehat{\Psi}_k(\widehat{U}(v),\widehat{S}(v) \, ; \, \sigma) \cdot \nabla_\sigma \widehat{U}(v) \right) dv, \quad t \ge 0. \label{sode2Nsigma}
\end{align}

The continuous-time Poisson optimization procedure is given in Algorithm \ref{alg2} below.
To estimate the gradient at a particular parameter value $\sigma'$, we compute and average $G_{\text{Poi}}(\sigma')$ in (\ref{unbiased_continuous}) over $L$ instances $\lambda \sim \nu_{\text{Poi}}$ and $M$ simulated trajectories $(\widehat{U},\widehat{S})$ for each instance.

Terms of the form $\nabla_s \widehat{\Psi}_k(u,s \, ; \, \sigma)$ do not appear in (\ref{unbiased_continuous}) and (\ref{sode2Nsigma}) because the realized $\widehat{S}$ trajectory and the success times $\tau_i$ are the ``fixed data'' in the  CIPP characterization (Proposition \ref{prop:conditional_intensity}). 
However, terms of the form $\nabla_u \widehat{\Psi}_k(u,s \, ; \, \sigma)$ do appear.
This is because (keeping $\widehat{S}$ and the $\tau_i$ fixed) the processes $\widehat{U}_k$, which are solutions to (\ref{sode1}), change in response to perturbations of $\sigma$, thereby affecting the conditional intensities $\lambda_k \widehat{\Psi}_k(\widehat{U}(t),\widehat{S}(t-) \, ; \, \sigma)$.

\begin{remark}
The policy gradient framework does not require closed-form expressions for the sampling probabilities or their gradients with respect to the policy parameters. 
For general randomized policies, the sampling functions can be approximated by Monte Carlo selection frequencies and their parameter gradients by likelihood-ratio-based gradient estimators; see Appendix \ref{app:compute_gradients_MC}.
The unbiased formulas provided in this section use exact sampling probabilities and derivatives; substituting finite Monte Carlo approximations introduces an additional numerical approximation.
\end{remark}

\begin{remark}
    In Appendix \ref{sec:batched_updates}, we discuss the policy gradient optimization methodology for policies with batched updating, as discussed in Remark \ref{batched_updating_remark_1}.
\end{remark}

\noindent
\begin{minipage}[t]{0.495\textwidth}
\small
\begin{algorithm}[H]
\caption{Policy Optimization for Bernoulli Bandits} \label{alg1}
\vspace{1mm}
\KwIn{OTD $\nu_{\text{Ber}}$, sampling function $\Psi_k(n,s \, ; \, \sigma)$, horizon $R$, instance draws $L$, trajectories per instance $M$, policy-gradient updates $N_{\mathrm{PG}}$, learning rate $\eta$}
\KwOut{Optimized parameter $\sigma$}
\textbf{Initialize} $\sigma\gets\sigma_0$\;

\For{$h\gets1$ \textbf{to} $N_{\mathrm{PG}}$}{
    \For{$l \gets 1$ \textbf{to} $L$}{
        Sample $p^{(l)} \sim \nu_{\text{Ber}}$ \; 
        \For{$m \gets 1$ \textbf{to} $M$}{
            Simulate Bernoulli bandit\newline trajectory with $p^{(l)}$ and $\sigma$ up to\newline time $R$ \;
            Compute $G_{\text{Ber}}^{(l,m)}(\sigma)$ using\newline \eqref{unbiased_discrete} \;
        }
    }
    $\sigma \gets \sigma + \frac{\eta}{LM} \sum_{l=1}^L \sum_{m=1}^M G_{\text{Ber}}^{(l,m)}(\sigma)$\;
}
\end{algorithm}
\end{minipage}
\hspace{1mm}
\begin{minipage}[t]{0.495\textwidth}
\small
\begin{algorithm}[H]
\caption{Policy Optimization for Poisson Bandits} \label{alg2}
\KwIn{OTD $\nu_{\text{Poi}}$, sampling function $\widehat{\Psi}_k(u,s \, ; \, \sigma)$, horizon $T$, instance draws $L$, trajectories per instance $M$, policy-gradient updates $N_{\mathrm{PG}}$, learning rate $\eta$}
\KwOut{Optimized parameter $\sigma$}
\textbf{Initialize} $\sigma\gets\sigma_0$\;

\For{$h\gets1$ \textbf{to} $N_{\mathrm{PG}}$}{
    \For{$l \gets 1$ \textbf{to} $L$}{
        Sample $\lambda^{(l)} \sim \nu_{\text{Poi}}$\;
        \For{$m \gets 1$ \textbf{to} $M$}{
            Simulate Poisson bandit\newline trajectory with $\lambda^{(l)}$ and $\sigma$ up to\newline time $T$ \;
            Compute $G_{\text{Poi}}^{(l,m)}(\sigma)$ using\newline \eqref{unbiased_continuous} and \eqref{sode2Nsigma} \;
        }
    }
    $\sigma \gets \sigma + \frac{\eta}{LM} \sum_{l=1}^L \sum_{m=1}^M G_{\text{Poi}}^{(l,m)}(\sigma)$\;
}
\end{algorithm}
\end{minipage}

\subsection{Poisson Approximation for Policy Optimization} \label{sec:transfer}



In Section \ref{approximation_objective_functions_policy_optimization}, we consider a sequence of Bernoulli bandit problems indexed by $\gamma \downarrow 0$ and establish convergence of the performance objectives uniformly over the policy parameter set as $\gamma \downarrow 0$.
This implies that near-optimal parameters for the limiting Poisson policy optimization problem remain near-optimal for the pre-limit Bernoulli policy optimization problem for sufficiently small $\gamma$.
Then, we operationalize the theory in Section \ref{Poisson_analog_policy_optimization} by introducing the notion of Poisson analog in the policy optimization setting (corresponding to the notion of Poisson analog in Section \ref{sec:poisson_analog}).



\subsubsection{Approximation of Objective Functions} \label{approximation_objective_functions_policy_optimization}

Building on the setup in Sections \ref{sec:policy_gradient_discrete} and \ref{sec:policy_gradient_continuous}, we must first ensure that the distributions of bandit instances (i.e., OTDs) we are optimizing over align in the limit. Consider the hard luck parameter regime with a sequence of Bernoulli bandit OTDs $\nu_{\text{Ber}}^\gamma$ indexed by $\gamma \downarrow 0$ such that for every Borel set $A \subset (0,\infty)^K$ (with respect to the $K$-dimensional Euclidean topology),
\begin{align}
    \lim_{\gamma \downarrow 0} \nu_{\text{Ber}}^\gamma(\gamma A) = \nu_{\text{Poi}}(A), \label{OTD_setwise_convergence}
\end{align}
where the $\nu_{\text{Ber}}^\gamma$ and $\nu_{\text{Poi}}$ are distributions with support contained in $(0,\infty)^K$.
(For a set $X \subset \mathbb{R}^m$ and $c > 0$, we denote $c X := \{c x : x \in X\}$.) 
\begin{remark}
    The setwise convergence condition in (\ref{OTD_setwise_convergence}) generalizes the simplest (but useful) case that for sufficiently small $\gamma > 0$, $\nu_{\textnormal{Ber}}^\gamma(\gamma A) = \nu_{\textnormal{Poi}}(A)$ for all Borel sets $A \subset (0,\infty)^K$, i.e., that $\gamma^{-1} P^\gamma \overset{d}{=} \Lambda$ for $P^\gamma \sim \nu_{\textnormal{Ber}}^\gamma$ and $\Lambda \sim \nu_{\textnormal{Poi}}$.
    It is a sufficient technical condition for the main result of this section in Proposition \ref{prop:transfer} below.
\end{remark}
Additionally, suppose we are given a sequence of sampling functions $\Psi^\gamma(n,s \, ; \, \sigma)$ parameterized by a vector $\sigma \in \Theta$. 
The rescaled sampling functions are defined in the usual way: $\widehat{\Psi}^\gamma(u,s \, ; \, \sigma) := \Psi^\gamma(\lfloor u/\gamma \rfloor,s \, ; \, \sigma)$.

The objective functions of interest for the sequence of pre-limit discrete-time Bernoulli bandits with time horizons $\lfloor T/\gamma \rfloor$ are (analogous to (\ref{opt_discrete})):
\begin{align}
J_{\text{Ber}}^\gamma(\sigma) & = \int \sum_{k = 1}^K p_k \mathbb{E}_{p,\sigma}\left[ N_k^\gamma(\lfloor T/\gamma \rfloor) \right] \nu_{\text{Ber}}^\gamma(dp) \nonumber \\
& = \int \sum_{k = 1}^K \lambda_k \mathbb{E}_{\gamma\lambda,\sigma}\left[ \widehat{U}_k^\gamma(T) \right] \nu_{\text{Ber}}^\gamma(\gamma d\lambda), \label{opt_discrete_convergence}
\end{align}
where $T > 0$ is fixed.
(In (\ref{opt_discrete_convergence}), the inner expectation is with respect to the law of the Bernoulli bandit instance with success probabilities $p = \gamma \lambda$.)
For the limiting continuous-time Poisson bandit with time horizon $T > 0$, the objective function is (the same as in (\ref{opt_continuous})):
\begin{align}
    J_{\text{Poi}}(\sigma) = \int \sum_{k=1}^K \lambda_k \EE_{\lambda,\sigma}\left[ \widehat{U}_k(T) \right] \nu_{\text{Poi}}(d\lambda). \label{opt_continuous_convergence}
\end{align}

Proposition \ref{prop:transfer} below provides verifiable conditions for the sampling functions $\widehat{\Psi}^\gamma(u,s \, ; \, \sigma)$ that ensure $J^\gamma_{\textnormal{Ber}}(\sigma) \to J_{\textnormal{Poi}}(\sigma)$ uniformly in $\sigma \in \Theta$ as $\gamma \downarrow 0$.
Using Proposition \ref{prop:transfer}, we can conclude that any near-maximizer for $J_{\textnormal{Poi}}(\sigma)$ is also a near-maximizer for $J^\gamma_{\textnormal{Ber}}(\sigma)$ for sufficiently small $\gamma > 0$.
The proof of Proposition \ref{prop:transfer} can be found in Appendix \ref{app:uniform_convergence_objective_function}.

\begin{prop} \label{prop:transfer}
For the setup described above, suppose that the sequence of Bernoulli bandit OTDs $\nu_{\textnormal{Ber}}^\gamma$ and Poisson bandit OTD $\nu_{\textnormal{Poi}}$ satisfy (\ref{OTD_setwise_convergence}), and with $B := (0,b)^K$ for some $b > 0$, we have $\nu_{\textnormal{Ber}}^\gamma(\gamma B) = 1$ for sufficiently small $\gamma > 0$ and $\nu_{\textnormal{Poi}}(B) = 1$.  
In addition, suppose that the following two conditions are satisfied for each $k = 1,\dots,K$ and any fixed $s \in \mathbb{Z}_+^K$, where $\Theta \subset \mathbb{R}^{d_\sigma}$ is a compact parameter set.
\begin{enumerate}
  \item[(i)] \textnormal{(pointwise convergence)} For each $\sigma \in \Theta$ and $u \in [0,\infty)^K$, $\widehat{\Psi}_k^\gamma(u,s \, ; \, \sigma) \to \widehat{\Psi}_k(u,s \, ; \, \sigma)$ as $\gamma \downarrow 0$, with $\widehat{\Psi}_k(u,s \, ; \, \sigma) \in (0,1)$.
  \item[(ii)] \textnormal{(equi-Lipschitz continuity)} For each $T > 0$, there exist $L < \infty$ and $\gamma_0 > 0$ such that
  \begin{align}
      \hspace{-2mm} |\Psi_k^\gamma(n,s \, ; \, \sigma) - \Psi_k^\gamma(n',s \, ; \, \sigma')| \le L \sqrt{ \gamma^2 \|n - n'\|_2^2 + \| \sigma - \sigma' \|_2^2 } \nonumber
  \end{align}
  for all $\sigma,\sigma' \in \Theta$, $n,n' \in \mathbb{Z}_+^K \cap [0,T/\gamma]^K$, and $\gamma \le \gamma_0$.
\end{enumerate}
Then, we have the following conclusions.
\begin{enumerate}
    \item[1)] For each $k = 1,\dots,K$, any fixed $s \in \mathbb{Z}_+^K$, and each $T > 0$, $\widehat{\Psi}_k^\gamma(u,s \, ; \, \sigma) \to \widehat{\Psi}_k(u,s \, ; \, \sigma)$ uniformly in $(u,\sigma) \in [0,T]^K \times \Theta$ as $\gamma \downarrow 0$, and the limit $(u,\sigma) \mapsto \widehat{\Psi}_k(u,s \, ; \, \sigma)$ is $L$-Lipschitz on $[0,T]^K \times \Theta$.
    \item[2)] For the objectives in (\ref{opt_discrete_convergence}) and (\ref{opt_continuous_convergence}), $J^\gamma_{\textnormal{Ber}}(\sigma) \to J_{\textnormal{Poi}}(\sigma)$ uniformly in $\sigma \in \Theta$ as $\gamma \downarrow 0$.
\end{enumerate}
\end{prop} 

\subsubsection{Poisson Analog for Policy Optimization} \label{Poisson_analog_policy_optimization}

Following Section \ref{sec:poisson_analog}, we are faced with a single, fixed discrete-time Bernoulli bandit policy optimization problem with OTD $\nu_{\text{Ber}}$, parameterized sampling function $\Psi(n,s,\sigma)$ (with compact parameter set $\Theta \subset \mathbb{R}^{d_\sigma}$), and a time horizon $R$ in the objective function (as expressed in (\ref{opt_discrete})).
Fix a scaling parameter $\gamma^*>0$. For each $\sigma \in \Theta$, apply the Poisson-analog construction in Section~\ref{sec:poisson_analog} to an instance $p\sim\nu_{\text{Ber}}$ and sampling function $\Psi(n,s \, ; \, \sigma)$, obtaining rates $\lambda=p/\gamma^*$, horizon $T=R\gamma^*$, and sampling function $\widehat\Psi(u,s \, ; \, \sigma)$. The induced OTD is $\nu_{\text{Poi}}(d\lambda)=\nu_{\text{Ber}}(\gamma^* d\lambda)$.

We then have the resulting limiting continuous-time Poisson bandit policy optimization problem with OTD $\nu_{\text{Poi}}(d\lambda) = \nu_{\text{Ber}}(\gamma^* d\lambda)$, limit sampling function $\widehat{\Psi}(u,s \, ; \, \sigma)$, and objective function
\begin{align}
    J_{\text{PA}}(\sigma) = \int \sum_{k = 1}^K \lambda_k \mathbb{E}_{\lambda,\sigma}\left[ \widehat{U}_k(R \gamma^*) \right] \nu_{\text{Ber}}(\gamma^* d\lambda). \label{Poisson_analog_objective}
\end{align}
This is the Poisson analog of the given discrete-time Bernoulli bandit policy optimization problem.
Similar to the invariance property from Section \ref{sec:poisson_analog}, the value of the objective function $J_{\text{PA}}(\sigma)$ in (\ref{Poisson_analog_objective}) for each $\sigma \in \Theta$ is invariant to the choice of $\gamma^*$.

\subsection{Numerical Experiments} \label{sec:PG_numercal}

Here, we compare the numerical performance of offline policy gradient optimization for adjustable Thompson sampling (ATS) using the discrete-time Bernoulli and continuous-time Poisson approaches from Sections \ref{sec:policy_gradient_discrete} and \ref{sec:policy_gradient_continuous}. We provide the details of ATS in Section \ref{subsec:ats_intro}, and we compare the regret reduction and computational cost of the two approaches applied to the logistic bandit example from Section \ref{example:logistic-bandit}.

\subsubsection{Adjustable Thompson Sampling for Logistic Bandits} \label{subsec:ats_intro}
We adopt a specific form of ATS that modifies the Gaussian sampling rule in \eqref{eq:logistic_bandit_sampling} using positive weights $\sigma=(\sigma_{1,1},\sigma_{1,2},\ldots,\sigma_{K,1},\sigma_{K,2})$ (with $d_\sigma=2K$).
(We require $\beta_0\sum_k\sigma_{k,1}>K\alpha_0$, which with ridge penalty $c>0$ ensures a finite Bernoulli fit for every feasible history.)
For the discrete-time Bernoulli bandit, we construct the Gaussian mean from \eqref{eq:logistic_bandit_estimator} by replacing arm $k$'s prior count $\beta_0$ with $\beta_0\sigma_{k,1}$. Using this mean, we construct the precision matrix from \eqref{eq:logistic_bandit_cov} by replacing $n_k+\beta_0$ with $\sigma_{k,2}(n_k+\beta_0\sigma_{k,1})$. The sampling function is then given by \eqref{eq:logistic_bandit_sampling} with this mean and the inverse precision matrix as its covariance. Here, the prior weights $\sigma_{k,1}$ adjust fitted reward estimates, while the precision weights $\sigma_{k,2}$ control Gaussian sampling variance without changing the mean. This enables offline optimization of algorithms' setup, following prior tuning and posterior reshaping approaches to Thompson sampling \citep{chapelle2011empirical,min_etal2020,kveton_etal2020,Ba2021sample}.

For the corresponding Poisson analog, construct the mean from \eqref{eq:pois_theta} by replacing $b$ with $b\sigma_{k,1}$, where $b=\gamma^*\beta_0$. Using this mean, construct the precision matrix from \eqref{eq:limit_covariance} by replacing $u_k+b$ with $\sigma_{k,2}(u_k+b\sigma_{k,1})$. The sampling function is then given by \eqref{eq:limit_logistic_sampling} with this mean and the inverse precision matrix as its covariance. At $\sigma=\mathbf1$, both models recover the corresponding unadjusted sampling rules. In our numerical experiments, both methods use ATS with $\alpha_0=1$, $\beta_0=1000$ and ridge penalty $c=0.01$. 
\subsubsection{Experimental Setup} \label{subsec:exp_setup}~\\
\noindent\textbf{Bandit instances.}\quad
We consider a logistic bandit with $K=10$ arms, $d=4$ shared features, and discrete time  horizon $R=10{,}000$. The arm features are fixed throughout the experiment using the first two Fourier harmonics on a circle:
\begin{align}
\phi_k=\frac{2\pi(k-1)}K,\qquad
z^{(k)}=(\cos\phi_k,\sin\phi_k,\cos2\phi_k,\sin2\phi_k)^\top,\qquad
x^{(k)}=(1,z^{(k)\top})^\top.\label{eq:ats_features}
\end{align}

To generate an instance $p=(p_1,\ldots,p_K)$  from the offline tuning distribution $\nu_{\mathrm{Beta}}$, we independently sample the coefficients $w$ and the largest success probability $p^\star$ according to
\begin{align}
w\sim\mathcal N\big((1,0,1,0)^\top,I_4\big), \qquad p^\star\sim\operatorname{Unif}[0.005,0.01]. \label{eq:ats_otd_draws}
\end{align}
We then define the intercept $\theta_0$, parameter vector $\theta$, and success probabilities by
\begin{align}
\theta_0=\log\frac{p^\star}{1-p^\star}-\max_k w^\top z^{(k)},\qquad
\theta=(\theta_0,w^\top)^\top,\qquad
p_k=(1+e^{-\theta^\top x^{(k)}})^{-1}.\label{eq:ats_otd}
\end{align}
The shared coefficients allow observations from one arm to inform another. This construction ensures small success probabilities for all arms, while every arm has positive probability of being optimal. 

Following Table~\ref{tab:poisson_analog_correspondence}, the Poisson analog uses $\gamma^*=10^{-3}$, rates $\lambda_k=p_k/\gamma^*$, and horizon $T=10$.

\noindent\textbf{Training procedure.}\quad We apply Algorithms \ref{alg1}-\ref{alg2} for $N_{\mathrm{PG}}=50$ policy-gradient iterations, initialized at $\sigma=\mathbf1$. Each update uses $L=50$ fresh instances drawn from \eqref{eq:ats_otd_draws}--\eqref{eq:ats_otd} and $M=1$ trajectory per instance. We use Adam \citep{kingma2014adam} with learning rate $0.07$ and the reward-to-go baseline for estimator variance reduction \citep{sutton_etal2018}. 
Training is repeated with 20 independent random seeds and we match the instance draws between methods. Both methods use $M_{\mathrm{MC}}=20{,}000$ Gaussian draws per sampling probability evaluation and the Monte Carlo gradient calculations described in Appendix \ref{app:compute_gradients_MC}.

\subsubsection{Results} \label{subsec:num_results} We compare the two approaches in terms of variance of the gradient estimator, computation time, and regret. 
For $LM$ baseline-adjusted trajectory-gradient estimates $G^{(l,m)}\in\mathbb R^{d_\sigma}$used in an update, define
\begin{align}
\overline G_j=\frac1{LM}\sum_{l=1}^L\sum_{m=1}^M G_j^{(l,m)},\qquad
V=\frac1{d_\sigma}\sum_{j=1}^{d_\sigma}\frac1{LM-1}\sum_{l=1}^L\sum_{m=1}^M\bigl(G_j^{(l,m)}-\overline G_j\bigr)^2.\label{eq:ats_gradient_dispersion}
\end{align}
Thus, $V$ averages the componentwise sample variances. We measure computation time per policy gradient iteration by summing the elapsed times for simulating $LM$ trajectories and performing the associated gradient calculations. 

\begin{figure}[tb]
\centering
\includegraphics[width=0.66\textwidth]{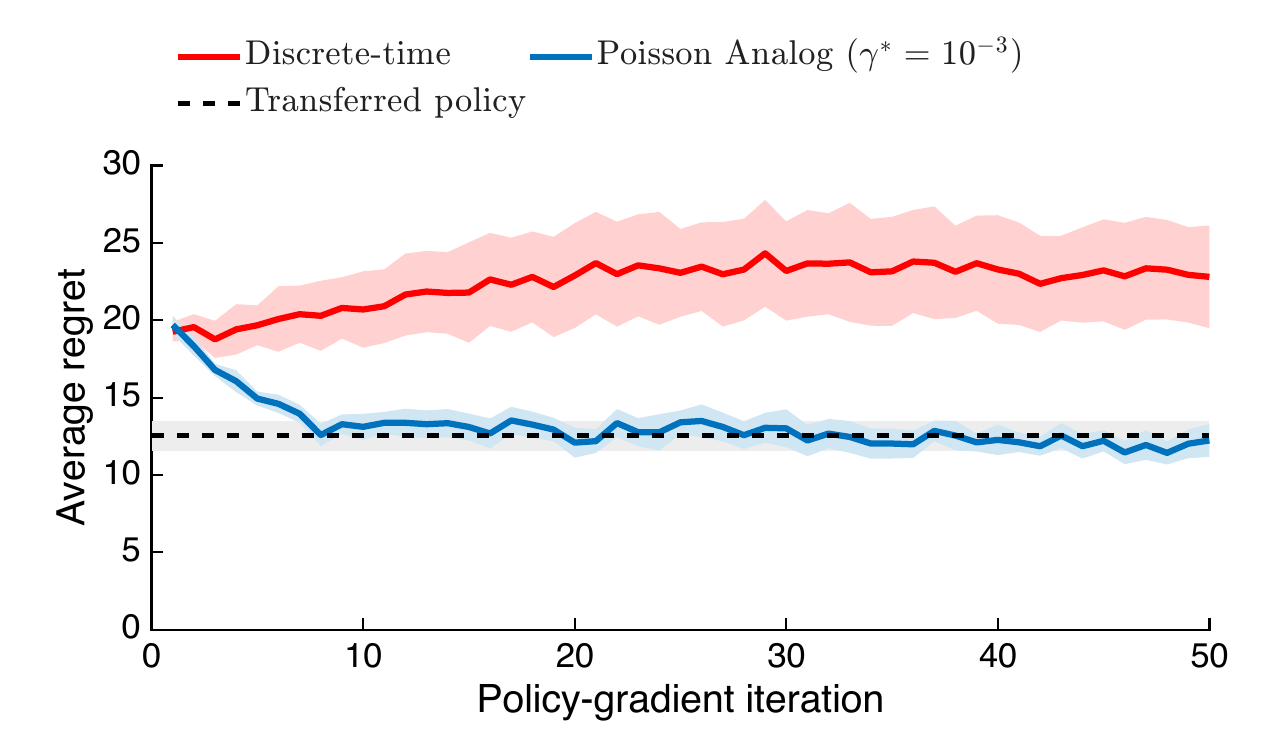}
\caption{Policy-gradient learning curves for ten-arm logistic ATS at horizon $R=10{,}000$, with $N_{\mathrm{PG}}=50$, $L=50$, and $M=1$. Solid lines show means across $20$ independent training runs, and colored bands show pointwise $95\%$ confidence intervals. Red denotes the discrete-time Bernoulli model and blue its Poisson analog at $\gamma^*=10^{-3}$. The dashed black line and shaded area show the mean Bernoulli regret ($12.54$) and $95\%$ confidence interval of the transferred Poisson policies. Each policy is evaluated after $50$ updates on $50$ fresh test instances.}
\label{fig:short_pg_regret_k10}
\end{figure}

Table~\ref{tab:ats_training_comparison} reports the variance of gradient estimator \eqref{eq:ats_gradient_dispersion} and computation time, averaged over $N_{\mathrm{PG}}=50$ policy-gradient updates and 20 independent random seeds. The average variance $V$ is $537{,}206.9$ for the Bernoulli method and $231.19$ for the Poisson analog, a reduction by a factor of approximately $2{,}324$. At the same time, cumulative simulation time per update decreases from $146.7$ minutes to $3.56$ minutes, a factor of $41.2$. The Poisson analog thus substantially reduces both gradient-estimator variance and computation time, making repeated offline tuning more practical, especially when many arms, higher-dimensional features, or long horizons make simulation expensive.
\begin{table}[H]
\centering
\begin{tabular}{lrrr}
\toprule
& Bernoulli & Poisson analog & Bernoulli/Poisson \\
\midrule
Mean trajectory-gradient variance $V$ & $537{,}206.9$ & $231.19$ & $2323.7$ \\
Cumulative simulation time per update (min) & $146.7$ & $3.56$ & $41.2$ \\
\bottomrule
\end{tabular}
\caption{Estimated variance of the gradient estimator and cumulative computation time per update, averaged over 50 policy gradient iterations and 20 independent random seeds.}
\label{tab:ats_training_comparison}
\end{table}
We evaluate pseudo-regret as defined in Remark \ref{remark:pseudo-regret}. Figure~\ref{fig:short_pg_regret_k10} plots average regret against policy-gradient iteration. For each method, the thick solid line is the average regret across 20 independent training runs and the shaded area gives the $95\%$ confidence interval. 

The initial average regrets are comparable for the Bernoulli method and the Poisson analog. After $50$ policy gradient iterations, the Poisson mean falls to $12.23$ (a $37.9\%$ reduction), whereas the Bernoulli mean rises to $22.81$ (an $18.4\%$ increase). The Poisson analog also achieves most of its regret reduction within the first 10 policy-gradient iterations. This more effective learning is explained by the lower variance of its gradient estimator (Table~\ref{tab:ats_training_comparison}), which reduces noise in the policy-gradient updates.

Furthermore, applying the parameters learned by the Poisson analog after $50$ policy-gradient iterations to the Bernoulli bandit yields low mean regret of 12.54, shown by the dashed black line in Figure~\ref{fig:short_pg_regret_k10}. It supports using the Poisson analog to tune policy parameters that also achieve substantial regret reduction in the original Bernoulli bandit.

\section{Concluding Remarks} \label{sec:conclusion}

This paper develops a continuous-time Poisson limit theory for discrete-time Bernoulli bandits in the hard luck parameter regime, where the success probabilities of actions are small and the time horizon is inversely proportional to the success probabilities. 
Our main result (Theorem~\ref{theorem1}) shows that under joint rescaling of time, allocations, and history-dependent sampling rules, the dynamics of Bernoulli bandits converge weakly to those of a continuous-time Poisson bandit, characterized by a stochastic ODE driven by success arrival events and equivalently by a CIPP.
We verify the sampling function convergence required by the theory for several widely-used Thompson sampling variants, including for Beta-Bernoulli, logistic, and logistic contextual bandit models.
We also show how to approximate a single given Bernoulli bandit by its Poisson analog, and we validate the accuracy of the approximation numerically.

In the hard luck parameter regime, the continuous-time Poisson approximation (via the Poisson analog) smoothes out high-frequency fluctuations in discrete-time Bernoulli bandits due to randomized action selection of sampling-based bandit algorithms and also exogenous contexts.
Besides providing a simpler dynamics description, the continuous-time approach allows the use of policy gradient estimators with significantly lower variance than what is possible for the discrete-time approach.
We exploit this advantage to reduce the computational cost of offline policy tuning via policy-gradient optimization, and illustrate the effectiveness of our proposed approach when applied to a tunable version of Thompson sampling (ATS) for logistic bandits.

\bibliographystyle{informs2014}
\bibliography{bibPoisson}

\newpage

\renewcommand{\theHsection}{A\arabic{section}}

\begin{APPENDICES}

\section{Proofs of Main Results} \label{app:proofs1}

\subsection{Proof of Theorem \ref{theorem1}} \label{pf:weakproofs}

Define the $D_K[0,\infty)$ processes $\widehat{Z}^\gamma = (\widehat{Z}_k^\gamma, \, k=1,\dots,K)$ and $\widehat{M}^\gamma = (\widehat{M}_k^\gamma, \, k=1,\dots,K)$ via
\begin{align}
\widehat{Z}^\gamma_k(t) & = \sum_{i=1}^{\lfloor t/\gamma \rfloor} Y_k^\gamma(i) \label{np_process} \\
\widehat{M}^\gamma_k(t) & = \gamma \sum_{i=1}^{\lfloor t/\gamma \rfloor} \left( \mathbb{I}\left( \chi^\gamma(i) = k \right) - \widehat{\Psi}^\gamma_k( \widehat{U}^\gamma((i-1)\gamma), \widehat{Z}^\gamma( \widehat{U}^\gamma((i-1)\gamma))) \right). \label{mp_process}
\end{align}
Each $\widehat{M}^\gamma_k$ is a martingale adapted to the filtration $\mathcal{H}^\gamma = (\mathcal{H}^\gamma_t : t \ge 0)$, where at each time $t \ge 0$,
\begin{align}
\mathcal{H}^\gamma_{t} = \sigma\left( \mathbb{I}\left( \chi^\gamma(i) = k \right), Y_k^\gamma(j), \, k=1,\dots,K, \, i=1,\dots,\lfloor t/\gamma \rfloor, ~ j=1,\dots,\frac{1}{\gamma} \widehat{U}^\gamma_k(t) \right). \label{filtration}
\end{align}

We begin by considering the joint processes $((\widehat{U}^\gamma,\widehat{Z}^\gamma(\widehat{U}^\gamma),\widehat{M}^\gamma), \widehat{Z}^\gamma)$ in $D_{3K}[0,\infty) \times D_K[0,\infty)$.
(Recall that $\widehat{S}^\gamma = \widehat{Z}^\gamma(\widehat{U}^\gamma)$.)
Our proof strategy is as follows.
We will show that for every subsequence of $(\widehat{U}^\gamma,\widehat{S}^\gamma)$, there is a further subsequence which converges weakly in $D_{2K}[0,\infty)$ to a limit that is a solution to the stochastic ODE.
Under Assumption \hyperref[A]{A}, the solution of the stochastic ODE is unique in the sense of Definition \ref{def:unique_solution}; this is established in Appendix \ref{prop:pathwise_uniqueness}.
Thus, $(\widehat{U}^\gamma,\widehat{S}^\gamma)$ must converge weakly to the unique stochastic ODE solution.

By Lemma \ref{lemma1}, the processes $((\widehat{U}^\gamma,\widehat{Z}^\gamma(\widehat{U}^\gamma),\widehat{M}^\gamma), \widehat{Z}^\gamma)$ are tight in $D_{3K}[0,\infty) \times D_K[0,\infty)$.
(Recall from Remark \ref{J_1_topology_remark} that this means we use the multivariate/strong $J_1$ topology for $D_{3K}[0,\infty)$ and $D_K[0,\infty)$, and the product topology for their Cartesian product.)
Thus, Prohorov's Theorem ensures that for each subsequence, there is a further subsequence which converges weakly in $D_{3K}[0,\infty) \times D_K[0,\infty)$ to some limit process $((\widehat{U},\widehat{\xi},\widehat{M}), \widehat{Z})$.
From now on, we work with this further subsequence, and for notational simplicity, we still index this further subsequence by $\gamma$.
So, 
\begin{align}
((\widehat{U}^\gamma,\widehat{Z}^\gamma(\widehat{U}^\gamma),\widehat{M}^\gamma), \widehat{Z}^\gamma) \Rightarrow ((\widehat{U},\widehat{\xi},\widehat{M}), \widehat{Z}) \label{eq0}
\end{align}
in $D_{3K}[0,\infty) \times D_K[0,\infty)$.

Since $\widehat{M}^\gamma$ consists of martingale differences, for each $k$ and any fixed $0 \le t_1 < \dots < t_m < \infty$, we have $(\widehat{M}_k^\gamma(t_1),\dots,\widehat{M}_k^\gamma(t_m)) \overset{\PP}{\to} (0,\dots,0)$ as $\gamma \downarrow 0$. 
Thus, $\widehat{M}$ is exactly equal to the $D_K[0,\infty)$ zero process.
Moreover, $\widehat{Z}$ is a $K$-dimensional Poisson process with rates $\lambda_1,\dots,\lambda_K$ (with respect to its own augmented natural filtration).

Define the processes $\widetilde{U}^\gamma = (\widetilde{U}_k^\gamma, \, k=1,\dots,K)$ and $\widetilde{U} = (\widetilde{U}_k, \, k=1,\dots,K)$, where
\begin{align}
\widetilde{U}_k^\gamma(t) & = \int_0^t \widehat{\Psi}_k^\gamma(\widehat{U}^\gamma(v),\widehat{Z}^\gamma(\widehat{U}^\gamma(v))) dv \label{rntilde} \\
\widetilde{U}_k(t) & = \int_0^t \widehat{\Psi}_k(\widehat{U}(v),\widehat{\xi}(v)) dv. \label{rtilde}
\end{align} 
Note that for each $k$ and all $t \ge 0$,
\begin{align}
|\widehat{U}_k^\gamma(t) - \widetilde{U}_k^\gamma(t) - \widehat{M}_k^\gamma(t)| \le \gamma. \nonumber
\end{align}
For each $k$, because $\widehat{M}_k^\gamma$ converges weakly to the $D[0,\infty)$ zero process, we have for each $t > 0$,
\begin{align}
\sup_{0 \le v \le t} \abs{\widehat{U}_k^\gamma(v) - \widetilde{U}_k^\gamma(v)} \overset{\PP}{\to} 0. \label{eq2}
\end{align}
Recall from Assumption \hyperref[A]{A} that for each $k$, we have uniform convergence $\widehat{\Psi}_k^\gamma(u,s) \to \widehat{\Psi}_k(u,s)$ for $u$ in each compact subset of $[0,\infty)^K$ and each $s \in \mathbb{Z}_+^K$, where $\widehat{\Psi}_k$ is continuous and takes values in $(0,1)$.
Also, integration is a continuous functional with respect to the $J_1$ topology (Theorem 11.5.1 of \cite{whitt_2002}).
Thus, by the Generalized Continuous Mapping Theorem (Lemma \ref{lemma4}), with $\widetilde{U}^\gamma$ and $\widetilde{U}$ as defined in (\ref{rntilde}) and (\ref{rtilde}), we have from (\ref{eq0}),
\begin{align}
((\widehat{U}^\gamma,\widehat{Z}^\gamma(\widehat{U}^\gamma),\widetilde{U}^\gamma),\widehat{Z}^\gamma) \Rightarrow ((\widehat{U},\widehat{\xi},\widetilde{U}),\widehat{Z}) \label{eq3}
\end{align}
in $D_{3K}[0,\infty) \times D_K[0,\infty)$.
The components of $\widetilde{U}$, as defined in (\ref{rtilde}), must have continuous and strictly increasing sample paths, since the $\widehat{\Psi}_k$ functions all take values in $(0,1)$ on their domain of definition $[0,\infty)^K \times \mathbb{Z}_+^K$.
So, adjoining $\widetilde{U}^\gamma$ to $(\widehat{U}^\gamma,\widehat{Z}^\gamma(\widehat{U}^\gamma))$ and $\widetilde{U}$ to $(\widehat{U},\widehat{\xi})$, as in (\ref{eq3}), preserves multivariate/strong $J_1$ convergence.
Then, using (\ref{eq2}) and (\ref{eq3}), we have (with $\widehat{U}^\gamma$ instead of $\widetilde{U}^\gamma$ in the pre-limit):
\begin{align}
((\widehat{U}^\gamma,\widehat{Z}^\gamma(\widehat{U}^\gamma),\widehat{U}^\gamma),\widehat{Z}^\gamma) \Rightarrow ((\widehat{U},\widehat{\xi},\widetilde{U}),\widehat{Z}) \label{eq4}
\end{align}
in $D_{3K}[0,\infty) \times D_K[0,\infty)$, and so we must have equality of the limit processes: $\widehat{U} = \widetilde{U}$.
Thus, we have from (\ref{eq4}),
\begin{align}
((\widehat{U}^\gamma,\widehat{Z}^\gamma(\widehat{U}^\gamma)),\widehat{Z}^\gamma) \Rightarrow ((\widehat{U},\widehat{\xi}),\widehat{Z}), \label{eq5}
\end{align}
in $D_{2K}[0,\infty) \times D_K[0,\infty)$, where 
\begin{align}
    \widehat{U}_k(t) = \int_0^t \widehat{\Psi}_k(\widehat{U}(v),\widehat{\xi}(v)) dv. \label{eq55}
\end{align}

Because the $\widehat{U}_k$ are continuous, (\ref{eq5}) implies that
\begin{align}
    (\widehat{U}^\gamma,\widehat{Z}^\gamma) \Rightarrow (\widehat{U},\widehat{Z}) \nonumber
\end{align}
in $D_{2K}[0,\infty)$.
So, by the continuity of the composition map (Lemma \ref{lemma3}) and the Continuous Mapping Theorem, we have for each $k$,
\begin{align}
    \widehat{Z}^\gamma_k(\widehat{U}^\gamma_k) \Rightarrow \widehat{Z}_k(\widehat{U}_k) \label{component-wise-composition-convergence}
\end{align}
in $D[0,\infty)$.
Thus, from (\ref{eq5}), (\ref{eq55}) and (\ref{component-wise-composition-convergence}), we have (with $\widehat{Z}(\widehat{U})$ instead of $\widehat{\xi}$ in the limit):
\begin{align}
((\widehat{U}^\gamma,\widehat{Z}^\gamma(\widehat{U}^\gamma)),\widehat{Z}^\gamma) \Rightarrow ((\widehat{U},\widehat{Z}(\widehat{U})),\widehat{Z}), \label{eq555}
\end{align}
in $D_{2K}[0,\infty) \times D_K[0,\infty)$, where 
\begin{align}
    \widehat{U}_k(t) = \int_0^t \widehat{\Psi}_k(\widehat{U}(v),\widehat{Z}(\widehat{U}(v))) dv. \label{eq5555}
\end{align}
From (\ref{eq555}), we have
\begin{align}
(\widehat{U}^\gamma,\widehat{S}^\gamma) \Rightarrow (\widehat{U},\widehat{S}), \label{final_subsequential_weak_limit}
\end{align}
with $\widehat{S} = \widehat{Z}(\widehat{U})$, where $\widehat{U}$ satisfies (\ref{eq5555}) and the $Z_k$ are independent Poisson processes with parameters $\lambda_k$.
For the stochastic ODE in (\ref{eq5555}), by Proposition \ref{prop:pathwise_uniqueness} in Appendix \ref{proof:uniqueness_SODE}, the solution is unique in the sense of Definition \ref{def:unique_solution}.
Hence, for the subsequential construction from the beginning of the proof, we have established that all subsequential limits have the same desired law.
The equivalence to the CIPP representation follows from Propositions \ref{prop:conditional_intensity} and \ref{prop:stochastic_ode}.
\qed

\begin{lemma} \label{lemma1}
In the setting of Theorem \ref{theorem1}, the processes $((\widehat{U}^\gamma,\widehat{Z}^\gamma(\widehat{U}^\gamma),\widehat{M}^\gamma), \widehat{Z}^\gamma)$ are tight in $D_{3K}[0,\infty) \times D_K[0,\infty)$.
\end{lemma}

\proof{\textbf{Proof of Lemma \ref{lemma1}.}}
The processes $\widehat{U}^\gamma$ and $\widehat{Z}^\gamma(\widehat{U}^\gamma)$ are uniformly bounded in probability on any finite time horizon and also non-decreasing, and $\widehat{M}^\gamma$ is a square-integrable martingale with respect to the filtration $\mathcal{H}^\gamma_t$ defined in (\ref{filtration}).
By Lemma \ref{lemma7}, to show tightness of the joint sequence of processes $(\widehat{U}^\gamma,\widehat{Z}^\gamma(\widehat{U}^\gamma),\widehat{M}^\gamma)$ in $D_{3K}[0,\infty)$, we just need to show tightness of the sequence of processes of each single component and each pairwise sum of components.

In each case, we use Lemma \ref{lemma8} and verify conditions (\ref{tightness1}), (\ref{tightness2}) and (\ref{tightness3}).
Condition (\ref{tightness1}) can be directly verified using a sub-martingale maximal inequality (Theorem 3.8(i) of Chapter 1 of \cite{karatzas_etal1998}), along with a union bound when dealing with pairwise sums of component processes.
Here, we use indexing by $\gamma > 0$ with $\gamma \downarrow 0$, and we work with the quantities $B^\gamma(\delta,T)$ for conditions (\ref{tightness2}) and (\ref{tightness3}).
Let $c \ge 1$ such that $p_k^\gamma \le c \gamma$ for all $k$ and sufficiently small $\gamma > 0$.
For the sequence of processes of each single component of $(\widehat{U}^\gamma,\widehat{Z}^\gamma(\widehat{U}^\gamma),\widehat{M}^\gamma)$ and for each $T > 0$, we choose $B^\gamma(\delta,T) = c(\delta + \gamma)(1 + c(\delta + \gamma))$.
For each pairwise sum of components, we increase by a factor of four the $B^\gamma(\delta,T)$ chosen for single components.
Then, it is straightforward to see that (\ref{tightness2}) and (\ref{tightness3}) are satisfied.

We also have $\widehat{Z}^\gamma \Rightarrow \widehat{Z}$ as $\gamma \downarrow 0$, where the $\widehat{Z}_k$ are independent Poisson processes with arrival rates $\lambda_k$.
Thus, we have the tightness of the processes $((\widehat{U}^\gamma,\widehat{Z}^\gamma(\widehat{U}^\gamma),\widehat{M}^\gamma), \widehat{Z}^\gamma)$ in the product topology of $D_{3K}[0,\infty) \times D_K[0,\infty)$.
\qed

\subsection{Additional Weak Convergence Tools}

For the convenience of the reader, here we collect some important results from the literature about processes and weak convergence in $D$-space with the corresponding $J_1$ topology.

\begin{lemma}[Generalized Continuous Mapping Theorem] \label{lemma4}
Let $f$ and $f^n$, $n \ge 1$, be measurable functions that map from the metric space $(\mathcal{S}_1,d_1)$ to the separable metric space $(\mathcal{S}_2,d_2)$.
Let $E$ be the set of $x \in \mathcal{S}_1$ such that $f^n(x^n) \to f(x)$ fails for some sequence $x^n$, $n \ge 1$, with $x^n \to x$ in $\mathcal{S}_1$.
If $\xi^n \Rightarrow \xi$ in $(\mathcal{S}_1,d_1)$ and $P(\xi \in E) = 0$, then $f^n(\xi^n) \Rightarrow f(\xi)$ in $(\mathcal{S}_2,d_2)$.
(See Theorem 3.4.4 of \cite{whitt_2002}.)
\end{lemma}

\begin{lemma}[Continuity of Composition Map] \label{lemma3}
Let $x^n$ and $y^n$, $n \ge 1$ be sequences of functions in $D[0,\infty)$ such that the functions $y^n$ are nondecreasing and nonnegative with $y^n(0) = 0$ for all $n$.
Suppose $(x^n, y^n) \to (x, y)$ in $D_2[0,\infty)$ with respect to the $J_1$ topology as $n \to \infty$, where $y$ is continuous and strictly increasing, with $y(0) = 0$.
Then, $x^n(y^n) \to x(y)$ in $D[0,\infty)$ with respect to the $J_1$ topology. (See Theorem 3.1 of \cite{whitt_1980} or Theorem 13.2.2 of \cite{whitt_2002}.)
\end{lemma}

\begin{lemma}[Tightness of Multivariate Processes]  \label{lemma7}
A sequence of processes $\xi^n = (\xi_1^n,\dots,\xi_m^n)$ is tight in $D_m[0,\infty)$ with the corresponding $J_1$ topology if each $\xi_j^n$ and each $\xi_j^n + \xi_k^n$ are tight in $D[0,\infty)$ with the corresponding $J_1$ topology, for all $1 \le j, k \le m$. 
(See Problem 22 of Chapter 3 of \cite{ethier_etal1986}.)
\end{lemma}

\begin{lemma}[Simple Sufficient Conditions for Tightness] \label{lemma8}
A sequence of processes $\xi^n$ in $D[0,\infty)$ adapted to filtration $(\mathcal{F}^n_t, \, t \ge 0)$ is tight with respect to the corresponding $J_1$ topology if for each $T > 0$,
\begin{align}
\lim_{a \to \infty} \sup_n \mathbb{P}\left(\sup_{0 \le t \le T} \abs{\xi^n(t)} > a\right) = 0, \label{tightness1} \tag{T1}
\end{align}
and there exists a collection of non-negative random variables $\{ B^n(\delta,T), \, n \ge 1, \delta > 0 \}$ such that
\begin{align}
\mathbb{E}\left[ \left(\xi^n(t+v) - \xi^n(t)\right)^2 \mid \mathcal{F}^n_t \right] \le \mathbb{E}\left[ B^n(\delta,T) \mid \mathcal{F}^n_t \right] \label{tightness2} \tag{T2}
\end{align}
a.s. for $0 \le t \le T$ and $0 \le v \le \delta$, and
\begin{align}
\lim_{\delta \downarrow 0} \limsup_{n \to \infty} \mathbb{E}\left[ B^n(\delta,T) \right] = 0. \label{tightness3} \tag{T3}
\end{align}
(See Lemma 3.11 from \cite{whitt_2007}, which is adapted from \cite{ethier_etal1986}.)
\end{lemma}

\subsection{Proof of Proposition \ref{prop:equivalence_scaling}} 
\label{proof:equivalence_scaling}

Let $(\widehat{U}, \widehat{S})$ be the processes constructed from sampling function $\widehat{\Psi}$ via equations \eqref{sode1}-\eqref{sode2}:
\begin{align}
\widehat{U}(t) &= \int_0^t \widehat{\Psi}(\widehat{U}(v),\widehat{S}(v-)) dv, \quad t \ge 0, \label{eq:original_sode1} \\
\widehat{S}(t) &= Z(\widehat{U}(t)), \quad t \ge 0, \label{eq:original_sode2}
\end{align}
where $Z_1,\dots,Z_K$ are independent Poisson processes with parameters $\lambda_1,\dots,\lambda_K$ respectively.

Given a constant $c > 0$, define the scaled sampling function $\widetilde{\Psi}(u,s) := \widehat{\Psi}(u/c, s)$ and let $(\widetilde{U}, \widetilde{S})$ be the processes constructed from $\widetilde{\Psi}$ using the same equations:
\begin{align}
\widetilde{U}(t) &= \int_0^t \widetilde{\Psi}(\widetilde{U}(v),\widetilde{S}(v-)) dv, \quad t \ge 0, \label{eq:scaled_sode1} \\
\widetilde{S}(t) &= \widetilde{Z}(\widetilde{U}(t)), \quad t \ge 0, \label{eq:scaled_sode2}
\end{align}
where $\widetilde{Z}_1,\dots,\widetilde{Z}_K$ are independent Poisson processes with parameters $\lambda_1/c,\dots,\lambda_K/c$ respectively.

We need to show that $(\widehat{U}(t), \widehat{S}(t), t \geq 0)$ and $(c^{-1}\widetilde{U}(ct), \widetilde{S}(ct), t \geq 0)$ have the same distribution.

\textbf{Step 1: Establish the relationship between the scaled processes.}

Substituting the definition of $\widetilde{\Psi}$ into \eqref{eq:scaled_sode1}, we have:
\begin{align}
\widetilde{U}(t) &= \int_0^t \widehat{\Psi}(\widetilde{U}(v)/c, \widetilde{S}(v-)) dv, \quad t \ge 0.
\end{align}

Making the change of variables $v = c\tau$, we get:
\begin{align}
\widetilde{U}(t) &= c \int_0^{t/c} \widehat{\Psi}(\widetilde{U}(c\tau)/c, \widetilde{S}(c\tau-)) d\tau, \quad t \ge 0.
\end{align}

This can be rewritten as:
\begin{align}
\frac{\widetilde{U}(ct)}{c} &= \int_0^{t} \widehat{\Psi}\left(\frac{\widetilde{U}(c\tau)}{c}, \widetilde{S}(c\tau-)\right) d\tau, \quad t \ge 0.
\end{align}

\textbf{Step 2: Show that the scaled processes satisfy the original stochastic ODE and establish distributional equality.}

Define $\widehat{U}^*(\tau) := \frac{\widetilde{U}(c\tau)}{c}$ and $\widehat{S}^*(\tau) := \widetilde{S}(c\tau)$. Then:
\begin{align}
\widehat{U}^*(\tau) &= \int_0^{\tau} \widehat{\Psi}(\widehat{U}^*(v), \widehat{S}^*(v-)) dv, \quad \tau \ge 0, \label{eq:star_sode1} \\
\widehat{S}^*(\tau) &= \widetilde{Z}(\widetilde{U}(c\tau)) = \widetilde{Z}(c\widehat{U}^*(\tau)), \quad \tau \ge 0. \label{eq:star_sode2}
\end{align}
By the scaling property of Poisson processes, since $\widetilde{Z}_k$ is a Poisson process with rate $\lambda_k/c$, the time-changed process $\widetilde{Z}_k(c \cdot)$ is a Poisson process with rate $\lambda_k$. Thus, $\widetilde{Z}(c \cdot)$ has the same distribution as $Z(\cdot)$, so \eqref{eq:star_sode2} becomes:
\begin{align}
\widehat{S}^*(\tau) \overset{d}{=} Z(\widehat{U}^*(\tau)), \quad \tau \ge 0.
\end{align}

By the assumed uniqueness of the solution (Definition \ref{def:unique_solution}), the solution is almost surely a measurable functional of the driving Poisson process, so equal-in-distribution drivers yield equal-in-distribution solutions. Since $(\widehat{U}^, \widehat{S}^)$ satisfies the same system of equations as $(\widehat{U}, \widehat{S})$ (equations \eqref{eq:original_sode1}-\eqref{eq:original_sode2}), and the driving Poisson process $\widetilde{Z}(c,\cdot)$ has the same distribution as $Z$, we have:
\begin{align}
(\widehat{U}^*(\tau), \widehat{S}^*(\tau), \tau \geq 0) \overset{d}{=} (\widehat{U}(\tau), \widehat{S}(\tau), \tau \geq 0).
\end{align}

Substituting back the definitions:
\begin{align}
\left(\frac{\widetilde{U}(c\tau)}{c}, \widetilde{S}(c\tau), \tau \geq 0\right) \overset{d}{=} (\widehat{U}(\tau), \widehat{S}(\tau), \tau \geq 0).
\end{align}

This establishes that $(c^{-1}\widetilde{U}(ct), \widetilde{S}(ct), t \geq 0)$ and $(\widehat{U}(t), \widehat{S}(t), t \geq 0)$ have the same distribution, completing the proof. \qed

\subsection{Proofs of Propositions \ref{prop:conditional_intensity} and \ref{prop:stochastic_ode}} 
\label{proof:conditional_intensity}

In this section, we prove Propositions \ref{prop:conditional_intensity} and \ref{prop:stochastic_ode}.
A key supporting result is Proposition \ref{prop:non-anticipative_adapted} below.
Also, below we will use the notion of filtrations indexed by directed sets like $[0,\infty)^K$ and their associated stopping times and martingales, as in the following Definitions \ref{directed_set_filtration_stopping_time} and \ref{directed_set_martingale}.

\begin{definition} \label{directed_set_filtration_stopping_time}
    Let $(\Omega, \mathbb{F}, \mathbb{P})$ be a probability space.
    A collection of sub-$\sigma$-algebras $\mathcal{F} = (\mathcal{F}_u, \, u \in [0,\infty)^m)$ of $\mathbb{F}$ is a \textit{multi-parameter filtration} indexed by (directed set) $[0,\infty)^m$ if $u_k \le v_k$ for all $k \in [m]$ implies that $\mathcal{F}_u \subset \mathcal{F}_v$.
    A random variable $\tau$ taking values in $[0,\infty)^m$ is an \textit{$\mathcal{F}$-stopping time} if $\bigcap_{k \in [m]} \{ \tau_k \le u_k \} \in \mathcal{F}_u$ for all $u \in [0,\infty)^m$.
\end{definition}

\begin{definition} \label{directed_set_martingale}
    On a probability space $(\Omega, \mathbb{F}, \mathbb{P})$, let $\mathcal{F} = (\mathcal{F}_u, \, u \in [0,\infty)^m)$ be a multi-parameter filtration indexed by (directed set) $[0,\infty)^m$.
    A real-valued process $\xi$ indexed by $[0,\infty)^m$ is an \textit{$\mathcal{F}_u$-martingale} if $\xi(u)$ is $\mathcal{F}_u$-measurable for each $u \in [0,\infty)^m$, $\mathbb{E}[\abs{\xi(u)}] < \infty$ for each $u \in [0,\infty)^m$, and $\mathbb{E}[\xi(v) \mid \mathcal{F}_u] = \xi(u)$ for all $u, v \in [0,\infty)^m$ such that $u_k \le v_k$ for all $k \in [m]$.
\end{definition}

\begin{remark} \label{kurtz_results}
    For further details on multi-parameter filtrations and martingales indexed by directed sets, and their associated stopping times and Optional Stopping Theorem, see \cite{kurtz_etal1980a} or Chapter 2, Section 8 of \cite{ethier_etal1986}.
\end{remark}

\begin{prop} \label{prop:non-anticipative_adapted}
    Let $(\Omega, \mathbb{F}, \mathbb{P})$ be a probability space with independent Poisson processes $Z_1,\dots,Z_K$ with corresponding rates $\lambda_1,\dots,\lambda_K$, and consider the multi-parameter natural filtration (augmented by null sets) $\mathcal{F}^Z = (\mathcal{F}^Z_u, \, u \in [0,\infty)^K)$, with
    \begin{align}
        \mathcal{F}^Z_u = \sigma\bigl( Z_k(v_k), \, v_k \le u_k, \, k = 1,\dots,K\bigr) \vee \sigma(\mathcal{N}), \label{directed_set_filtration}
    \end{align}
    where $\mathcal{N} \subset \mathbb{F}$ is the collection of all $\mathbb{P}$-probability zero sets.
    Suppose $\widehat{U}$ is the unique solution to (\ref{sode1})-(\ref{sode2}) in the sense of Definition \ref{def:unique_solution}.
    Then, the following hold.
    \begin{enumerate}
        \item[(i)] For each $t \ge 0$, $\widehat{U}(t)$ is a $\mathcal{F}^Z$-stopping time. Also, $t \mapsto \widehat{U}(t)$ is a stochastic process adapted to the filtration $\mathcal{F}^U = (\mathcal{F}^U_t, \, t \ge 0)$ defined by $\mathcal{F}^U_t := \mathcal{F}^Z_{\widehat{U}(t)}$.
        \item[(ii)] For each $k=1,\dots,K$, 
        \begin{align}
            Z_k( \widehat{U}_k(t)) - \lambda_k \widehat{U}_k(t) \label{martingale_compensated_process}
        \end{align}
        is a martingale with respect to $\mathcal{F}^U$.
    \end{enumerate} 
\end{prop}

\proof{\textbf{Proof of Proposition \ref{prop:non-anticipative_adapted}.}}
Part (i) follows from Lemma 2.1 and Theorem 2.2(b) in Chapter 6 of \cite{ethier_etal1986}.

Part (ii) is established as follows. 
For each $k$, $Z_k(u_k) - \lambda_k u_k$, with index taken to be $u \in [0,\infty)^K$ (not just $u_k \in [0,\infty)$), is a right-continuous $\mathcal{F}^Z_u$-martingale.
Using Part (i), for $0 \le t' \le t$, we have that $\widehat{U}(t')$ and $\widehat{U}(t)$ are bounded $\mathcal{F}^Z_u$-stopping times with $0 \le \widehat{U}_k(t') \le \widehat{U}_k(t) \le t$ for all $k$.
Then, for each $k$, we have
\begin{align}
    \mathbb{E}\left[ Z_k(\widehat{U}_k(t)) - \lambda_k \widehat{U}_k(t) \mid \mathcal{F}^Z_{\widehat{U}(t')} \right] = Z_k(\widehat{U}_k(t')) - \lambda_k \widehat{U}_k(t'), \nonumber
\end{align}
using Theorem 8.7 from Chapter 2 of \cite{ethier_etal1986}, which is an optional stopping theorem for filtrations and martingales indexed by directed sets like $[0,\infty)^K$. 
So, for each $k$, $Z_k(\widehat{U}_k(t)) - \lambda_k \widehat{U}_k(t)$ is a $\mathcal{F}^U_t = \mathcal{F}^Z_{\widehat{U}(t)}$ martingale.
\qed
\endproof

\proof{\textbf{Proof of Proposition \ref{prop:conditional_intensity}.}}
Consider the point process $\widehat{S}_k(t) := Z_k(\widehat{U}_k(t))$, $k=1,\dots,K$.
From Proposition \ref{prop:non-anticipative_adapted}(i), the process $t \mapsto \lambda_k \widehat{U}_k(t)$ for each $k$ is adapted to the filtration $\mathcal{F}^U$.
It is also continuous, and thus predictable, and it is non-decreasing.
Moreover, from Proposition \ref{prop:non-anticipative_adapted}(ii), we have the martingale structure in (\ref{martingale_compensated_process}).
So, $t \mapsto (\lambda_k \widehat{U}_k(t), \, k = 1,\dots,K)$ is the compensator process of $\widehat{S}(t)$.
Additionally, for each $k$, $t \mapsto \widehat{U}_k(t)$ is absolutely continuous, and the conditional intensity process is given by $t \mapsto \lambda_k \widehat{\Psi}_k(\widehat{U}(t),\widehat{S}(t-))$.
In this case, both the compensator process and the conditional intensity process uniquely characterize the point process, which is a multivariate CIPP; see Chapters 14.1 and 14.3 of \cite{daley_etal2008}.
Using Proposition 7.3.III of \cite{daley_etal2003}, the likelihood expression is given by (\ref{CIPP_marked_likelihood}).
\qed
\endproof

\proof{\textbf{Proof of Proposition \ref{prop:stochastic_ode}.}}
This result follows straightforwardly from well-known random time change theory for point processes.
See Chapter 14.6 of \cite{daley_etal2008}, Theorem 6.19(b) of \cite{kurtz_etal1980b}, or Theorem 1 of \cite{brown_etal1988}.
\qed
\endproof

\subsection{Proof of Pathwise Uniqueness for the Stochastic ODE} \label{proof:uniqueness_SODE}

This subsection proves pathwise uniqueness for the stochastic ODE system \eqref{sode1}--\eqref{sode2} under Assumption \hyperref[A]{A}. 
Specifically, we prove the following proposition, which corresponds to Definition \ref{def:unique_solution} in the paper.

\begin{prop}[Pathwise uniqueness for \eqref{sode1}--\eqref{sode2}]
\label{prop:pathwise_uniqueness}
Suppose Assumption \hyperref[A]{A} holds. In particular, for each $k = 1,\dots,K$, each $s \in \mathbb{Z}_+^K$, and each $T > 0$, the map $u \mapsto \widehat{\Psi}_k(u,s)$ is Lipschitz continuous on $[0,T]^K$.

Fix a probability space $(\Omega, \mathcal{F}, \mathbb{P})$ supporting independent Poisson processes $Z = (Z_1,\dots,Z_K)$ with rates $\lambda_1,\dots,\lambda_K > 0$, respectively. If $(\widehat{U}^1,\widehat{S}^1)$ and $(\widehat{U}^2,\widehat{S}^2)$ are two solutions of \eqref{sode1}--\eqref{sode2} on this probability space (in the sense that they satisfy the equations almost surely), both driven by the same $Z$, then
$\widehat{U}^1(t) = \widehat{U}^2(t)$ for all $t \ge 0$ almost surely,
and therefore also $\widehat{S}^1(t) = \widehat{S}^2(t)$ for all $t \ge 0$ almost surely.
\end{prop}

Between jumps of $\widehat{S}$, equation \eqref{sode1} is an ODE with a fixed success count. We first prove the following standard uniqueness result. 

\begin{lemma}[Uniqueness for the frozen-$s$ ODE] \label{lemma:frozen_s}
Fix $s \in \mathbb{Z}_+^K$ and $T > 0$. Suppose $u \mapsto \widehat{\Psi}(u,s)$ is Lipschitz continuous on $[0,T]^K$ (e.g., with respect to the Euclidean norm). Under Assumption \hyperref[A]{A}, this condition holds because componentwise Lipschitz continuity implies Lipschitz continuity of the vector map on $[0,T]^K$. If two continuous functions $u^1, u^2: [t_0,t_1] \to [0,T]^K$ satisfy
\begin{align}
u^i(t) = u^i(t_0) + \int_{t_0}^t \widehat{\Psi}(u^i(v),s) \, dv, \quad t \in [t_0,t_1], \quad i=1,2,
\end{align}
and have the same initial condition $u^1(t_0) = u^2(t_0)$, then $u^1(t) = u^2(t)$ for all $t \in [t_0,t_1]$.
\end{lemma}

\proof{\textbf{Proof of Lemma \ref{lemma:frozen_s}.}}
Let $L$ be a Lipschitz constant for $\widehat{\Psi}(\cdot,s)$ on $[0,T]^K$. The common initial condition and Lipschitz continuity give
\[
\|u^1(t)-u^2(t)\|_2
\le L\int_{t_0}^t \|u^1(v)-u^2(v)\|_2\,dv,
\qquad t\in[t_0,t_1].
\]
By Gr\"onwall's inequality
\citep{coddington_levinson1955,hartman2002},
\[ \|u^1(t)-u^2(t)\|_2 \le \|u^1(t_0)-u^2(t_0)\|_2 e^{L(t-t_0)} =0, \qquad t\in[t_0,t_1]. \]
The last equality uses the common initial condition
$u^1(t_0)=u^2(t_0)$, so the two solutions coincide throughout
$[t_0,t_1]$.
\qed

\proof{\textbf{Proof of Proposition \ref{prop:pathwise_uniqueness}.}}We fix $T>0$ and let $(\widehat U^1,\widehat S^1)$ and
$(\widehat U^2,\widehat S^2)$ be two solutions driven by the same $Z$.
We prove that the solutions agree on $[0,T]$ by applying
Lemma~\ref{lemma:frozen_s} successively between jumps.

Equation~\eqref{sode1} implies that each $\widehat U_k^i$ is continuous and nondecreasing, with $0\le\widehat U_k^i(t)\le t$. Hence \eqref{sode2} gives $\widehat S_k^i(T)\le Z_k(T)<\infty$ almost surely, so both counting processes have finitely many jumps on $[0,T]$. We fix a realization on which these properties and \eqref{sode1}--\eqref{sode2} hold, with $Z(0)=0$.

Let $0=t_0<\cdots<t_m=T$ list the endpoints and all distinct jump times of either $\widehat S^1$ or $\widehat S^2$ in $(0,T)$. We prove equality on successive intervals by induction. Both solutions start from $(\widehat U^i(0),\widehat S^i(0))=(0,0)$. Suppose they agree at $t_j$, and set $s_j=\widehat S^1(t_j)=\widehat S^2(t_j)$. Neither counting process jumps in $(t_j,t_{j+1})$, so
\[
\widehat S^i(v)=s_j \quad\text{for }v\in[t_j,t_{j+1}), \qquad \widehat S^i(t_{j+1}-)=s_j.
\]
The left limit at $t_{j+1}$ is the value before any jump; the value $\widehat S^i(t_{j+1})$ may differ. Since $\widehat S^i(v-)=s_j$ for $v\in(t_j,t_{j+1})$ and the value at $v=t_j$ does not affect the integral, \eqref{sode1} gives
\[
\widehat U^i(t) =\widehat U^i(t_j) +\int_{t_j}^t\widehat\Psi(\widehat U^i(v),s_j)\,dv, \qquad t\in[t_j,t_{j+1}),\quad i=1,2.
\]
We apply Lemma~\ref{lemma:frozen_s} on each closed interval $[t_j,r]$ with $t_j<r<t_{j+1}$ to obtain $\widehat U^1(t)=\widehat U^2(t)$ for all $t\in[t_j,t_{j+1})$. Since $\widehat U^1$ and $\widehat U^2$ are continuous by \eqref{sode1}, taking $t\uparrow t_{j+1}$ gives $\widehat U^1(t_{j+1})=\widehat U^2(t_{j+1})$. The counting processes already agree on $[t_j,t_{j+1})$; at the endpoint, \eqref{sode2} and the shared $Z$ give
\[
\widehat S^1(t_{j+1}) =Z(\widehat U^1(t_{j+1})) =Z(\widehat U^2(t_{j+1})) =\widehat S^2(t_{j+1}).
\]
Thus the solutions agree after any jump at $t_{j+1}$, completing the induction and proving equality on $[0,T]$.

Finally, we apply the result with $T=n$ for $n=1,2,\ldots$. The intersection of the corresponding countably many probability-one events still has probability one. On this intersection, the solutions agree for all $t\ge0$, which establishes pathwise uniqueness.
\qed

\section{Proofs of Sampling Function Convergence} \label{app:proofs2}

\subsection{Proof of Proposition \ref{prop:generalSampling}}
\label{app:sampling_func_conv}

Fix $s\in\mathbb Z_+^K$, an arm $k$, and $T>0$, and let $L,\gamma_0$ be as in condition \emph{(ii)}.
Write $P_\gamma(u):=\gamma\lfloor u/\gamma\rfloor$, with the floor taken coordinatewise. Since each coordinate of $P_\gamma(u)-u$ belongs to $(-\gamma,0]$, for $u,u'\in[0,T]^K$,
\[
 \|P_\gamma(u)-P_\gamma(u')\|_2
 \le \|u-u'\|_2+\sqrt K\,\gamma.
\]
Applying condition \emph{(ii)} at the integer vectors $\lfloor u/\gamma\rfloor$ and $\lfloor u'/\gamma\rfloor$ therefore gives
\begin{equation}\label{new-general-grid-bound}
 |\widehat\Psi_k^\gamma(u,s)-\widehat\Psi_k^\gamma(u',s)|
 \le L\|u-u'\|_2+L\sqrt K\,\gamma.
\end{equation}
Letting $\gamma\downarrow0$ at the fixed points $u$ and $u'$ and using condition \emph{(i)}, we obtain
\[
 |\widehat\Psi_k(u,s)-\widehat\Psi_k(u',s)|\le L\|u-u'\|_2.
\]
Thus the limit is $L$-Lipschitz on $[0,T]^K$.

Let $\varepsilon>0$ and set $\delta=\varepsilon/(4\max\{L,1\})$. We choose finitely many points $u^1,\ldots,u^N$ in $[0,T]^K$ so that every point in the cube is at Euclidean distance less than $\delta$ from at least one of them. Such a collection is called a finite $\delta$-net and it exists because the cube $[0, T]^K$ is compact.
By pointwise convergence at these finitely many centers $\{u^1,\ldots,u^N\}$ , there exists $\bar\gamma>0$ with
$|\widehat\Psi_k^\gamma(u^i,s)-\widehat\Psi_k(u^i,s)|<\varepsilon/4$ for all $i$ and all $0<\gamma\le\bar\gamma$.
Set
\[
\gamma_1:=\min\left\{\gamma_0,\bar\gamma,\frac{\varepsilon}{8\sqrt K\max\{L,1\}}\right\}.
\]
Then both the bound at the centers and $L\sqrt K\,\gamma\le\varepsilon/8$ hold for every $0<\gamma\le\gamma_1$.
For any $u\in[0,T]^K$, pick $u^i$ with $\|u-u^i\|_2<\delta$; then for $\gamma\le\gamma_1$,
\begin{align*}
 |\widehat\Psi_k^\gamma(u,s)-\widehat\Psi_k(u,s)|
 &\le |\widehat\Psi_k^\gamma(u,s)-\widehat\Psi_k^\gamma(u^i,s)|\\
 &\quad+|\widehat\Psi_k^\gamma(u^i,s)-\widehat\Psi_k(u^i,s)|
       +|\widehat\Psi_k(u^i,s)-\widehat\Psi_k(u,s)|\\
 &\le 2L\delta+L\sqrt K\,\gamma+\varepsilon/4<\varepsilon.
\end{align*}
As $\varepsilon>0$ and $u$ were arbitrary, the convergence is uniform on $[0,T]^K$, and the limit is $L$-Lipschitz.
The values of the limit belong to $(0,1)$ by condition \emph{(i)}, so all parts of Assumption A hold.
\qed

\subsection{Proof of Proposition \ref{prop:KarmedDBBM}} \label{pf:KarmedDBBM}

Without loss of generality, we only show the result for trial type $k$ and fix $s\in\mathbb Z_+^K$. If $K=1$, the sampling function is identically one and the proposition's convergence and Lipschitz conclusions are immediate. We therefore assume $K\ge2$ below.
\subsubsection{Pointwise Convergence}

Firstly, we show that $ \widehat{\Psi}_k^\gamma(u)$ has the following pointwise limit as $\gamma\downarrow0$.
For each arm $i$, define
\[ a_i:=\alpha_0+s_i, \qquad m_i^\gamma(u):=\frac b\gamma+\left\lfloor\frac{u_i}{\gamma}\right\rfloor-s_i .
\]
Then for system $\gamma$, the Beta posterior draw for arm $i$ is
\[
B_i^\gamma(u)\sim \operatorname{Beta}\bigl(a_i,m_i^\gamma(u)\bigr),
\]
with the \(B_i^\gamma(u)\)'s independent across arms.  Notice that
\begin{align} \label{eq:mi_gamma_limit}
\gamma m_i^\gamma(u) = b+\gamma\left\lfloor u_i/\gamma\right\rfloor-\gamma s_i\longrightarrow b+u_i \qquad
\text{as }\gamma\downarrow0.
\end{align}

We use the following standard Beta-to-Gamma limit: \\
\noindent\textbf{\underline{Fact:}} if
$a>0$, $m^\gamma\to\infty$, and
$\gamma m^\gamma\to r\in(0,\infty)$, then
\begin{align} \label{eq:beta_gamma}
    \frac{1}{\gamma}\operatorname{Beta}(a,m^\gamma) \Rightarrow \operatorname{Gamma}(a,r)
\end{align}
where the Gamma distribution is parameterized by shape and rate.

Applying \eqref{eq:beta_gamma} with \(a=a_i\) and
\(r=b+u_i\), \eqref{eq:mi_gamma_limit} gives
\[
\frac{B_i^\gamma(u)}{\gamma}
\Rightarrow
G_i(u),
\qquad
G_i(u)\sim
\operatorname{Gamma}(\alpha_0+s_i,b+u_i).
\]
Because the Beta posterior draws are independent across arms, the vector converges jointly:
\begin{align}  \label{eq:beta_gamma_converge}
\left( \frac{B_1^\gamma(u)}{\gamma}, \ldots, \frac{B_K^\gamma(u)}{\gamma}
\right)
\Rightarrow
\bigl(G_1(u),\ldots,G_K(u)\bigr),
\end{align}
where the limiting Gamma random variables are independent.

Multiplying all arms by the same positive constant $1/\gamma$ does not change which arm is largest.  Thus
\[ \widehat\Psi_k^\gamma(u) = \mathbb P\left( \frac{B_k^\gamma(u)}{\gamma} > \max_{i\neq k} \frac{B_i^\gamma(u)}{\gamma} \right).
\]
Note here that the probability of any tie is zero. To see this, we notice that for each fixed $u$ and any two distinct arms $i$ and $j$, the limiting variables $G_i(u)$ and $G_j(u)$ are independent and have continuous densities. Conditional on the value of $G_j(u)$, the probability that $G_i(u)$ equals that value is therefore zero, so $\mathbb P(G_i(u)=G_j(u))=0$. Since there are only finitely many pairs of arms, the probability of any tie is zero. Thus the no-tie property and the joint convergence in \eqref{eq:beta_gamma_converge} allow us to apply the Portmanteau theorem \citep[Theorem~2.1]{billingsley_1999}, giving
\[
\widehat\Psi_k^\gamma(u) \longrightarrow \mathbb P\left( G_k(u)> \max_{i\neq k}G_i(u) \right).
\]
That is,
\[
\widehat\Psi_k^\gamma(u,s) \longrightarrow \widehat\Psi_k(u,s) := \mathbb P\left( \operatorname{Gamma}(\alpha_0+s_k,b+u_k) > \max_{i\neq k} \operatorname{Gamma}(\alpha_0+s_i,b+u_i) \right).
\]

For $K\ge2$, the positive Gamma densities imply that the limiting probability lies strictly between zero and one, proving condition \emph{(i)} of Proposition~\ref{prop:generalSampling}.

\subsubsection{Equi-Lipschitz Continuity}
We prove the lattice Lipschitz condition using a smooth extension to non-integer values. For each arm \(i\), write
\[ a_i:=\alpha_0+s_i, \qquad \widetilde m_i^\gamma(u):=\frac{b+u_i}{\gamma}-s_i.
\]
For all sufficiently small $\gamma \leq \gamma_0$, $\widetilde m_i^\gamma(u)>0$ for all \(u\in[0,T]^K\).  Let
\[
\widetilde B_i^\gamma(u)\sim \operatorname{Beta}(a_i,\widetilde m_i^\gamma(u)),
\qquad i=1,\ldots,K,
\]
The auxiliary draws $\widetilde B_i^\gamma(u)$ are independent across arms. Define the smooth auxiliary sampling function by
\[ F_k^\gamma(u,s) = \mathbb P\left( \widetilde B_k^\gamma(u)> \max_{i\neq k}\widetilde B_i^\gamma(u) \right).
\]
Let $v^\gamma(u):=\gamma\lfloor u/\gamma\rfloor$, with the floor taken componentwise. The auxiliary function agrees with the discrete rule on the lattice, giving
\begin{equation}\label{new-beta-grid-bridge}
\Psi_k^\gamma(n,s)=F_k^\gamma(\gamma n,s),\qquad
\widehat\Psi_k^\gamma(u,s)=F_k^\gamma(v^\gamma(u),s).
\end{equation}
For fixed $s$, choose $0<\gamma_0\le b/4$ small enough that $b-\gamma s_i\ge b/2$ for every arm and $0<\gamma\le\gamma_0$. Then both $m_i^\gamma(u)$ and $\widetilde m_i^\gamma(u)$ are at least $b/(2\gamma)\ge2$, uniformly over $u\in[0,T]^K$. Thus both the actual and auxiliary Beta distributions are well-defined throughout $[0,T]^K$, including at $u=0$.

It suffices to show that the partial derivatives
\[
\frac{\partial}{\partial u_j}F_k^\gamma(u,s)
\]
are bounded uniformly over \(u\in[0,T]^K\), \(j=1,\ldots,K\), and all small \(\gamma \leq \gamma_0\).
This is because the mean value inequality gives a Lipschitz constant $L$ for $F_k^\gamma(\cdot,s)$ on $[0,T]^K$ that is independent of $\gamma$. By \eqref{new-beta-grid-bridge}, evaluating this bound at $\gamma n,\gamma n'\in[0,T]^K$ gives $|\Psi_k^\gamma(n,s)-\Psi_k^\gamma(n',s)|\le L\gamma\|n-n'\|_2$, which is condition \emph{(ii)} of Proposition~\ref{prop:generalSampling}. The same bound also controls the effect of rounding. Since $\|v^\gamma(u)-u\|_2\le\sqrt K\,\gamma$, we have
\[
\sup_{u\in[0,T]^K}|\widehat\Psi_k^\gamma(u,s)-F_k^\gamma(u,s)|\le L\sqrt K\,\gamma.
\]
Thus, although $\widehat\Psi_k^\gamma$ may jump between grid cells, rounding creates only a uniformly vanishing error. Bounding the derivatives of $F_k^\gamma$ therefore gives both the required lattice bound and control of this error.

Fix a coordinate \(j\).  Since \(u_j\) enters only the second Beta parameter
\(\widetilde m_j^\gamma(u)\), and
\[
\frac{\partial \widetilde m_j^\gamma(u)}{\partial u_j}=\frac1\gamma,
\]
we differentiate the win probability with respect to $\widetilde m_j^\gamma$.  Let \(f_{a,m}\) denote the \(\operatorname{Beta}(a,m)\) density.  Its score with respect to \(m\) is
\[
\frac{\partial}{\partial m}\log f_{a,m}(x)
= \log(1-x)-\{\psi(m)-\psi(a+m)\},
\]
where \(\psi\) is the digamma function. For each fixed sufficiently small $\gamma$, the auxiliary Beta parameters range over compact subsets of $(0,\infty)$. For fixed $a>0$ and $m\in[m_-,m_+]\subset(0,\infty)$, the density derivative satisfies
\[
\left|\frac{\partial}{\partial m}f_{a,m}(x)\right|
\le Cx^{a-1}(1-x)^{m_--1}\bigl(1+|\log(1-x)|\bigr),
\qquad 0<x<1,
\]
for some finite $C$. The right-hand side is integrable. Applying these bounds to the joint density, with the win indicator bounded by one, justifies differentiation under the integral sign. The dominating bound may depend on $\gamma$; the derivative bound uniform in $\gamma$ is established below. Therefore, if
\[ h(\widetilde B^\gamma) := \mathbb{I}\left( \widetilde B_k^\gamma>\max_{i\neq k}\widetilde B_i^\gamma \right), \]
then differentiating under the integral sign gives
\begin{align}\label{eq:beta_sample_gradient}
\frac{\partial}{\partial u_j}F_k^\gamma(u,s) = \frac1\gamma \mathbb E\left[ h(\widetilde B^\gamma) \left\{ \log(1-\widetilde B_j^\gamma) - \mu_j^\gamma \right\} \right],
\end{align}

where
\[ \mu_j^\gamma := \mathbb E[\log(1- \widetilde B_j^\gamma)] = \psi( \widetilde m_j^\gamma)-\psi(a_j+ \widetilde m_j^\gamma).
\]
Here we used the standard Beta identity
\[
\mathbb E[\log(1-B)] = \psi(m)-\psi(a+m), \qquad B\sim\operatorname{Beta}(a,m).
\]

Now condition on \( \widetilde B_j^\gamma\).  Define
\[
\bar h_j(\widetilde B_j^\gamma) := \mathbb E[h(\widetilde B^\gamma)\mid \widetilde B_j^\gamma].
\]
where $0\le \bar h_j(\widetilde B_j^\gamma)\le1.$ Using the tower property in \eqref{eq:beta_sample_gradient},
\begin{align}
    \label{eq:beta_sample_gradient2}\frac{\partial}{\partial u_j}F_k^\gamma(u,s) = \frac1\gamma \mathbb E\left[ \bar h_j(\widetilde B_j^\gamma) \left\{ \log(1-\widetilde B_j^\gamma) - \mu_j^\gamma \right\} \right]  = \frac1\gamma \operatorname{Cov}
\left( \bar h_j(\widetilde B_j^\gamma), \log(1-\widetilde B_j^\gamma) \right).
\end{align}
The last equality holds because $\mu_j^\gamma =\mathbb{E}[\log(1-\widetilde B_j^\gamma)] $.
By Cauchy--Schwarz,
\[ \left| \frac{\partial}{\partial u_j}F_k^\gamma(u,s) \right|
\le
\frac1\gamma \sqrt{\operatorname{Var}(\bar h_j(\widetilde B_j^\gamma))} \sqrt{\operatorname{Var}(\log(1-\widetilde B_j^\gamma))} \leq  \frac{1}{2\gamma}\sqrt{\operatorname{Var}(\log(1-\widetilde B_j^\gamma))}.
\]
Here, the last inequality holds because \(0\le \bar h_j\le1\), so $ \operatorname{Var}(\bar h_j(\widetilde B_j^\gamma))\le\frac14. $

Also, for \(B\sim\operatorname{Beta}(a,m)\),
\[ \operatorname{Var}(\log(1-B)) = \psi'(m)-\psi'(a+m), \]
where \(\psi'\) is the trigamma function.  Hence
\begin{align} \label{eq:beta_gradient_upper}  
\left| \frac{\partial}{\partial u_j}F_k^\gamma(u,s) \right|
\le
\frac{1}{2\gamma} \sqrt{ \psi'(\widetilde m_j^\gamma)-\psi'(a_j+\widetilde m_j^\gamma) }.
\end{align}

It remains to bound the trigamma difference.  Using the series representation
\[ \psi'(x)=\sum_{r=0}^{\infty}\frac1{(x+r)^2}, \]
we have
\[
\psi'(m)-\psi'(a+m) = \sum_{r=0}^{\infty} \left[
\frac1{(m+r)^2} - \frac1{(a+m+r)^2} \right].
\]
For each \(r\),
\[
\frac1{(m+r)^2} - \frac1{(a+m+r)^2} = \frac{a\{2(m+r)+a\}} {(m+r)^2(a+m+r)^2}
\le
\frac{2a}{(m+r)^3}
\]
for every $a,m>0$. Since $x\mapsto(m+x)^{-3}$ is decreasing, for $m\ge2$,
\[
\begin{aligned}
\psi'(m)-\psi'(a+m)
&\le 2a\sum_{r=0}^{\infty}(m+r)^{-3}\\
&\le 2a\left(m^{-3}+\int_0^\infty(m+x)^{-3}\,dx\right)\\
&=\frac{2a}{m^3}+\frac{a}{m^2}
\le\frac{2a}{m^2}.
\end{aligned}
\]
Applying the inequality above with \(a=a_j\) and \(m=\widetilde m_j^\gamma(u)\), equation \eqref{eq:beta_gradient_upper} gives
\begin{align} \label{eq:beta_gradient_upper2}
\left| \frac{\partial}{\partial u_j}F_k^\gamma(u,s) \right|
\le \frac{1}{2\gamma} \sqrt{\frac{2a_j}{(\widetilde m_j^\gamma(u))^2}}
= \frac{\sqrt{2a_j}}{2\,\gamma \widetilde m_j^\gamma(u)}.
\end{align}
Since \(u_j\ge0\), for all sufficiently small \(\gamma\), $\gamma \widetilde m_j^\gamma(u)\ge \frac b2 $ uniformly over \(u\in[0,T]^K\).  Substituting this into
\eqref{eq:beta_gradient_upper2}, we obtain
\[ \left| \frac{\partial}{\partial u_j}F_k^\gamma(u,s) \right|
\le \frac{\sqrt{2a_j}}{b} = \frac{\sqrt{2(\alpha_0+s_j)}}{b}.
\]
This bound is independent of \(u\in[0,T]^K\) and independent of all sufficiently small \(\gamma\).

Since the bound holds for each coordinate \(j\), the gradient satisfies
\[
\|\nabla_uF_k^\gamma(u,s)\|_2
\le
\sqrt K
\max_{1\le j\le K}
\frac{\sqrt{2(\alpha_0+s_j)}}{b}.
\]
Therefore, for all \(u,u'\in[0,T]^K\),
\[ \left| F_k^\gamma(u,s) - F_k^\gamma(u',s) \right|
\le
\sqrt K
\max_{1\le j\le K}
\frac{\sqrt{2(\alpha_0+s_j)}}{b}
\|u-u'\|_2.
\]
Evaluating this bound at $u=\gamma n$ and $u'=\gamma n'$ gives
\[
|\Psi_k^\gamma(n,s)-\Psi_k^\gamma(n',s)|
\le L\gamma\|n-n'\|_2,
\qquad
L:=\sqrt K\max_{1\le j\le K}\frac{\sqrt{2(\alpha_0+s_j)}}b,
\]
for all lattice points in the range required by condition \emph{(ii)} of Proposition~\ref{prop:generalSampling}. Together with the pointwise convergence and strict positivity established above, that proposition gives uniform convergence on $[0,T]^K$ and Lipschitz continuity of the limit.

\qed

\subsection{Proof of Lemma \ref{lemma:conv_estimator}} \label{app:sampling_convergence_logistic}

Fix $s\in\mathbb Z_+^K$ and $u\in[0,\infty)^K$. Recall that $b,\alpha_0,c>0$ and every feature vector has first coordinate one. Write
\[
v^\gamma(u):=\gamma\lfloor u/\gamma\rfloor,\qquad
e_0:=(1,0,\ldots,0)^\top.
\]
Here $b+v_k^\gamma(u)\ge b>0$ and $v^\gamma(u)\to u$ as $\gamma\downarrow0$.

The estimator $\hat\theta^\gamma$ solves
\begin{equation}\label{eq:thetahatp}
\hat\theta^\gamma(u,s)=\arg\min_\theta
\sum_{k=1}^K \Bigl[\frac{b+v_k^\gamma(u)}\gamma
\log(1+e^{\theta^\top x^{(k)}})
-(s_k+\alpha_0)\theta^\top x^{(k)}\Bigr]
+\frac c2\|\theta_{1:d}\|_2^2.
\end{equation}

We first show that the logistic objective in \eqref{eq:thetahatp} and the Poisson objective in \eqref{eq:pois_theta} each have a unique minimizer. We will then compare their first-order conditions to establish the claimed convergence.

For existence, consider the logistic objective in \eqref{eq:thetahatp}. Since $s$ is fixed and $b>0$, for all sufficiently small $\gamma$ we have $(b+v_k^\gamma(u))/\gamma>s_k+\alpha_0>0$ for every $k$. Thus each scalar logistic loss is bounded below and tends to infinity as its linear predictor tends to either $+\infty$ or $-\infty$. Whenever the objective is bounded above, the ridge penalty bounds the slopes, and the scalar losses then bound the intercept because every feature vector has first coordinate one. Continuity therefore ensures that the objective attains its minimum. For uniqueness, consider the Hessian of the logistic objective in \eqref{eq:thetahatp}. The ridge penalty gives strictly positive curvature in directions with a nonzero slope component, while the logistic losses give strictly positive curvature in the pure-intercept direction. Hence the Hessian is positive definite, and the objective is strictly convex with a unique minimizer.

Existence and uniqueness of the minimizer of the Poisson objective in \eqref{eq:pois_theta} follow similarly, and we omit the analogous argument.

Since the objective function in \eqref{eq:thetahatp} is convex, the solution $\hat\theta^\gamma$ is characterized by the first-order condition:
\begin{equation}\label{eq:foc_LA2}
\sum_{k=1}^K \frac{b+v_k^\gamma(u)}\gamma
\frac{x^{(k)}}{1+\exp(-x^{(k)\top}\hat\theta^\gamma)}
-\sum_{k=1}^K(s_k+\alpha_0)x^{(k)}
+c\begin{bmatrix}0\\\hat\theta^\gamma_{1:d}\end{bmatrix}=0.
\end{equation}

We aim to show that as $\gamma\downarrow0$, the solution $\hat\theta^\gamma$ approaches $\hat\theta+[\log\gamma,0,\ldots,0]^\top$, where $\hat\theta$ is defined in \eqref{eq:pois_theta}.

To this end, define the shifted estimator $\tilde\theta^\gamma$ by subtracting $\log\gamma$ from the intercept,
\[
\tilde\theta^\gamma(u,s):=\hat\theta^\gamma(u,s)- (\log\gamma)e_0.
\]
Substituting this into \eqref{eq:foc_LA2}, we get
\begin{align*}
&\sum_{k=1}^K\frac{b+v_k^\gamma(u)}\gamma
\frac{x^{(k)}}{1+\exp(-x^{(k)\top}(\tilde\theta^\gamma+(\log\gamma)e_0))}
-\sum_{k=1}^K(s_k+\alpha_0)x^{(k)}
+c\begin{bmatrix}0\\\tilde\theta^\gamma_{1:d}\end{bmatrix}=0\\
\Longleftrightarrow\quad
&\sum_{k=1}^K(b+v_k^\gamma(u))
\frac{\exp(x^{(k)\top}\tilde\theta^\gamma)}
{1+\gamma\exp(x^{(k)\top}\tilde\theta^\gamma)}x^{(k)}
-\sum_{k=1}^K(s_k+\alpha_0)x^{(k)}
+c\begin{bmatrix}0\\\tilde\theta^\gamma_{1:d}\end{bmatrix}=0.
\end{align*}
Keeping $u$ fixed, we replace $v^\gamma(u)$ by an independent continuous variable $v$ when applying the implicit function theorem. Define
\begin{equation}\label{new-logistic-smooth-root}
G(\gamma,v,\eta):=
\sum_{k=1}^K(v_k+b)
\frac{\exp(x^{(k)\top}\eta)}{1+\gamma\exp(x^{(k)\top}\eta)}x^{(k)}
-\sum_{k=1}^K(s_k+\alpha_0)x^{(k)}
+c\begin{bmatrix}0\\\eta_{1:d}\end{bmatrix}.
\end{equation}
Thus, the shifted estimator $\tilde\theta^\gamma(u,s)$ satisfies $G(\gamma,v^\gamma(u),\tilde\theta^\gamma(u,s))=0$. Additionally, $G(0,u,\eta)$ is exactly the gradient of the Poisson objective in \eqref{eq:pois_theta}, evaluated at $\eta$. The first-order condition of the Poisson objective in \eqref{eq:pois_theta} gives
\[
G(0,u,\hat\theta)
=\sum_{k=1}^K(u_k+b)e^{x^{(k)\top}\hat\theta}x^{(k)}
-\sum_{k=1}^K(s_k+\alpha_0)x^{(k)}
+c\begin{bmatrix}0\\\hat\theta_{1:d}\end{bmatrix}=0.
\]

For fixed  $u$ and $s,$ $(\gamma,v^\gamma(u))\to(0,u)$ as $\gamma\downarrow0$ and $\hat\theta$ solves the limiting equation $G(0,u,\hat\theta)=0$. To establish convergence of the estimator $\tilde\theta^\gamma(u,s)$ to $\hat\theta(u,s)$ , we seek to apply the implicit function theorem at $(0,u,\hat\theta)$ to obtain a local
solution $\eta(\gamma,v)$ continuous in $(\gamma,v)$ near $(0,u)$, which requires verifying two hypotheses: continuous differentiability
of $G$ near $(0,u,\hat\theta)$ and invertibility of
$\partial G/\partial\eta$ at that point.  

First, $G$ is continuously differentiable in an open neighborhood of $(0,u,\hat\theta)$ because the denominators $1+\gamma e^{x^{(k)\top}\eta}$ and coefficients $v_k+b$ remain positive when $(\gamma,v,\eta)$ is sufficiently close to $(0,u,\hat\theta)$. 

Second, we check whether the matrix $\partial G/\partial\eta$, whose entries are $\partial G_i/\partial\eta_j$, is invertible at $(0,u,\hat\theta)$. We have
\[
\frac{\partial G}{\partial\eta}(0,u,\hat\theta)
=\sum_{k=1}^K(u_k+b)e^{x^{(k)\top}\hat\theta}
 x^{(k)}x^{(k)\top}
+c\begin{bmatrix}0&0\\0&I_d\end{bmatrix}.
\]
For any nonzero vector $w=(w_0,w_{1:d}^\top)^\top$, we have
\[
w^\top \frac{\partial G}{\partial\eta}(0,u,\hat\theta)w
=\sum_{k=1}^K(u_k+b)e^{x^{(k)\top}\hat\theta}(w^\top x^{(k)})^2
+c\|w_{1:d}\|_2^2>0.
\]
To see this, if $w_{1:d}\ne0$, the last term is strictly positive. If $w_{1:d}=0$, then $w_0\ne0$ and $w^\top x^{(k)}=w_0$ for every arm. Every coefficient $(u_k+b)e^{x^{(k)\top}\hat\theta}$ is positive, so the sum is strictly positive in this case. Thus the matrix is positive definite and hence invertible, even at $u=0$.

Therefore, for $(\gamma,v)$ sufficiently close to $(0,u)$, the implicit function theorem gives a unique solution $\eta(\gamma,v)$ near $\hat\theta$ to the equation $G(\gamma,v,\eta)=0$. The solution $\eta(\gamma,v)$ varies continuously with $(\gamma,v)$ and satisfies $\eta(0,u)=\hat\theta$.

By \eqref{eq:foc_LA2} and uniqueness of the logistic minimizer, $\tilde\theta^\gamma(u,s)$ is the unique solution of $G(\gamma,v^\gamma(u),\eta)=0$. Since $(\gamma,v^\gamma(u))\to(0,u)$, continuity of $\eta$ gives
\[
\tilde\theta^\gamma(u,s)=\eta(\gamma,v^\gamma(u))\longrightarrow\eta(0,u)=\hat\theta(u,s).
\]

Finally, substituting back the original variable, we get that as $\gamma\downarrow0$
\[
\hat\theta^\gamma(u,s)-[\log\gamma,0,\ldots,0]^\top
=\tilde\theta^\gamma(u,s)\longrightarrow\hat\theta(u,s).
\]
This completes the proof. \qed

\subsection{Proof of Proposition \ref{prop:detLA_sampling}} \label{app:sampling_convergence_prop}

\subsubsection{Convergence of Precision Matrix }

We first show the convergence of the precision matrix $\hat C^\gamma$.

As in the proof of Lemma~\ref{lemma:conv_estimator}, let $e_0=(1,0,\ldots,0)^\top$ and write
\[
v^\gamma(u):=\gamma\lfloor u/\gamma\rfloor,\qquad
\tilde\theta^\gamma(u,s):=\hat\theta^\gamma(u,s)-(\log\gamma)e_0.
\]
Lemma~\ref{lemma:conv_estimator} gives $\tilde\theta^\gamma(u,s)\to\hat\theta(u,s)$ for fixed $(u,s)$, and $b+v_k^\gamma(u)\to u_k+b$. Since each feature vector has intercept coordinate one, substituting $\hat\theta^\gamma=\tilde\theta^\gamma+(\log\gamma)e_0$ into the precision formula \eqref{eq:logistic_bandit_cov} gives
\begin{equation}\label{new-logistic-actual-precision}
\hat C^\gamma(u,s)
=\sum_{k=1}^K (b+v_k^\gamma(u))
\frac{e^{x^{(k)\top}\tilde\theta^\gamma(u,s)}}
{(1+\gamma e^{x^{(k)\top}\tilde\theta^\gamma(u,s)})^2}
 x^{(k)}x^{(k)\top}
+c\begin{bmatrix}0&0\\0&I_d\end{bmatrix}.
\end{equation}
Consequently,
\begin{equation}\label{new-logistic-limit-precision}
\hat C^\gamma(u,s)\longrightarrow
\sum_{k=1}^K(u_k+b)e^{x^{(k)\top}\hat\theta(u,s)}x^{(k)}x^{(k)\top}
+c\begin{bmatrix}0&0\\0&I_d\end{bmatrix}=\hat C(u,s).
\end{equation}
The matrix $\hat C(u,s)$ in \eqref{new-logistic-limit-precision} is positive definite because $b,c>0$ and every feature vector has intercept coordinate one. Continuity of matrix inversion therefore gives $(\hat C^\gamma)^{-1}\to\hat C^{-1}$.

\subsubsection{Pointwise Convergence} \label{app:logist_pointwise_conv}

We then establish the pointwise convergence of the sampling function.

Define 
\begin{equation}\label{new-logistic-comparison-set}
A_k:=\{z\in\mathbb R^{1+d}:z^\top x^{(k)}>z^\top x^{(j)}\text{ for every }j\ne k\}.
\end{equation}
Thus $\widehat\Psi_k^\gamma(u,s)$ is the probability that its Gaussian coefficient draw lies in $A_k$. 

Recall that Scheff\'e's lemma states that probability densities converging almost everywhere to a probability density converge in $L^1$, and hence their distributions converge in total variation \citep{scheffe_1947}. Here, convergence of the means $\tilde\theta^\gamma$ and covariance matrices $(\hat C^\gamma)^{-1}$ to $\hat\theta$ and the positive definite matrix $\hat C^{-1}$ gives pointwise convergence of the Gaussian densities. Applying Scheff\'e's lemma gives convergence of the probability of the fixed measurable set $A_k$, and hence
\begin{align*}
\widehat\Psi_k^\gamma(u,s)
&=\mathbb P\{Z\in A_k:Z\sim\mathcal N(\hat\theta^\gamma,(\hat C^\gamma)^{-1})\}\\
&=\mathbb P\{Z\in A_k:Z\sim\mathcal N(\tilde\theta^\gamma,(\hat C^\gamma)^{-1})\}\\
&\longrightarrow\mathbb P\{Z\in A_k:Z\sim\mathcal N(\hat\theta,\hat C^{-1})\}
=\widehat\Psi_k(u,s).
\end{align*}

The second equality holds because all feature vectors have intercept coordinate one so shifting $\theta$ by $[\log\gamma,0,\ldots,0]^\top$ does not change the comparison result. This establishes the pointwise convergence of $\widehat\Psi_k^\gamma$ to $\widehat\Psi_k$.The assumption in Proposition~\ref{prop:detLA_sampling} that each arm is uniquely optimal for some coefficient vector ensures that every comparison set $A_k$ in \eqref{new-logistic-comparison-set} is nonempty. Each $A_k$ is open because it is defined by strict linear inequalities. The nonsingular limiting Gaussian therefore assigns each set positive probability, and their pairwise disjointness together with $K\ge2$ gives $0<\widehat\Psi_k(u,s)<1$.

\subsubsection{Equi-Lipschitz Continuity}

Fix \(s\in\mathbb Z_+^K\), an arm \(k\), and \(T>0\). Set $M:=\max_{1\le j\le K}\|x^{(j)}\|_2<\infty$.

To verify condition (ii) of Proposition \ref{prop:generalSampling}, we will construct a smooth version of the sampling function and bound its derivative uniformly over $u\in[0,T]^K$ and all sufficiently small $\gamma$. We first choose an upper bound $\gamma_0>0$ and then establish these bounds for every $0<\gamma\le\gamma_0$. 

Define the augmented success counts and their total by
\[
\bar s_j:=s_j+\alpha_0,\qquad j=1,\ldots,K,\qquad
\bar S:=\sum_{j=1}^K\bar s_j.
\]
We choose $0<\gamma_0<b/(2\bar S)$. This ensures that the mean estimator defined below exists and will also be used to bound its intercept uniformly in $u$ and $\gamma$. 
For $u\in[0,T]^K$ and $0<\gamma\le\gamma_0$, define

\begin{equation}\label{new-logistic-auxiliary-estimator}
\eta^\gamma(u,s):=\arg\min_{\eta\in\mathbb R^{1+d}}
\left\{
\sum_{j=1}^K\left[
\frac{u_j+b}{\gamma}\log\bigl(1+\gamma e^{\eta^\top x^{(j)}}\bigr)
-\bar s_j\eta^\top x^{(j)}
\right]
+\frac c2\|\eta_{1:d}\|_2^2
\right\}.
\end{equation}
The objective in \eqref{new-logistic-auxiliary-estimator} is obtained from the logistic objective in \eqref{eq:thetahatp} by replacing $v^\gamma(u)$ with $u$, substituting $\theta=\eta+(\log\gamma)e_0$, and omitting the constant $-\bar S\log\gamma$. Since $(u_j+b)/\gamma>\bar s_j>0$, the existence and uniqueness argument in the proof of Lemma~\ref{lemma:conv_estimator} gives a unique minimizer $\eta^\gamma(u,s)$.

Define the precision matrix by
\begin{equation}\label{eq:logistic_Cgamma}
C^\gamma(u,s):=
\sum_{j=1}^K(u_j+b)
\frac{e^{\eta^{\gamma\top}x^{(j)}}}{\bigl(1+\gamma e^{\eta^{\gamma\top}x^{(j)}}\bigr)^2}
x^{(j)}x^{(j)\top}
+c\begin{bmatrix}0&0\\0&I_d\end{bmatrix}.
\end{equation}
The Hessian $C^\gamma(u,s)$ of the objective in \eqref{new-logistic-auxiliary-estimator}, evaluated at $\eta^\gamma(u,s)$, is positive definite by the argument  in the proof of Lemma~\ref{lemma:conv_estimator}. We now define
\begin{align} \nonumber
F_k^\gamma(u,s)&:=
\mathbb P\left(
\theta^\top x^{(k)}>
\max_{j\ne k}\theta^\top x^{(j)}  ~\middle|~ \theta\sim\mathcal N\bigl(
\eta^\gamma(u,s),(C^\gamma(u,s))^{-1}
\bigr) 
\right).\\ \label{new-logistic-auxiliary-sampling}
&= \int_{\mathbb R^{1+d}}
\mathbb I\{z\in A_k\}\,
\phi\bigl(z;\eta^\gamma(u,s),(C^\gamma(u,s))^{-1}\bigr)\,dz,
\end{align} 
 where $A_k$ is defined in \eqref{new-logistic-comparison-set}, and $\phi(\cdot;\mu,C^{-1})$ is the Gaussian density with mean $\mu$ and covariance $C^{-1}$. By \eqref{eq:thetahatp} and \eqref{new-logistic-actual-precision}, $F_k^\gamma$ is a smoothed version of $\Psi_k^\gamma$. In particular,  
\begin{equation}\label{new-logistic-grid-bridge}
\Psi_k^\gamma(n,s)=F_k^\gamma(\gamma n,s),\qquad
\widehat\Psi_k^\gamma(u,s)=F_k^\gamma(v^\gamma(u),s).
\end{equation}
The identities in \eqref{new-logistic-grid-bridge} allow us to obtain the required Lipschitz bound from a derivative bound of $F_k^\gamma$. All derivatives below are with respect to $u$ of $F_k^\gamma(u,s)$, $\eta^\gamma$, and $C^\gamma(u,s)$.

To establish Lipschitz continuity, we show that all partial derivatives $\frac{\partial}{\partial u_\ell}
F_k^\gamma(u,s)$ are bounded uniformly over \(u\), \(\ell\), and small \(\gamma\), which directly implies Lipschitz continuity since
\[ \left| F_k^\gamma(u,s) - F_k^\gamma(u',s) \right|
\le \sqrt K\,\sup_{w\in[0,T]^K}\,\max_{\ell=1, \dots, K} \left|\frac{\partial}{\partial w_\ell}
F_k^\gamma(w,s)\right|  \|u-u'\|_2.
\]

To bound the derivatives of $F_k^\gamma$ and justify differentiation under the integral in \eqref{new-logistic-auxiliary-sampling}, we first establish three uniform bounds on the mean, precision, and their derivatives.

\begin{itemize}
    \item \textbf{Bound 1.} $\|\eta^\gamma(u,s)\| \leq C_\eta$ \quad for some $C_\eta>0$.
    \item \textbf{Bound 2.} $\underline\lambda I \preceq C^\gamma(u,s) \preceq \overline\lambda I \quad \text{for some }0<\underline\lambda<\overline\lambda<\infty.$
    \item \textbf{Bound 3. } $\left\| \frac{\partial\eta^\gamma(u,s)}{\partial u_\ell} \right\|_2 \le L_\eta, \qquad \left\| \frac{\partial C^\gamma(u,s)}{\partial u_\ell} \right\| \le L_C.$
\end{itemize}

We now prove these three bounds.

\noindent\underline{Bound 1. Uniform boundedness of $\eta^\gamma(u,s)$}\\
For brevity, write $\eta=\eta^\gamma(u,s)$. Define
\begin{equation}\label{eq:logistic_eta_gamma}
g^\gamma(\eta;u,s):=
\sum_{j=1}^K(u_j+b)
\frac{e^{\eta^\top x^{(j)}}}{1+\gamma e^{\eta^\top x^{(j)}}}x^{(j)}
-\sum_{j=1}^K\bar s_jx^{(j)}
+c\begin{bmatrix}0&0\\0&I_d\end{bmatrix}\eta.
\end{equation}
The function $g^\gamma$ is the gradient of the objective in \eqref{new-logistic-auxiliary-estimator}. Hence $g^\gamma(\eta;u,s)=0$, whose intercept and slope coordinates give
\begin{align}
\sum_{j=1}^K(u_j+b)
\frac{e^{\eta^\top x^{(j)}}}{1+\gamma e^{\eta^\top x^{(j)}}}
&=\bar S,\label{new-logistic-intercept-condition}\\
c\eta_{1:d}
&=\sum_{j=1}^K\bar s_jx_{1:d}^{(j)}
-\sum_{j=1}^K(u_j+b)
\frac{e^{\eta^\top x^{(j)}}}{1+\gamma e^{\eta^\top x^{(j)}}}
x_{1:d}^{(j)}.\label{new-logistic-slope-condition}
\end{align}
Since $\|x_{1:d}^{(j)}\|_2\le M$, equations \eqref{new-logistic-intercept-condition}--\eqref{new-logistic-slope-condition} imply
\[
\|\eta_{1:d}\|_2\le\frac{2M\bar S}{c},\qquad
\bigl|(x_{1:d}^{(j)})^\top\eta_{1:d}\bigr|\le\frac{2M^2\bar S}{c}.
\]
Using $u_j+b\ge b$ in \eqref{new-logistic-intercept-condition} gives
\begin{equation}\label{new-logistic-intercept-bound}
\bar S
\ge b\sum_{j=1}^K
\frac{1}{\gamma+e^{-\eta_0-(x_{1:d}^{(j)})^\top\eta_{1:d}}}
\ge\frac{bK}{\gamma_0+e^{-\eta_0+2M^2\bar S/c}}.
\end{equation}
By \eqref{new-logistic-intercept-bound} and $\gamma_0<bK/(2\bar S)$,
\[
\eta_0\le\frac{2M^2\bar S}{c}+\log\frac{2\bar S}{bK}.
\]
For the lower bound, the denominator $1+\gamma e^{\eta^\top x^{(j)}}\ge1$ and $u_j+b\le T+b$ in \eqref{new-logistic-intercept-condition} imply
\[
\bar S\le K(T+b)e^{\eta_0+2M^2\bar S/c},\qquad
\eta_0\ge\log\frac{\bar S}{K(T+b)}-\frac{2M^2\bar S}{c}.
\]
The bounds for $\eta_0$ and $\eta_{1:d}$ give a finite constant $C_\eta$ such that $\|\eta^\gamma(u,s)\|_2\le C_\eta$ uniformly over $u\in[0,T]^K$ and $0<\gamma\le\gamma_0$. The bounds use $b>0$ and $\bar S>0$ and remain valid at $u=0$ and $s=0$.

\noindent\underline{Bound 2. Uniform spectral bounds for the precision matrix.}\\
For any nonzero vector $v=(v_0,v_{1:d}^\top)^\top$, equation \eqref{eq:logistic_Cgamma} gives
\begin{equation}\label{new-logistic-quadratic-form}
v^\top C^\gamma(u,s)v
=\sum_{j=1}^K(u_j+b)
\frac{e^{\eta^{\gamma\top}x^{(j)}}}{\bigl(1+\gamma e^{\eta^{\gamma\top}x^{(j)}}\bigr)^2}
(v^\top x^{(j)})^2+c\|v_{1:d}\|_2^2.
\end{equation}
The quadratic form in \eqref{new-logistic-quadratic-form} is strictly positive because if $v_{1:d}\ne0$, the ridge term is positive; otherwise $v_0\ne0$ and every summand has a positive coefficient and $(v^\top x^{(j)})^2=v_0^2$. To obtain uniform bounds, define the precision at an arbitrary coefficient vector by
\[
\mathcal C(\gamma,u,\eta)
:=\sum_{j=1}^K(u_j+b)\frac{e^{\eta^\top x^{(j)}}}{\bigl(1+\gamma e^{\eta^\top x^{(j)}}\bigr)^2}x^{(j)}x^{(j)\top}
+c\begin{bmatrix}0&0\\0&I_d\end{bmatrix}.
\]
The function $v^\top\mathcal C(\gamma,u,\eta)v$ is continuous and strictly positive on the compact set
\[
[0,\gamma_0]\times[0,T]^K
\times\{\eta\in\mathbb R^{1+d}:\|\eta\|\le C_\eta\}
\times\{v\in\mathbb R^{1+d}:\|v\|_2=1\}.
\]
It therefore has a strictly positive minimum and a finite maximum. Evaluating at $\eta=\eta^\gamma(u,s)$ gives the desired bounds for $C^\gamma(u,s)$.

There exist
$\underline\lambda>0 $ and $ \overline \lambda >0$ such that
\[
\underline \lambda I \preceq C^\gamma(u,s)\preceq \overline\lambda I
\]
for all \(u\in[0,T]^K\) and \(0<\gamma\le\gamma_0\). This proves Bound 2.

\noindent\underline{Bound 3. Uniform boundedness of $\frac{\partial \eta^\gamma}{\partial u_\ell}$ and $\frac{\partial C^{\gamma}}{\partial u_\ell} $.}

The function $g^\gamma$ in \eqref{eq:logistic_eta_gamma} is continuously differentiable in $(\eta,u)$, and \eqref{eq:logistic_Cgamma} gives
$\frac{\partial g^\gamma}{\partial\eta}(\eta^\gamma(u,s);u,s)=C^\gamma(u,s)$.
Bound 2 makes this matrix invertible, so the implicit function theorem gives differentiability of $\eta^\gamma$ with respect to $u$. Differentiating $g^\gamma(\eta^\gamma(u,s);u,s)=0$ gives
\begin{equation}
C^\gamma(u,s)\frac{\partial\eta^\gamma(u,s)}{\partial u_\ell}
=-\frac{e^{\eta^\top x^{(\ell)}}}{1+\gamma e^{\eta^\top x^{(\ell)}}}x^{(\ell)}.
\end{equation}
Bounds 1 and 2 therefore imply
\begin{equation}\label{new-logistic-eta-derivative-bound}
\left\|\frac{\partial\eta^\gamma(u,s)}{\partial u_\ell}\right\|_2
\le\frac{M}{\underline\lambda}e^{MC_\eta}=:L_\eta.
\end{equation}
Differentiating the precision matrix in \eqref{eq:logistic_Cgamma} gives
\begin{equation}\label{eq:logistic_C_gradient}
\begin{aligned}
\frac{\partial C^\gamma(u,s)}{\partial u_\ell}
={}&\frac{e^{\eta^{\gamma\top}x^{(\ell)}}}{\bigl(1+\gamma e^{\eta^{\gamma\top}x^{(\ell)}}\bigr)^2}
x^{(\ell)}x^{(\ell)\top}\\
&+\sum_{j=1}^K(u_j+b)
\frac{e^{\eta^{\gamma\top}x^{(j)}}\bigl(1-\gamma e^{\eta^{\gamma\top}x^{(j)}}\bigr)}
{\bigl(1+\gamma e^{\eta^{\gamma\top}x^{(j)}}\bigr)^3}
\left(x^{(j)\top}\frac{\partial\eta^\gamma(u,s)}{\partial u_\ell}\right)
x^{(j)}x^{(j)\top}.
\end{aligned}
\end{equation}
Since $|1-\gamma e^{\eta^{\gamma\top}x^{(j)}}|\le1+\gamma e^{\eta^{\gamma\top}x^{(j)}}$ and $|\eta^{\gamma\top}x^{(j)}|\le MC_\eta$ by Bound 1, both exponential fractions in \eqref{eq:logistic_C_gradient} are bounded in absolute value by $e^{MC_\eta}$. Using $u_j+b\le T+b$, $\|x^{(j)}\|_2\le M$, and \eqref{new-logistic-eta-derivative-bound}, we obtain
\[
\left\|\frac{\partial C^\gamma(u,s)}{\partial u_\ell}\right\|
\le M^2e^{MC_\eta}\bigl[1+K(T+b)ML_\eta\bigr]=:L_C.
\]
The constants $L_\eta$ and $L_C$ are independent of $u\in[0,T]^K$, $\ell$, and $0<\gamma\le\gamma_0$, proving Bound 3.

\noindent\underline{Bounding the sampling-function derivatives.}\\
By Bounds 1--3, the Gaussian density in \eqref{new-logistic-auxiliary-sampling} and its derivatives with respect to $u$ are bounded by a fixed quadratic polynomial in $\|z\|_2$ times $e^{-\underline\lambda\|z\|_2^2/4}$. This bound is integrable, so we may differentiate \eqref{new-logistic-auxiliary-sampling} under the integral sign.

We now differentiate the density in the integral defining $F_k^\gamma$,
\begin{align}
&\frac{\partial}{\partial u_\ell}
\phi\!\left(
z;\eta^\gamma(u,s),\bigl(C^\gamma(u,s)\bigr)^{-1}
\right)
\nonumber\\
&\quad =
\phi\!\left(
z;\eta^\gamma(u,s),\bigl(C^\gamma(u,s)\bigr)^{-1}
\right)
\Bigg[
\underbrace{
\bigl(z-\eta^\gamma(u,s)\bigr)^\top
C^\gamma(u,s)
\frac{\partial \eta^\gamma(u,s)}{\partial u_\ell}
}_{(A)}
\nonumber\\
&\qquad\qquad\qquad
+
\underbrace{
\frac12
\operatorname{tr}\!\left(
\bigl(C^\gamma(u,s)\bigr)^{-1}
\frac{\partial C^\gamma(u,s)}{\partial u_\ell}
\right)
-
\frac12
\bigl(z-\eta^\gamma(u,s)\bigr)^\top
\frac{\partial C^\gamma(u,s)}{\partial u_\ell}
\bigl(z-\eta^\gamma(u,s)\bigr)
}_{(B)}
\Bigg].
\label{eq:gaussian-density-derivative}
\end{align}

Thus, applying the triangle inequality and using $0 \le \mathbb I\{z\in A_k\} \le 1$ gives
\[
\left|
\frac{\partial}{\partial u_\ell}
F_k^\gamma(u,s)
\right|
\le
\int_{\mathbb R^{1+d}}
\phi\left( z;\eta^\gamma(u,s),\bigl(C^\gamma(u,s)\bigr)^{-1}
\right) \left(|(A)|+|(B)|\right)\,dz,
\]

We use Bounds 1--3 to bound the integrals of the terms $(A)$ and $(B)$ defined in \eqref{eq:gaussian-density-derivative}.

We first bound (A).
\begin{align}
|(A)| \leq \| z- \eta^\gamma\| \|C^\gamma\| \|  \frac{\partial\eta^\gamma(u,s)}{\partial u_\ell}\|  \leq \overline{\lambda}L_\eta  \| z- \eta^\gamma\| 
\end{align}

By the Cauchy--Schwarz inequality,
\begin{align}
\int_{\mathbb R^{1+d}}\phi(z;\eta^\gamma,(C^\gamma)^{-1})|(A)|\,dz
&\le\overline\lambda L_\eta
\sqrt{\int_{\mathbb R^{1+d}}\|z-\eta^\gamma\|_2^2\phi(z;\eta^\gamma,(C^\gamma)^{-1})\,dz}\\
&=\overline\lambda L_\eta\sqrt{\operatorname{tr}((C^\gamma)^{-1})}
\le\overline\lambda L_\eta\sqrt{\frac{d+1}{\underline\lambda}}.
\end{align}

Next we bound \((B)\).  For the trace term, using Bounds 2 and 3,
\begin{align}
    \left|\frac12\operatorname{tr}\left((C^\gamma)^{-1}\frac{\partial C^\gamma}{\partial u_\ell}\right)\right|
    \le\frac12(d+1)\|(C^\gamma)^{-1}\|\left\|\frac{\partial C^\gamma}{\partial u_\ell}\right\|
    \le\frac12\frac{d+1}{\underline\lambda}L_C.
\end{align}
For the quadratic term,
\begin{align}
    &\frac{1}{2}\int_{\mathbb R^{1+d}} \phi(z;\eta^\gamma,(C^\gamma)^{-1})  \left|(z- \eta^\gamma)^\top (\frac{\partial C^\gamma}{\partial u_\ell})    (z- \eta^\gamma) \right|~dz \\
    \leq & \frac{1}{2}\left\|\frac{\partial C^\gamma}{\partial u_\ell}\right\| \int_{\mathbb R^{1+d}} \phi(z;\eta^\gamma,(C^\gamma)^{-1}) (z- \eta^\gamma)^\top (z- \eta^\gamma) ~dz  \\
    \leq &\frac{1}{2} L_C \frac{d+1}{\underline \lambda}.
\end{align}
Combining the bounds for $(A)$ and $(B)$ in \eqref{eq:gaussian-density-derivative} gives
\[ \left| \frac{\partial}{\partial u_\ell} F_k^\gamma(u,s) \right| \le  \overline{\lambda}L_\eta \sqrt{\frac{d+1}{\underline \lambda}}   + \frac12\,\frac{d+1}{\underline\lambda}L_C + \frac{1}{2} L_C \frac{d+1}{\underline \lambda} =: D
\]
for every \(u\in[0,T]^K\), every \(\ell=1,\ldots,K\), and every
\(0<\gamma\le\gamma_0\). Thus the family
\[
\{F_k^\gamma(\cdot,s):0<\gamma\le\gamma_0\}
\]
is equi-Lipschitz on \([0,T]^K\).

Let $L:=\sqrt K\,D$. We now have 
\[
|F_k^\gamma(u,s)-F_k^\gamma(u',s)|\le L\|u-u'\|_2
\]
for $u,u'\in[0,T]^K$ and $0<\gamma\le\gamma_0$. By \eqref{new-logistic-grid-bridge}, evaluating at $u=\gamma n$ and $u'=\gamma n'$ yields
\[
|\Psi_k^\gamma(n,s)-\Psi_k^\gamma(n',s)|\le L\gamma\|n-n'\|_2,
\]
which is condition \emph{(ii)} of Proposition~\ref{prop:generalSampling}. Together with the pointwise convergence $\widehat\Psi_k^\gamma(u,s)\to\widehat\Psi_k(u,s)$ established in the pointwise-convergence part of this proof, the uniform-convergence and Lipschitz arguments in the proof of Proposition~\ref{prop:generalSampling} give uniform convergence on $[0,T]^K$ and an $L$-Lipschitz limit $\widehat\Psi_k(\cdot,s)$.

\qed

\section{Supporting Theory for Policy Gradient Optimization}

\subsection{Uniform Approximation of Objective Functions} \label{app:uniform_convergence_objective_function}

\proof{\textbf{Proof of Proposition \ref{prop:transfer}.}}
Conclusion 1) about uniform convergence of pre-limit rescaled sampling functions and Lipschitz continuity of limit sampling functions follows from a straightforward adaptation of the proof of Proposition \ref{prop:generalSampling}.

We focus on establishing conclusion 2), that $J_{\text{Ber}}^\gamma(\sigma) \to J_{\text{Poi}}(\sigma)$ uniformly in $\sigma \in \Theta$ as $\gamma \downarrow 0$, where $J_{\text{Ber}}^\gamma(\sigma)$ and $J_{\text{Poi}}(\sigma)$ as defined in (\ref{opt_discrete_convergence}) and (\ref{opt_continuous_convergence}), respectively, have the forms:
\begin{align}
& J_{\text{Ber}}^\gamma(\sigma) = \int f^\gamma(\lambda,\sigma) \, \nu_{\text{Ber}}^\gamma(\gamma d\lambda) \nonumber \\
& J_{\text{Poi}}(\sigma) = \int f(\lambda,\sigma) \, \nu_{\text{Poi}}(d\lambda), \nonumber
\end{align}
where we use the shorthand notation:
\begin{align}
    f^\gamma(\lambda,\sigma) & := \sum_{k = 1}^K \lambda_k \mathbb{E}_{\gamma\lambda,\sigma}\left[ \widehat{U}_k^\gamma(T) \right] \mathbb{I}(\lambda \in B) \label{f_gamma_expectation} \\
    f(\lambda,\sigma) & := \sum_{k=1}^K \lambda_k \EE_{\lambda,\sigma}\left[ \widehat{U}_k(T) \right] \mathbb{I}(\lambda \in B). \label{f_expectation}
\end{align}
(The indicators $\mathbb{I}(\lambda \in B)$ in (\ref{f_gamma_expectation}) and (\ref{f_expectation}) are harmless since we have $\nu_{\textnormal{Ber}}^\gamma(\gamma B) = 1$ for sufficiently small $\gamma > 0$ and $\nu_{\textnormal{Poi}}(B) = 1$, where $B := (0,b)^K$ for some $b > 0$.)

By way of contradiction, suppose we do not have $J_{\text{Ber}}^\gamma(\sigma) \to J_{\text{Poi}}(\sigma)$ uniformly in $\sigma \in \Theta$ as $\gamma \downarrow 0$.
Then, there exists a sequence $(\gamma_l,\sigma_l)$ with $\gamma_l \downarrow 0$ as $l \to \infty$, and $\sigma_l \in \Theta$ such that for some $\epsilon > 0$ and all $l = 1,2,\dots$, 
\begin{align}
    | J_{\text{Ber}}^{\gamma_l}(\sigma_l) - J_{\text{Poi}}(\sigma_l) | > \epsilon. \label{nonconvergent_objective_function}
\end{align}
By the compactness of $\Theta$, we can extract a convergent subsequence $(\gamma_m,\sigma_m)$ from the original sequence $(\gamma_l,\sigma_l)$, where $(\gamma_m,\sigma_m) \to (0,\sigma_*)$ for some $\sigma_* \in \Theta$ as $m \to \infty$.

Using conclusion 1) (about uniform convergence and Lipschitz continuity of sampling functions) of the current result (Proposition \ref{prop:transfer}), note that the sequence of sampling functions $\widehat{\Psi}^{\gamma_m}(u,s \, ; \, \sigma_m)$ indexed by $m$, with $m \to \infty$, satisfies Assumption \hyperref[A]{A}.
So, for each $\lambda \in B$, by Theorem \ref{theorem1}, we have
\begin{align}
    (\widehat{U}^{\gamma_m}, \widehat{S}^{\gamma_m}) \Rightarrow (\widehat{U}, \widehat{S}) \nonumber
\end{align}
as $m \to \infty$ in $D_{2K}[0,\infty)$, where the Bernoulli pre-limit systems $(\widehat{U}^{\gamma_m}, \widehat{S}^{\gamma_m})$ correspond to Bernoulli probabilities $\gamma_m \lambda$ and pre-limit sampling functions $\Psi^{\gamma_m}(n,s \, ; \, \sigma_m)$, and the Poisson limit system $(\widehat{U}, \widehat{S})$ is the stochastic ODE solution with Poisson arrival rates $\lambda$ and limit sampling function $\widehat{\Psi}(u,s \, ; \, \sigma_*)$.
Since $\widehat{U}_k^{\gamma_m}(T) \in [0,T]$ for all $k$ and $m$, we have
\begin{align}
    \lim_{m \to \infty} f^{\gamma_m}(\lambda,\sigma_m) = f(\lambda,\sigma_*) \label{f_convergence_1}
\end{align}
for each $\lambda \in B$.
Using (\ref{OTD_setwise_convergence}) and (\ref{f_convergence_1}), we can conclude from Lemma \ref{setwise_convergence_integral_convergence} (given after the current proof) that
\begin{align}
    J_{\text{Ber}}^{\gamma_m}(\sigma_m) = \int f^{\gamma_m}(\lambda,\sigma_m) \nu_{\text{Ber}}^{\gamma_m}(\gamma_m d\lambda) \to \int f(\lambda,\sigma_*) \nu_{\text{Poi}}(d\lambda) = J_{\text{Poi}}(\sigma_*) \label{J_convergence_1}
\end{align}
as $m \to \infty$.

Additionally, we have for each $k = 1,\dots,K$ and any fixed $s \in \mathbb{Z}_+^K$,
\begin{align}
    \widehat{\Psi}_k(u,s \, ; \, \sigma_m) \to \widehat{\Psi}_k(u,s \, ; \, \sigma_*) \label{limit_sampling_function_convergence}
\end{align}
as $m \to \infty$, uniformly for $u$ in compact subsets of $[0,\infty)^K$.
For each $m$, let $(\widetilde{U}^m,\widetilde{S}^m)$ be the stochastic ODE solution with Poisson arrival rates $\lambda$ and sampling functions $\widehat{\Psi}_k(u,s \, ; \, \sigma_m)$.
Then, we can use a simplified version of the proof of Theorem \ref{theorem1} to obtain:
\begin{align}
    (\widetilde{U}^m,\widetilde{S}^m) \Rightarrow (\widehat{U}, \widehat{S}) \nonumber
\end{align}
as $m \to \infty$ in $D_{2K}[0,\infty)$, where $(\widehat{U}, \widehat{S})$ is the stochastic ODE solution with Poisson arrival rates $\lambda$ and sampling function $\widehat{\Psi}_k(u,s \, ; \, \sigma_*)$.
Since $\widetilde{U}_k^m(T) \in [0,T]$ for all $k$ and $m$, we have
\begin{align}
    \lim_{m \to \infty} f(\lambda,\sigma_m) = f(\lambda,\sigma_*) \label{f_convergence_2}
\end{align}
for each $\lambda \in B$.
Using (\ref{f_convergence_2}) and the boundedness of the $f(\lambda,\sigma_m)$ for $\lambda \in B$, we have by the bounded convergence theorem:
\begin{align}
    J_{\text{Poi}}(\sigma_m) = \int f(\lambda,\sigma_m) \nu_{\text{Poi}}(d\lambda) \to \int f(\lambda,\sigma_*) \nu_{\text{Poi}}(d\lambda) = J_{\text{Poi}}(\sigma_*) \label{J_convergence_2}
\end{align}
as $m \to \infty$.

Together, (\ref{J_convergence_1}) and (\ref{J_convergence_2}) contradict (\ref{nonconvergent_objective_function}).
Thus, we have established conclusion 2) that $J_{\text{Ber}}^\gamma(\sigma) \to J_{\text{Poi}}(\sigma)$ uniformly in $\sigma \in \Theta$ as $\gamma \downarrow 0$.
\qed

\begin{lemma} \label{setwise_convergence_integral_convergence}
    Let $g^m : \mathbb{R}^d \to \mathbb{R}$ be a sequence of Borel measurable functions (with respect to the natural Euclidean topologies) that converges pointwise everywhere to a function $g$ as $m \to \infty$, and satisfies $\sup_m \sup_{x \in \mathbb{R}^d} | g^m(x) | < \infty$.
    Let $\mu^m$ and $\mu$ be probability measures on $\mathbb{R}^d$ with the Borel $\sigma$-algebra, such that for each Borel set $A \subset \mathbb{R}^d$, 
    \begin{align}
        \lim_{m \to \infty} \mu^m(A) = \mu(A). \nonumber
    \end{align} 
    Then, 
    \begin{align}
        \lim_{m \to \infty} \int g^m(x) \mu^m(dx) = \int g(x) \mu(dx). \nonumber
    \end{align}
\end{lemma}

\proof{\textbf{Proof of Lemma \ref{setwise_convergence_integral_convergence}.}}
    This follows from Propositions 17-18 in Chapter 11 of \cite{royden_1988}.
\qed

\subsection{Computing Gradients of Sampling Functions} \label{app:compute_gradients_MC}

In general, a continuous-time sampling function $\widehat{\Psi}$ parameterized by $\sigma \in \mathbb{R}^d$ has the representation below in (\ref{sampling_function_representation_expectation}) for each trial type $k = 1,\dots,K$, $u \in [0,\infty)^K$ and $s \in \mathbb{Z}_+^K$.
\begin{align}
    \widehat{\Psi}_k(u,s \, ; \, \sigma) = \mathbb{E}[h_k(u,s,X(\sigma))] \label{sampling_function_representation_expectation}
\end{align}
Here, $h_k : [0,\infty)^K \times \mathbb{Z}_+^K \times \mathbb{R}^m \to \{0,1\}$ is the indicator function of the event that the trial type is $k$, which depends on the inputs $X(\sigma)$, $u$ and $s$. 
The source of randomness is $X(\sigma)$, which is an $\mathbb{R}^m$-valued random vector whose distribution $P_\sigma$ is parameterized by $\sigma$, with probability density function $x \mapsto f(x \, | \, \sigma)$.
We can estimate the gradient (evaluated at $\sigma = \eta$; notationally suppressing the fixed $k$, $u$ and $s$ for brevity)
\begin{align}
    g(\eta) := \nabla_\sigma \widehat{\Psi}_k(u ,s \, ; \, \sigma) \bigr|_{\sigma = \eta} \nonumber
\end{align}
using the likelihood ratio (LR) method.
For some fixed parameter value $\sigma_0 \in \mathbb{R}^d$, we pre-generate 
\begin{align}
    X_1(\sigma_0), \dots, X_n(\sigma_0) \overset{\text{iid}}{\sim} P_{\sigma_0}. \label{pregenerated_data}
\end{align}
Then, to estimate $g(\eta)$ for all $\eta$ ``reasonably close'' to $\sigma_0$, we have the LR gradient estimator:
\begin{align}
    \widehat{g(\eta)} & = \frac{1}{n} \sum_{i=1}^n \frac{f(X_i(\sigma_0) \, | \, \eta)}{f(X_i(\sigma_0) \, | \, \sigma_0)} \nabla_\sigma \log f(X_i(\sigma_0) \, | \, \sigma) \bigr|_{\sigma = \eta} h_k(u,s,X_i(\sigma_0)) \nonumber \\
    & = \frac{1}{n} \sum_{i=1}^n \frac{f(X_i(\sigma_0) \, | \, \eta)}{f(X_i(\sigma_0) \, | \, \sigma_0)} \frac{\nabla_\sigma f(X_i(\sigma_0) \, | \, \sigma) \bigr|_{\sigma = \eta}}{f(X_i(\sigma_0) \, | \, \eta)} h_k(u,s,X_i(\sigma_0)) \nonumber \\
    & = \frac{1}{n} \sum_{i=1}^n \frac{\nabla_\sigma f(X_i(\sigma_0) \, | \, \sigma) \bigr|_{\sigma = \eta}}{f(X_i(\sigma_0) \, | \, \sigma_0)} h_k(u,s,X_i(\sigma_0)). \label{sampling_function_gradient_estimator}
\end{align}
We can always subtract a suitably chosen baseline $\beta \in \mathbb{R}$ (a constant value) to reduce variance, in which case the LR gradient estimator becomes:
\begin{align}
    \widehat{g_\beta(\eta)} = \frac{1}{n} \sum_{i=1}^n \frac{\nabla_\sigma f(X_i(\sigma_0) \, | \, \sigma) \bigr|_{\sigma = \eta}}{f(X_i(\sigma_0) \, | \, \sigma_0)} (h_k(u,s,X_i(\sigma_0)) - \beta). \label{sampling_function_gradient_estimator_baseline}
\end{align}
If it is computationally inexpensive to generate $X(\eta) \sim P_{\eta}$ (e.g., in location-scale families like the multivariate Gaussian family), then it is preferable to use $X_1(\eta),\dots,X_n(\eta) \overset{\text{iid}}{\sim} P_\eta$ (corresponding to parameter value $\eta$) to estimate the gradient $g(\eta)$ (evaluated at parameter value $\eta$), instead of the random vectors in (\ref{pregenerated_data}) (corresponding to parameter value $\sigma_0$).
In this case, the estimators in (\ref{sampling_function_gradient_estimator}) and (\ref{sampling_function_gradient_estimator_baseline}) remain of the same form, but with $\eta$ in the place of $\sigma_0$.


\section{Batched Updating} \label{sec:batched_updates}

For the discrete-time Bernoulli bandit model in the hard luck parameter regime,
one may want to update the sampling probabilities with newly collected data in batches, after a sufficiently large number of trials.
In such settings, batched updating improves the computational efficiency of bandit algorithms and may not result in too much performance degradation because successes are sparse (new information accumulates slowly).

One natural batched updating scheme is to fix a positive integer $b$ (chosen by the experimenter), and only update the algorithm after every $b$-th success (pooled across all trial types).
In the hard luck parameter regime, this naturally adapts to the rarity of the successes, with updates performed on a scale that is inversely proportional to the success probabilities.
Below, we discuss this scheme for the discrete-time Bernoulli model and also for its approximating continuous-time Poisson model.
In Corollary \ref{corollary1}, we provide a result analogous to Theorem \ref{theorem1}, showing that with batched updating, the dynamics in discrete time remain well approximated by those of the corresponding limit in continuous time.

To describe the batched dynamics in the discrete-time Bernoulli setting, let $\rho_i$ denote the time of the $i$-th success, so that updates are performed at the times $\rho_{jb}$, for $j = 1,2,\dots$.
Also, define for any $r$,
\begin{align}
    \lfloor r \rfloor_{\rho} = \max\{ \rho_{jb} : \rho_{jb} < r, \, j = 1,2,\dots \}. \label{floor_rho}
\end{align}
Then, for each trial type $k = 1,\dots,K$ and time $r = 0, 1, \dots$, actions are selected according to:
\begin{align}	
\PP\{\chi(r+1)=k \mid \chi(1),Y(1),\dots ,\chi(r),Y(r)\} & = \Psi_k(N(\lfloor r \rfloor_\rho),S(\lfloor r \rfloor_\rho)), \label{action_selection_batched}
\end{align}
where the processes $N$ and $S$ evolve according to (\ref{ndef}) and (\ref{sdef}) (in Section \ref{sec:discrete_time_Bernoulli_bandit}).
The key distinction here is that the sampling probabilities are held fixed, depending only on the compressed histories $(N(\lfloor r \rfloor_\rho),S(\lfloor r \rfloor_\rho))$ at the last update time $\lfloor r \rfloor_\rho$.

For the sequence of Bernoulli experiments indexed by $\gamma \downarrow 0$ that was discussed in Sections \ref{sec:scaled_model} and \ref{sec:weak}, let $\rho_i^\gamma$ denote the time of the $i$-th success, so that updates are performed at the times $\rho_{jb}^\gamma$, for $j = 1,2,\dots$. 
Also, let $\lfloor r \rfloor_{\rho^\gamma}$ be defined in the same way as in (\ref{floor_rho}), except using the success times $\rho_i^\gamma$.
Then, analogous to (\ref{action_selection_batched}),
\begin{align}	
\PP\{\chi^\gamma(r+1)=k \mid \chi^\gamma(1),Y^\gamma(1),\dots ,\chi^\gamma(r),Y^\gamma(r)\} & = \widehat{\Psi}_k^\gamma(\widehat{U}^\gamma(\lfloor r \rfloor_{\rho^\gamma}),\widehat{S}^\gamma(\lfloor r \rfloor_{\rho^\gamma})), \label{action_selection_batched_gamma}
\end{align}
where the rescaled processes $\widehat{U}^\gamma$ and $\widehat{S}^\gamma$ are defined according to (\ref{n_hat_gamma}) and (\ref{s_hat_gamma}), and the rescaled sampling functions $\widehat{\Psi}_k^\gamma$ are defined according to (\ref{psi_hat_gamma}).

Corollary \ref{corollary1} is a reformulation of Theorem \ref{theorem1} under batched updating.
Specifically, the rescaled dynamics $(\widehat{U}^\gamma,\widehat{S}^\gamma)$ of the Bernoulli bandit, when updated after every $b$ successes according to (\ref{action_selection_batched_gamma}), converge weakly to the dynamics of the corresponding Poisson bandit, also updated after every $b$ successes as expressed in (\ref{eq:utilization_evolution_00})-(\ref{eq:success_evolution_00}). 
For the Poisson bandit in continuous time, we use $\tau_i$ to denote the time of the $i$-th success, and define for any $t \ge 0$,
\begin{align}
    \lfloor t \rfloor_{\tau} = \max\{ \tau_{jb} : \tau_{jb} < t, \, j = 1,2,\dots \}. \label{floor_tau}
\end{align}
Because the sampling probabilities are held constant in between updates, the limit sampling function $\widehat{\Psi}(u,s)$ only needs to be continuous in $u$ (Lipschitz continuity as in Assumption \hyperref[A]{A} is not required) in order for the stochastic ODE to have a unique path-by-path solution.

\begin{corollary} \label{corollary1}
Supposed updating is performed after every $b$ successes, and also Assumption \hyperref[A]{A} holds with $\widehat{\Psi}(u,s)$ being continuous in $u$.
Then,
\begin{align}
    (\widehat{U}^\gamma,\widehat{S}^\gamma) \Rightarrow (\widehat{U},\widehat{S}) \nonumber
\end{align} 
as $\gamma \downarrow 0$ in $D_{2K}[0,\infty)$, where $(\widehat{U},\widehat{S})$ is the unique path-by-path solution to the stochastic ODE
\begin{align}
\widehat{U}(t) & = \int_0^t \widehat{\Psi}(\widehat{U}(\lfloor v \rfloor_\tau),\widehat{S}(\lfloor v \rfloor_\tau)) dv, \quad t \ge 0, \label{eq:utilization_evolution_00} \\
\widehat{S}(t) & = Z(\widehat{U}(t)), \quad t \ge 0, \label{eq:success_evolution_00}
\end{align}
and the components $Z_1,\dots,Z_K$ of $Z$ are independent Poisson processes with parameters $\lambda_1,\dots,\lambda_K$, respectively.

Moreover, the process $\widehat{S}$ can be equivalently represented as a CIPP with compensator process $\widehat{A}$ defined as $\widehat{A}_k(t) = \lambda_k \widehat{U}_k(t)$ and conditional intensity process $\lambda_k \widehat{\Psi}_k(\widehat{U}(\lfloor t \rfloor_\tau),\widehat{S}(\lfloor t \rfloor_\tau))$ at time $t$ for trial type $k$.
\end{corollary}

While updating at success times is a natural scheme, there are of course many other possibilities. 
We conclude our discussion here on batched updating with Corollary \ref{corollary2} below, which indicates that if the batch sizes are chosen to be small relative to the reciprocal of the success probabilities, then we have weak convergence to the same limit process as in the non-batched setting in Theorem \ref{theorem1}.
Intuitively, for small batch sizes, batched updating has a negligible effect on the system dynamics.

\begin{corollary} \label{corollary2}
    For the sequence of Bernoulli experiments indexed by $\gamma \downarrow 0$, suppose updating is performed with batch sizes that are $o(1/\gamma)$.
    Then, under Assumption \hyperref[A]{A},
    \begin{align}
        (\widehat{U}^\gamma,\widehat{S}^\gamma) \Rightarrow (\widehat{U},\widehat{S}) \nonumber
    \end{align} 
    as $\gamma \downarrow 0$ in $D_{2K}[0,\infty)$, where $(\widehat{U},\widehat{S})$ is the limit process in Theorem \ref{theorem1}, with the stochastic ODE representation in (\ref{eq:utilization_evolution})-(\ref{eq:success_evolution}) (and also the equivalent CIPP representation for $\widehat{S}$ with compensator process $\widehat{A}$ defined as $\widehat{A}_k(t) = \lambda_k \widehat{U}_k(t)$ and conditional intensity process $\lambda_k \widehat{\Psi}_k(\widehat{U}(t),\widehat{S}(t-))$ at time $t$ for trial type $k$).
\end{corollary}



\noindent\textbf{Policy gradients for batched Bernoulli bandits.} \hspace{1mm} When the updates to the sampling function are batched, as described above in Appendix \ref{sec:batched_updates}, and only performed after every $b$ successes (at the times $\rho_{jb}$, $j = 1,2,\dots$), the gradient estimator in (\ref{unbiased_discrete}) becomes
\begin{align}
    G_{\text{Ber}, \rho}(\sigma) = \sum_{r=0}^{R-1} \left(\sum_{k=1}^K \frac{\nabla_\sigma \Psi_k(N( \lfloor r \rfloor_\rho ),S(\lfloor r \rfloor_\rho) \, ; \, \sigma)}{\Psi_k(N(\lfloor r \rfloor_\rho),S(\lfloor r \rfloor_\rho) \, ; \, \sigma)} \, \mathbb{I}\left(\chi(r+1)=k \right) \right) \cdot \sum_{i = r+1}^R p_{\chi(i)}. \label{unbiased_discrete_batched}
\end{align}
In the batched setting, the dynamics of $(N,S)$ evolve in the usual way (see above in Appendix \ref{sec:batched_updates}), except for each trial $r$,
\begin{align}	
\PP\{\chi(r+1)=k \mid \chi(1),Y(1),\dots ,\chi(r),Y(r)\} & = \Psi_k( N(\lfloor r \rfloor_\rho),S(\lfloor r \rfloor_\rho) \, ; \, \sigma). \nonumber
\end{align}


\noindent\textbf{Policy gradients for batched Poisson bandits.} \hspace{1mm} When the updates to the sampling function are batched, as described in Appendix \ref{sec:batched_updates}, and only performed after every $b$ successes (at the times $\tau_{jb}$, $j = 1,2,\dots$), the gradient estimator in (\ref{unbiased_continuous}) becomes
\begin{align}
    G_{\text{Poi}, \tau}(\sigma) & = \sum_{i=1}^{\mathbf{1}^\top \widehat{S}(T)} \Bigg( \frac{\nabla_\sigma \widehat{\Psi}_{\chi_i}(\widehat{U}(\lfloor \tau_i \rfloor_{\tau}),\widehat{S}(\lfloor \tau_i \rfloor_{\tau}) \, ; \, \sigma) + \nabla_u \widehat{\Psi}_{\chi_i}(\widehat{U}(\lfloor \tau_i \rfloor_{\tau}),\widehat{S}(\lfloor \tau_i \rfloor_{\tau}) \, ; \, \sigma) \cdot \nabla_\sigma \widehat{U}(\lfloor \tau_i \rfloor_{\tau})}{\widehat{\Psi}_{\chi_i}(\widehat{U}(\lfloor \tau_i \rfloor_{\tau}),\widehat{S}(\lfloor \tau_i \rfloor_{\tau}) \, ; \, \sigma)} \nonumber \\
    & \qquad \qquad \qquad \qquad \qquad \quad - \sum_{k=1}^K \lambda_k \left( \nabla_\sigma \widehat{U}_k(\tau_i) - \nabla_\sigma \widehat{U}_k(\tau_{i-1})\right) \Bigg) \left( \mathbf{1}^\top \widehat{S}(T) - i + 1 \right). \label{unbiased_continuous_batched}
\end{align}
The dynamics of $(\widehat{U},\widehat{S})$ in the batched setting evolve as described in Section \ref{sec:batched_updates}, with
\begin{align}
    \widehat{U}_k(t) & = \int_0^t \widehat{\Psi}_k(\widehat{U}(\lfloor v \rfloor_{\tau}),\widehat{S}(\lfloor v \rfloor_{\tau}) \, ; \, \sigma) dv, \quad t \ge 0, \nonumber \\
    \nabla_\sigma \widehat{U}_k(t) & = \int_0^t \left( \nabla_\sigma \widehat{\Psi}_k(\widehat{U}(\lfloor v \rfloor_{\tau}),\widehat{S}(\lfloor v \rfloor_{\tau}) \, ; \, \sigma) + \nabla_u \widehat{\Psi}_k(\widehat{U}(\lfloor v \rfloor_{\tau}),\widehat{S}(\lfloor v \rfloor_{\tau}) \, ; \, \sigma) \cdot \nabla_\sigma \widehat{U}(\lfloor v \rfloor_{\tau}) \right) dv, \quad t \ge 0. \nonumber
\end{align}
Here $\widehat{S}(t)$ evolves as a CIPP (see Section \ref{sec:equivalent}) with conditional intensity function $\lambda_k \widehat{\Psi}_k(\widehat{U}(\lfloor t \rfloor_{\tau}),\widehat{S}(\lfloor t \rfloor_{\tau}))$ for trial type $k = 1,\dots,K$.

\end{APPENDICES}




 



\end{document}